\documentclass[11pt]{article}

\usepackage[final]{acl}

\newcommand{\coderepourl}{https://github.com/znhoughton/binom-representation-pls}
\newcommand{\anoncoderepourl}{https://anonymous.4open.science/r/binom-representation-pls-6EA0/}

\newcommand{\aclmodename}{final}
\newcommand{\codefootnote}{%
  \ifnum\pdfstrcmp{\aclmodename}{review}=0
    \ifdefined\anoncoderepourl
      \footnote{All code and analyses in this paper can be found here: \url{\anoncoderepourl}.}%
    \else
      \footnote{All code and analyses will be released on acceptance; the link is
        omitted here to preserve double-blind review.}%
    \fi
  \else
    \ifdefined\coderepourl
      \footnote{All code and analyses in this paper can be found here: \url{\coderepourl}.}%
    \fi
  \fi}
\newcommand{\weightsfootnote}{%
  \ifnum\pdfstrcmp{\aclmodename}{review}=0
    \ifdefined\anonweightsrepourl
      \footnote{Model weights and checkpoints are released at \url{\anonweightsrepourl}.}%
    \else
      \footnote{A model-weights link is omitted here to preserve double-blind
        review; the weights and checkpoints are released.}%
    \fi
  \else
    \ifdefined\weightsrepourl
      \footnote{Model weights and checkpoints are released at \url{\weightsrepourl}.}%
    \fi
  \fi}

\usepackage{times}
\usepackage{latexsym}
\usepackage[T1]{fontenc}
\usepackage[utf8]{inputenc}
\DeclareUnicodeCharacter{0394}{\ensuremath{\Delta}}
\usepackage{textcomp}   
\usepackage{microtype}
\usepackage{inconsolata}

\usepackage{amsmath}
\usepackage{amssymb}

\usepackage{longtable}
\usepackage{booktabs}
\usepackage{array}     
\usepackage{calc}      
\usepackage{multirow}  

\usepackage{etoolbox}

\def\fnum@table{\tablename~\thetable}

\usepackage{float}

\usepackage{graphicx}
\makeatletter
\def\maxwidth{\ifdim\Gin@nat@width>\linewidth\linewidth\else\Gin@nat@width\fi}
\def\maxheight{\ifdim\Gin@nat@height>\textheight\textheight\else\Gin@nat@height\fi}
\def\fps@figure{htbp}
\makeatother

\IfFileExists{upquote.sty}{\usepackage{upquote}}{}  
\usepackage{fancyvrb}

\date{}

\makeatletter
\newsavebox\pandoc@box
\newcommand*\pandocbounded[1]{%
  \sbox\pandoc@box{#1}%
  \Gscale@div\@tempa{\linewidth}{\wd\pandoc@box}%
  \ifdim\@tempa\p@<\p@\scalebox{\@tempa}{\usebox\pandoc@box}\else#1\fi%
}
\makeatother

\providecommand{\tightlist}{%
  \setlength{\itemsep}{0pt}\setlength{\parskip}{0pt}}

\title{Stored or Computed? Separating Compositional from Holistic
Representations of Binomials in Language Models}

\author{
  Zachary Nicholas Houghton \\
      University of Oregon \\
        \texttt{znh@uoregon.edu}
     \And
  Emily Morgan \\
      University of California, Davis \\
      }

\begin{document}
\maketitle

\begin{abstract}
Language models generalize beyond their training data, yet also parrot
much of it verbatim. We examine how these two kinds of knowledge,
abstract and item-specific, trade off in binomial ordering preferences
(e.g., \emph{salt and pepper} vs.~\emph{pepper and salt}). Probing the
hidden states of 16 language models from five families, we find that
models learn abstract ordering preferences, but that a binomial's
relative frequency in training predicts their preferences beyond these,
more strongly for frequent binomials. Zeroing out cross-word attention,
which restricts representations to an additive function of the two
words, mitigates but does not eliminate this item-specific influence,
suggesting that lexical representations themselves encode some
phrase-level information. Training checkpoints further suggest that
item-specific knowledge shifts the lexical representations before the
phrasal one.
\end{abstract}

\section{Introduction}\label{introduction}

Language users are constantly faced with a trade-off between
item-specific knowledge and abstract knowledge. For example, the meaning
of a phrase often depends on whether it is composed from its individual
components or retrieved as a whole. Idioms, such as \emph{kicked the
bucket}, are the clearest form of this: the compositional meaning refers
to the action of kicking a bucket whereas the idiomatic meaning refers
to someone passing away. More generally, the representation of a
multi-word expression may be composed from the representations of its
individual pieces, or the expression may be stored and retrieved
holistically. Which of the two dominates depends in large part on
frequency: frequent expressions are more likely to be retrieved as
wholes, while infrequent ones are more likely to be composed from their
parts. How, and crucially when, this trade-off emerges in learning has
been a question that linguists have been asking for over a century
\citep{jespersenPhilosophyGrammar1924, morgan2015, morgan2024productiveknowledgeitemspecific, houghton2023doespredictabilitydrive, houghton2024frequencydependentpreferenceextremity, houghton2025boltsnutslanguage, houghton2026typetokengeneralization, houghton2026exemplarsdisguisepure, houghton2026everyone}.

\subsection{Abstract and Item-Specific
Knowledge}\label{abstract-and-item-specific-knowledge}

In humans, these questions have historically been addressed largely at
the behavioral level. Evidence for abstract knowledge has been
relatively uncontroversial. Children produce the correct plural of nouns
they have never heard, a form they cannot have stored
\citep{berkoChildsLearningEnglish1958}, and prior exposure to a
syntactic structure
\citep[e.g.,][]{bock1986syntacticpersistencelanguage} or to a
semantically related word
\citep[e.g.,][]{meyer1971facilitationrecognizingpairs} facilitates later
processing, which requires that the shared structure be represented
independently of the particular words that realize it.

Evidence for item-specific knowledge, on the other hand, has been
somewhat more controversial, but has been accumulating over the last few
decades
\citep{stembergerFrequencyLexicalStorage1986, bybee1999usagebasedphonology, stembergerAreInflectedForms2004, kapatsinskiFrequencyEmergencePrefabs2009, raymondBrown2012frequency, morgan2015, morgan2016, raymondBrownHealy2016cumulative, morgan2024productiveknowledgeitemspecific, houghton2025multiwordrepresentationsminds}.
Perhaps the most famous example comes from
\citet{bybeeEffectUsageDegrees1999}, who showed that how much
\emph{don't} is reduced depends on the frequency of the phrase it occurs
in: \emph{I don't know} can be reduced to a single nasalized vowel,
while \emph{don't} in less frequent phrases, such as \emph{I don't
walk}, cannot be reduced as much. The representation of such
high-frequency phrases therefore cannot be reduced to the composition of
their words.

Binomial expressions (e.g., \emph{cats and dogs}) are a well-studied
test case for the relationship between abstract and item-specific
knowledge, because they show evidence of both. Speakers have strong
intuitions about their order: \emph{salt and pepper} sounds far more
natural than \emph{pepper and salt}, even though there's nothing
ungrammatical about the latter. For lower-frequency binomials,
\citet{morgan2016} demonstrated that human ordering preferences are
driven by abstract constraints such as length (shorter words tend to
come first, as in \emph{radios and televisions}) and semantic content
(e.g., words for more powerful referents tend to come first, as in
\emph{bishops and seamstresses}) \citep{benor2006}. However, that same
study showed that these constraints don't fully account for the
preferences of high-frequency binomials like \emph{salt and pepper},
which instead depend on \emph{item-specific} knowledge of the binomial.
Binomial ordering preferences therefore draw on both kinds of knowledge
depending on frequency, making them a particularly useful case for
studying the trade-off.

\subsection{Abstract Preferences in Language
Models}\label{abstract-preferences-in-language-models}

A central question about language models is how much of their behavior
reflects abstract knowledge that generalizes beyond the training data,
and how much reflects item-specific knowledge of the training data
itself. Binomials are a useful test case for this question for two
reasons. First, the human literature makes a clear prediction: abstract
preferences should dominate for infrequent binomials, and item-specific
knowledge for frequent ones. Second, in a language model each binomial's
frequency in training can be counted exactly, and the representations
that produce the model's preferences can be inspected and intervened on
directly.

The evidence for abstract and item-specific knowledge in language models
is more mixed than in the human behavioral literature. Models clearly
generalize beyond what they have seen: they produce the rare \emph{a
beautiful five days} construction even when it is withheld from training
\citep{misraLanguageModelsLearn2024}, show dative alternation
preferences shaped by abstract constraints
\citep{yaoBothDirectIndirect2025}, and produce correct subject-verb
agreement in nonsensical or semantically meaningless sentences
\citep{gulordava-etal-2018-colorless, lasriSubjectVerbAgreement2022}.
Speech recognition models show similar abstractions
\citep{pluth2026mechanistic}. At the same time, models retain a great
deal of item-specific knowledge. Many BERT models are markedly less
accurate at telling whether a novel word is singular or plural than at
doing so for familiar ones \citep{haley-2020-bert}, and BERT appears to
rely on memorized surface patterns for tense
\citep{li-wisniewski-2021-neural}. Models whose output is as
structurally novel as human text also reproduce passages of over a
thousand words verbatim \citep{mccoy2023howmuchlanguage}, and such
memorization grows with model size and with repetition in training
\citep{carlini2021extracting, carlini2023quantifying}.

Frequency in training is central to this trade-off. Models are less
accurate at estimating the probabilities of rarer sequences
\citep{lebrun2022evaluating}, answering questions about facts that
appear rarely in their training data \citep{pmlr-v202-kandpal23a}, doing
arithmetic with rarer numbers \citep{razeghi-etal-2022-impact}, and
producing agreement with rarer verb forms
\citep{wei-etal-2021-frequency}, and GPT-2 trained on an artificial
language relies more on evidence from other contexts when the current
one is rare \citep{kapatsinski2026transformersperformadaptive}. Both
kinds of knowledge are thus at play in language models; what remains
unclear is how they trade off and how each develops over training, a
question on which existing evidence is ambiguous
\citep{jian-manning-2026-humans, houghton2026exemplarsdisguisepure}.

Perhaps most related to the present study, \citet{houghton2025role}
found that language models' binomial ordering preferences were driven
exclusively by frequency statistics, with no evidence of the abstract
preferences humans show. That finding is limited in two ways. First, it
shows only that the models' preferences are not driven by \emph{human}
abstract preferences; they may be driven by abstract preferences that
differ from humans'. Second, it examined model behavior rather than the
representations that produce it, and a model could in principle derive
an ordering from abstract properties of the binomial and still produce
output statistics that look frequency-driven.

\subsection{Present Study}\label{present-study}

The present study thus asks whether binomial ordering preferences in
language models are driven by abstract or by item-specific knowledge. We
make two changes to the design of \citet{houghton2025role}. First,
rather than testing model behavior against a fixed inventory of human
constraints, we ask whether \emph{any} systematic structure is
recoverable, by training a probe to predict a model's ordering
preference from its hidden representations
\citep[e.g.,][]{ding-etal-2026-reading} and evaluating it on binomials
it was never trained on. Second, we separate the two kinds of knowledge
architecturally rather than statistically, by zeroing out cross-word
attention so that the model's preference becomes a strictly additive
function of the two words. Interventions on attention have been used to
trace factual recall and identify attention heads behind specific model
behaviors \citep{geva-etal-2023-dissecting, wang2023interpretability},
but to our knowledge this is the first use of one to separate
item-specific from abstract knowledge. We apply this to 16 models across
five families, spanning human-scale to trillion-token training corpora,
and to training checkpoints for two families.

Our main contributions are:

\begin{itemize}
\tightlist
\item
  \textbf{Empirical evidence for both abstract preferences and
  frequency-driven item-specific knowledge.} We show that a probe
  trained on LLM hidden-state representations for binomials can predict
  the ordering preferences for binomials it hasn't seen; the binomial's
  relative frequency in the training data predicts a model's preference
  over and above anything those abstract preferences predict, and does
  so more strongly the more often the model encountered it.
\item
  \textbf{An architectural intervention that isolates compositional
  knowledge.} Zeroing out cross-word attention forces the model's
  preference into a strictly additive function of the two words, so only
  what each word carries on its own can survive.
\item
  \textbf{Evidence that item-specific knowledge is encoded in lexical,
  not only phrasal, representations.} Zeroing out cross-word attention
  mitigates but does not eliminate the item-specific knowledge,
  indicating that repeated exposure to a phrase also changes the
  individual lexical representations themselves.
\end{itemize}

\section{Methods}\label{sec-methods}

All three experiments apply the same procedure and differ only in which
models and checkpoints it is applied to.\footnote{Appendix~\ref{sec-appendix-models}
  lists all sixteen models with their parameter counts and
  training-token estimates.} This section describes that procedure: the
datasets, the probes, and the analyses.\codefootnote

\subsection{Datasets}\label{datasets}

In order to examine the ordering preferences for binomials, we created
two binomial corpora: a novel set and an attested set. The \textbf{novel
set} comprises approximately 340,000 binomials from the Wikitext corpus
\citep{merity2016pointer} selected to be absent from BabyLM's training
corpus. The \textbf{attested set} comprises approximately 49,000
binomials from the BabyLM corpus \citep{warstadt-etal-2023-findings}.

The novel set is genuinely novel only for the BabyLM models; for the
large-scale models it consists of infrequent attested binomials rather
than unseen ones. We nonetheless keep the label \emph{novel}.

Both sets were extracted automatically using a constituent parser
requiring the two words to form a minimal coordinate phrase
(Appendix~\ref{sec-appendix-extraction}, which also gives a random
sample from each set).

For each binomial and each model, we also calculate that model's
ordering preference for the binomial. We take a naturally occurring
sentence containing the binomial from English Wikipedia, keep the
context preceding the binomial, and append the binomial in each of its
two orderings. The model's preference is the difference in
log-probability between the alphabetical and non-alphabetical orderings,
given that same preceding context: \[
\begin{aligned}
y_{\text{true}} = {} & \log P(W_1\text{ and }W_2 \mid \text{context}) \\
 & - \log P(W_2\text{ and }W_1 \mid \text{context})
\end{aligned}
\] where \(W_1\) is the alphabetically first word and each ordering's
log-probability is summed over all of its tokens. Positive values
therefore indicate a preference for the alphabetical ordering.
Crucially, \(y_{\text{true}}\) is computed from a different sentence
than the one used to extract the hidden representations, so the probe
cannot recover its target from its own input.

For the developmental analysis in Experiment 3, we probe seven
checkpoints from the BabyLM and Pythia models. BabyLM checkpoints were
sampled at approximately even intervals across training; Pythia
checkpoints were instead chosen so that each model had seen roughly the
same number of tokens as the corresponding BabyLM checkpoints. The
trained checkpoints span roughly 20M to 2B effective training tokens.

\subsection{Representation Extraction}\label{representation-extraction}

For each model we extract final-layer hidden states of each binomial in
both orderings (\(W_1\) and \(W_2\); \(W_2\) and \(W_1\)) within the
same sentence context. Each binomial representation is calculated in two
ways:

\begin{itemize}
\tightlist
\item
  \textbf{Binomial-level}: the concatenation of the two orderings'
  representations,
  \([\bar{h}(W_1\text{ and }W_2);\allowbreak \bar{h}(W_2\text{ and }W_1)]\),
  where \(\bar{h}\) is the average of the representations of \(W_1\),
  \emph{and}, and \(W_2\) in that ordering, each word's representation
  being the mean over its subword tokens.
\item
  \textbf{Word-level}: the concatenation of the two words'
  representations, \([h(W_1); h(W_2)]\), where \(h(W_k)\) is the
  representation of \(W_k\) (the mean over its subword tokens), taken
  from the ordering in which it appears first.
\end{itemize}

\subsection{Attention Conditions}\label{attention-conditions}

We probe each model under two conditions:

\begin{itemize}
\tightlist
\item
  \textbf{Full context}: the standard forward pass.
\item
  \textbf{Attention-zeroed}: the same forward pass, except that we zero
  out attention from the second word and the conjunction to the first
  word, at every layer (Appendix~\ref{sec-appendix-implementation}).
\end{itemize}

Because \(y_{\text{true}}\) is a difference of log-probabilities over
the two orderings, and because causal masking already prevents \(W_1\)
from attending to \(W_2\), blocking attention from \(W_2\) and the
conjunction to \(W_1\) leaves the model blind to the other word. The
resulting preference is necessarily of the form \(g(W_1) - g(W_2)\): an
additive function of the two words evaluated separately. The
attention-zeroed model therefore reports the preference it would hold
given only word-level information. In the attention-zeroed condition,
both the hidden representations and \(y_{\text{true}}\) come from the
attention-zeroed forward pass, so the probe predicts the
attention-zeroed model's own preference, and that preference is also the
outcome variable in Equation~\ref{eq-relfreq}.

\subsection{Probes}\label{probes}

For each representation type, we train a two-layer MLP (hidden dimension
128, ReLU activation) to predict binomial ordering preferences from the
binomial representations. The probe takes the concatenated
representations for a binomial and outputs a single continuous value
\(\hat{y}\), trained under mean-squared-error loss against
\(y_{\text{true}}\). We additionally include swapped orderings with the
negated label. Full MLP training details can be found in
Appendix~\ref{sec-appendix-implementation}. We report cross-validated R²
(the squared Pearson correlation between \(\hat{y}\) and
\(y_{\text{true}}\) on held-out folds), averaged across 10
folds.\footnote{The results below do not depend on the MLP's capacity. A
  ridge regression on the same data, using the same folds and a single
  tuned hyperparameter, recovers most of the MLP's performance. Full
  comparison in Appendix~\ref{sec-appendix-linear}.}

We evaluate generalization under two 10-fold cross-validation
conditions:

\begin{itemize}
\tightlist
\item
  \textbf{Binomial-held-out}: binomials are held out as units; each
  binomial in the test set is excluded from the training set, though
  overlapping words are allowed (e.g., \emph{radios and computers} is
  not excluded from the training set even if \emph{radios and
  televisions} is in the test set).
\item
  \textbf{Word-held-out}: binomials with overlapping words are excluded
  from the training set (e.g., \emph{radios and computers} is excluded
  from the training set if \emph{radios and televisions} is in the test
  set).
\end{itemize}

Full details of the cross-validation along with split sizes can be found
in Appendix~\ref{sec-appendix-cv}. Both splits are applied to the novel
set; the attested set is not cross-validated, and is instead used for
the frequency analysis below.

Finally, following \citet{hewitt-liang-2019-designing}, we train a
matched control probe on randomly permuted labels; near-zero control R²
indicates that the probe is not simply fitting noise.

\subsection{Analyses}\label{sec-methods-analyses}

We report two measurements. The first is the probe's cross-validated
\(R^2\) under the two splits described previously, of which
word-held-out is the stricter (since binomial-held-out \(R^2\) may be
inflated by general lexical preferences).

The second measurement evaluates the probe on the attested set. Since
the probe has seen only binomials the model has not encountered (or, for
the larger models, has encountered only rarely), its prediction
\(\hat{y}\) for an attested binomial approximates abstract knowledge and
cannot reflect the probe (or the LLM) having memorized that binomial. To
estimate how much of the model's preference for attested binomials each
kind of knowledge drives, we fit a Bayesian regression in \emph{brms}
\citep{burkner2017brms} with default priors. The outcome is
\(y_{\text{true}}\); \(\hat{y}\) stands in for abstract preferences;
\(\text{RelFreq}\) is the centered proportion of occurrences in
alphabetical ordering (\(0.5\) = always alphabetical, \(0\) = evenly
split, \(-0.5\) = always nonalphabetical); and \(\text{log(Frequency)}\)
is the log count of the binomial in either ordering in
training:\footnote{Frequency is each binomial's occurrences in the
  model's own training corpus: exact counts for BabyLM
  \citep{warstadt-etal-2023-findings} and Pythia, and infini-gram Pile
  counts \citep{gao2020pile, liu2024infinigram} standing in as a proxy
  for the rest. Appendix~\ref{sec-appendix-corpus-freq} gives the
  distributions.}

\begin{equation}\phantomsection\label{eq-relfreq}{
\begin{aligned}
& y_{\text{true}} \sim \hat{y} * \text{log(Frequency)} \\ & \quad + \text{RelFreq} * \text{log(Frequency)} \\ & \log(\sigma) \sim \text{log(Frequency)}
\end{aligned}
}\end{equation}

\(y_{\text{true}}\) and \(\hat{y}\), which are properties of the model,
are centered and scaled within each fit; \(\text{RelFreq}\) and
\(\text{log(Frequency)}\), which are properties of the corpus, keep
their own units, with \(\text{log(Frequency)}\) centered (Appendix
\ref{sec-appendix-relfreq}). Because residual spread in
\(y_{\text{true}}\) decreases with frequency, \(\sigma\) is modeled as a
function of \(\text{log(Frequency)}\).\footnote{A model with a constant
  \(\sigma\) yields nearly identical estimates, and the results are
  qualitatively unchanged (Appendix \ref{sec-appendix-relfreq}).}
Following \citet{houghtonTaskdependentConsequencesDisfluency2024}, we
report each coefficient's estimate, 95\% credible interval, and
percentage of posterior samples greater than zero.

\section{Experiment 1: BabyLM Representations}\label{sec-exp1}

In this first experiment, we probe three BabyLMs (125M, 350M, and 1.3B
parameters)\footnote{The BabyLM models used here are OPT-based models
  trained for 20 epochs by
  \citet{houghton2026holisticstorageverbupphrases} on the BabyLM v3
  corpus \citep[see also][]{warstadt-etal-2023-findings}.} at their
final training checkpoint. Because these models were trained on an
amount of data comparable to humans, and because the novel set excludes
binomials in their training corpus, they give the cleanest test of
whether a language model encodes abstract binomial ordering preferences.

\subsection{Results}\label{results}

\subsubsection{Probe Performance}\label{probe-performance}

Figure~\ref{fig-r2-babylm} shows cross-validated probe R² for the three
BabyLMs; full numerical results are in Appendix \ref{sec-appendix-exp1}.
Control R² was near zero throughout. Binomial-held-out R² ranges from
0.04 to 0.13, and word-held-out R² is consistently lower, ranging from
0.04 to 0.10. Because the BabyLMs never encountered these binomials in
training, this confirms that their ordering preferences for novel
binomials are driven by systematic, abstract preferences, even in the
absence of any item-specific knowledge of the binomials themselves.
These preferences are also not an arbitrary consequence of one set of
weights: the three BabyLMs agree on their preferences for the same novel
binomials (\(r = 0.50\), against a shuffled baseline of
\(r \approx 0.00\)), as do models from different families and corpora
(\(r = 0.63\); Appendix \ref{sec-appendix-exp1}). The lower
word-held-out R² reflects a lexical generalization cost: some of the
preference signal is tied to word identity rather than being fully
abstract. R² falls monotonically with model size under both attention
conditions (0.13 at 125M to 0.07 at 1.3B under full context), and full
context yields higher binomial-held-out R² than attention-zeroing in all
three models.

\begin{figure}

\centering{

\pandocbounded{\includegraphics[keepaspectratio]{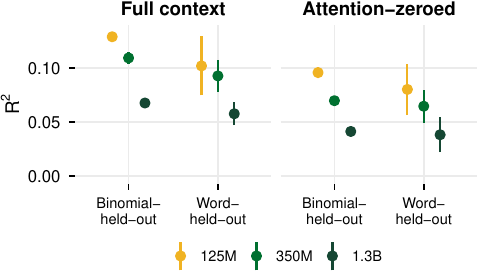}}

}

\caption{\label{fig-r2-babylm}Cross-validated probe R² at the final
hidden layer for the BabyLM models, binomial level, by attention
condition. Bars = ±1 SD across 10 folds.}

\end{figure}%

\subsubsection{Abstract and Item-Specific
Contributions}\label{abstract-and-item-specific-contributions}

\begin{figure}

\centering{

\pandocbounded{\includegraphics[keepaspectratio]{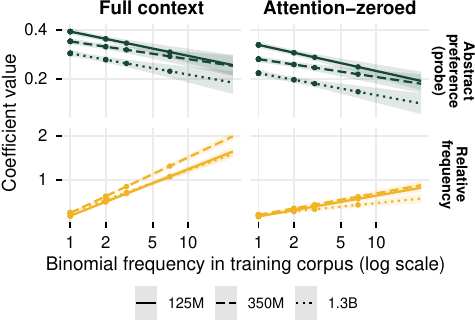}}

}

\caption{\label{fig-relfreq-babylm}Estimated effects of abstract
preferences (top) and relative frequency (bottom) on the BabyLMs'
ordering preferences across binomial frequency, from
Equation~\ref{eq-relfreq}. Bands are 95\% credible intervals.}

\end{figure}

Figure~\ref{fig-relfreq-babylm} shows the effects of abstract
preferences and relative frequency on the BabyLMs' ordering preferences,
as estimated by Equation~\ref{eq-relfreq}, at each binomial frequency.
Both abstract preferences and relative corpus frequency predict the
model's ordering preference, and both do so credibly in all three models
(full coefficients are in Appendix~\ref{sec-appendix-relfreq}). The
effect of relative frequency is stronger for high-frequency binomials,
and the effect of abstract preferences is weaker for them: the
interaction between abstract preferences and overall frequency is
credibly negative in all three models.

Zeroing out attention reduces the effects of both abstract preferences
and relative frequency for the BabyLMs, but leaves the interaction
between abstract preferences and overall frequency essentially the same.
Abstract preferences are therefore a slightly \emph{worse} predictor of
ordering preferences for high-frequency binomials under both attention
conditions.

\section{Experiment 2: Cross-Family Final-Layer
Representations}\label{sec-exp2}

Experiment 1 demonstrates that binomial ordering preferences within the
BabyLMs are driven by both abstract and item-specific knowledge. Those
models are small in both number of parameters and number of tokens in
their training data, so Experiment 2 applies the same probe to 13
further models across four large-scale families: Pythia, GPT-2, OLMo,
and Llama, with the BabyLM results carried over for comparison.

\subsection{Results}\label{results-1}

\subsubsection{Probe Performance}\label{probe-performance-1}

\begin{figure*}[t]

\centering{

\pandocbounded{\includegraphics[keepaspectratio]{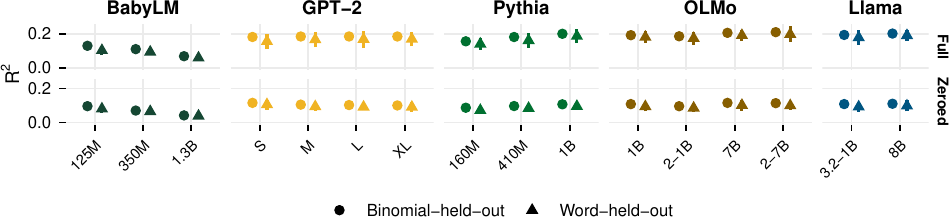}}

}

\caption{\label{fig-r2}Cross-validated R² for all 16 models by attention
condition (top = full context; bottom = attention-zeroed) and split
(circles = binomial-held-out; triangles = word-held-out). Bars = ±1 SD
across 10 folds.}

\end{figure*}

Figure~\ref{fig-r2} shows both cross-validation splits for all 16
models; full numbers, control probes, and the word-level replication are
in Appendix \ref{sec-appendix-exp2}. Control R² was near zero
throughout. All large-scale models substantially outperform BabyLM
(full-context binomial-held-out R² of 0.16 to 0.21 against 0.07 to
0.13), and word-held-out R² is again consistently lower than
binomial-held-out. Attention-zeroing lowers binomial-held-out R² in all
16 models, most in the 7B and 8B models and in Pythia-1B. The effect of
model size varies by family: R² rises with parameters in Pythia and
OLMo, is flat across GPT-2, and falls in BabyLM.

\subsubsection{Abstract and Item-Specific
Contributions}\label{abstract-and-item-specific-contributions-1}

\begin{figure}[t]

\centering{

\pandocbounded{\includegraphics[keepaspectratio]{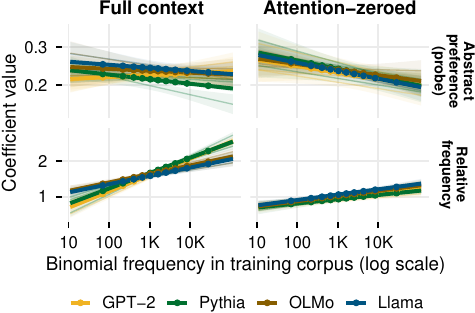}}

}

\caption{\label{fig-relfreq-pile}Estimated effects of abstract
preferences (top) and relative frequency (bottom) on the large-scale
models' ordering preferences across binomial frequency, from
Equation~\ref{eq-relfreq}. Faint lines are individual models with their
95\% credible intervals; bold lines are the mean within each family.}

\end{figure}

Figure~\ref{fig-relfreq-pile} shows the effects of abstract preferences
and relative frequency on the large-scale models' ordering preferences,
as estimated by Equation~\ref{eq-relfreq}, at each binomial frequency.
As in the BabyLMs, there is an effect of both abstract preferences and
relative frequency for all models. Further, the effect of relative
frequency is stronger for frequent binomials compared to infrequent
ones. Unlike the BabyLMs, however, the effect of abstract preferences is
largely unmoderated by frequency, the same pattern
\citet{morgan2024productiveknowledgeitemspecific} find for human
ordering preferences. Its interaction with overall frequency is credibly
negative in only three large-scale models (Pythia-160M, OLMo-2-7B, and
Llama-3-8B) and credibly \emph{positive} in GPT-2.

Zeroing out attention mitigates the effect of relative frequency
substantially for both the main effect and the interaction with overall
frequency, though both remain credible. Further, the effect of abstract
preferences \emph{increases} in nine of the thirteen large-scale models.
The interaction effect between abstract preferences and overall
frequency grows more negative in all but two (Pythia-160M and
OLMo-2-7B), and becomes credibly negative in ten of the thirteen. In
other words, the effect of abstract preferences is generally stronger
with attention zeroed out, but this increase is weaker for
high-frequency binomials. This differs from the BabyLMs, where zeroing
out attention weakens abstract preferences as well as relative
frequency; we return to possible explanations for this contrast in the
Discussion and Conclusion section.

\section{Experiment 3: Developmental Trajectories}\label{sec-exp3}

Experiments 1 and 2 establish that language models learn both abstract
and item-specific knowledge of binomials, but not how either develops
during training. We turn to this in Experiment 3.

The probe, inputs, attention conditions, and cross-validation splits are
as described previously. We refit Equation~\ref{eq-relfreq} at each
saved checkpoint of the three BabyLM models and the three Pythia models,
in both attention conditions.

\subsection{Results}\label{results-2}

\begin{figure}[t]

\centering{

\pandocbounded{\includegraphics[keepaspectratio]{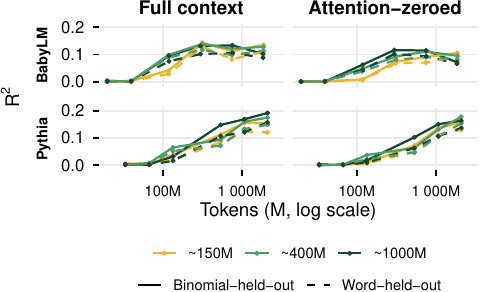}}

}

\caption{\label{fig-checkpoints}Cross-validated probe R² across BabyLM
and Pythia training checkpoints, by attention condition and
cross-validation split. Control R² \(\approx\) 0.}

\end{figure}

Probe \(R^2\) trajectories are shown in Figure~\ref{fig-checkpoints} and
the \emph{brms} model results in Figure~\ref{fig-ckpt-sources}; full
numerical and word-level results are in Appendix
\ref{sec-appendix-exp3}. Binomial-held-out R² begins at essentially zero
in every model and rises with training, to 0.13--0.14 by mid-training in
the BabyLMs (after which the 1.3B drops to 0.10) and to 0.15--0.19 by
2097M tokens in Pythia. Full context exceeds attention-zeroing at the
final checkpoint in all three BabyLMs, while in Pythia-160M and
Pythia-410M the two conditions end close together.

The effect of relative frequency is small across the first three
checkpoints of every model, never exceeding 0.29 (compared to a maximum
value of 1.03) across training.\footnote{This is a tokenization
  artifact: for about 2\% of binomials the two orderings segment into
  different numbers of tokens, which at initialization creates a
  systematic preference. Excluding these items eliminates both
  relative-frequency effects at step 0 and leaves the fully trained fits
  unchanged (Appendix \ref{sec-appendix-tokenization}).} From the fourth
checkpoint it is credibly positive in every model and climbs thereafter
to 0.353, 0.447, and 0.512 in the three BabyLM models, and to 0.995,
0.914, and 1.031 in the three Pythia models.

At the fourth checkpoint, the first at which relative frequency is
credibly positive in every model, attention-zeroing removes none of the
effect. In other words, the item-specific information present at that
point is carried entirely by the lexical representations. As training
continues, an increasing share of it is carried by the phrasal
representation, as shown by the amount of the relative-frequency effect
that zeroing out cross-word attention removes. After the fourth
checkpoint, that amount rises to 13--21\% by the last in the three
Pythia models and 27--42\% in the three BabyLM models, and reaches
30--47\% in the fully trained large-scale models. The interaction effect
between relative frequency and overall frequency follows the same
course, reaching 0.191, 0.288, and 0.351 in the BabyLMs, and 0.121,
0.104, and 0.130 in the Pythia models. We revisit this point in the
Discussion and Conclusion section.

The effect of abstract preferences follows its own course. It rises
across training in both families and in both conditions, from near zero
at the earliest checkpoints to 0.374, 0.364, and 0.324 in the three
BabyLM models, and to 0.310, 0.326, and 0.327 in the three Pythia
models, with most reaching their maximum a checkpoint or two before the
end. Attention-zeroing lowers this effect without changing its
qualitative pattern. The interaction effect between abstract preferences
and overall frequency emerges late in both attention conditions, so
unlike the corresponding relative-frequency interaction, it is
essentially untouched by zeroing out attention. A small effect of
abstract preferences is nonetheless present at step 0 under full
context, before the models have seen any data.\footnote{This effect
  reflects lexical overlap between the probe training set and the
  attested set, and in Pythia also an architectural difference; it has
  no bearing on the present results (Appendix \ref{sec-appendix-init}).}

\begin{figure}[t]

\centering{

\pandocbounded{\includegraphics[keepaspectratio]{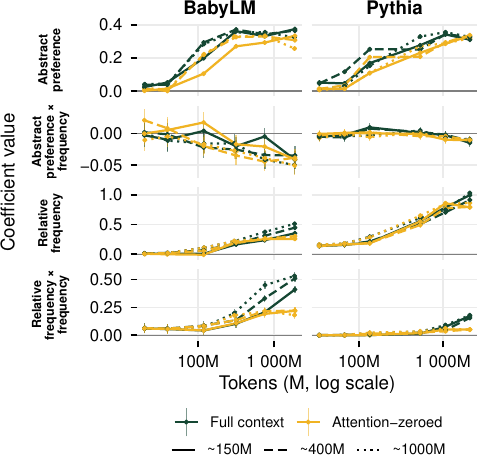}}

}

\caption{\label{fig-ckpt-sources}All four terms of
Equation~\ref{eq-relfreq} across training, with 95\% credible intervals.
Rows are the two sources and their interactions with overall frequency;
color marks the attention condition and linetype the model size.}

\end{figure}%

\section{Discussion and Conclusion}\label{discussion-and-conclusion}

The present study examined whether the ordering preferences of language
models are driven by abstract or item-specific knowledge, and how that
knowledge develops over training. Across 16 models from five families,
they are driven by both. Preferences generalize to binomials that are
absent from a model's training corpus (BabyLMs) or rare in it
(large-scale models), even to binomials with distinct words, while a
binomial's relative frequency contributes over and above these abstract
preferences, more so for frequent binomials. Zeroing out cross-word
attention removes only part of that contribution, suggesting that
item-specific knowledge is encoded in lexical as well as phrasal
representations.

Our results provide an answer to the question left open by
\citet{houghton2025role}: models do have abstract preferences, but ones
that analyses using human constraints failed to find. These preferences
are not an automatic consequence of probing a network's own
representations: an untrained model also assigns every binomial a
preference, yet the probe recovers almost none of it, and trained models
from different families agree on their preferences for the same novel
binomials. Language model representations thus contain both abstract and
item-specific knowledge, as human representations do, but the abstract
preferences they learn differ from human ones. Two properties of
language models may contribute to this difference: models receive their
input as subword tokens, so phonological constraints such as length or
stress are available to them only indirectly, and human ordering
preferences rely heavily on semantic constraints such as power and
perceptual markedness \citep{benor2006, morgan2016}, which may be harder
to learn from text than regularities over word forms. What the models'
preferences are, and why they differ from human ones, remains open;
interpretability methods
\citep{bricken2023monosemanticity, templeton2024scaling, ameisen2025circuit, pluth2026mechanistic}
offer a promising way to answer these questions.

The attention intervention also affects abstract preferences differently
in the two groups of models: it weakens their effect in the BabyLMs, but
leaves it largely intact, and in most cases slightly strengthens it, in
the large-scale models. One possible explanation is that the BabyLMs saw
each attested binomial in the same few sentences many times over 20
epochs, so part of their abstract preferences may have become entrenched
in the phrasal representations that attention-zeroing removes. The
large-scale models, which encountered each binomial in many different
contexts, may instead keep those preferences in the representations of
individual words. This would be in line with evidence that repeated
training on the same data leads transformers to rely increasingly on
context-specific information
\citep{kapatsinski2026transformersperformadaptive}.

Finally, the attention intervention also sheds light on how
item-specific information is represented. Zeroing out cross-word
attention mitigates but does not eliminate the contribution of relative
frequency: at the first checkpoint where relative frequency predicts the
model's preferences, it removes none of that contribution, and the
amount it removes then increases over training. Item-specific
information is therefore not exclusively stored as a holistic
representation of the binomial; repeated exposure to a binomial may also
shift the representations of its individual words, so that a word
encountered overwhelmingly in first position comes to encode that
tendency on its own. Such information is still item-specific, since it
concerns particular words rather than a general constraint, but it no
longer requires the model to represent the specific binomial.
Item-specific knowledge thus shifts the lexical representations before
the phrasal one, paralleling findings in humans that words experienced
frequently in specific contexts come to reflect that experience outside
those contexts
\citep{kapatsinski2026lexical, raymondBrown2012frequency, raymondBrownHealy2016cumulative}.
More broadly, both kinds of knowledge arise without separate mechanisms
built into the learner: they are carried within the same distributed
representations.

\section*{Limitations}\label{limitations}
\addcontentsline{toc}{section}{Limitations}

The novel binomials were selected to be absent from BabyLM's training
corpus, so they are genuinely novel only for the three BabyLM models;
indexed against Dolma \citep{dolma}, a trillion-token corpus, roughly
98.4\% occur at non-zero frequency. For the thirteen large-scale models,
then, the probe is trained on infrequent attested binomials, not unseen
ones. This is why Experiment 1 anchors the interpretation. Corpus
frequency is likewise an exact measure of what the model saw only for
BabyLM and Pythia; for GPT-2, OLMo, and Llama, Pile counts stand in as a
proxy for web-scale exposure.

The two main effects in Equation~\ref{eq-relfreq} are also not measured
on equal footing, which is why we treat the ordering between them as
soft evidence. \(\hat{y}\) is a fitted probe at that checkpoint, so it
tracks whatever the model currently encodes. Relative frequency is a
fixed corpus statistic measured with error, and measurement error in a
predictor pulls its coefficient toward zero. It is also computed over
the whole training corpus rather than over what the model has seen by
that checkpoint, so early on it describes text the model has not
encountered yet.

Additionally, the results are limited to English and to a single
construction. However, we believe that the depth of the analyses
conducted more than compensates for the single language and single
construction limitation, and we look forward to extending these results
to additional constructions and additional languages.

The present study also establishes that models learn abstract ordering
preferences, but not what those preferences consist of. It therefore
cannot say whether they capture a generalization that linguists would
consider meaningful, or a regularity of a less interesting kind, such as
a property of how words happen to be tokenized. Identifying these
preferences is a goal for future work.

Finally, the attention-zeroing method separates additive from
non-additive information, not abstract from item-specific information
directly. The two line up only if abstract constraints can be stated
over each word on its own. Most of the constraints in \citet{morgan2016}
can be: relative word length or frequency compares two quantities that
each word carries by itself, so an additive representation preserves
them. Avoiding a stress clash across the boundary, on the other hand, is
abstract and generalizable, but attention-zeroing would likely remove
it.

\bibliography{references}

@inproceedings{hewitt-liang-2019-designing,
    title = "Designing and Interpreting Probes with Control Tasks",
    author = "Hewitt, John  and
      Liang, Percy",
    editor = "Inui, Kentaro  and
      Jiang, Jing  and
      Ng, Vincent  and
      Wan, Xiaojun",
    booktitle = "Proceedings of the 2019 Conference on Empirical Methods in Natural Language Processing and the 9th International Joint Conference on Natural Language Processing (EMNLP-IJCNLP)",
    month = nov,
    year = "2019",
    address = "Hong Kong, China",
    publisher = "Association for Computational Linguistics",
    url = "https://aclanthology.org/D19-1275/",
    doi = "10.18653/v1/D19-1275",
    pages = "2733--2743"
}

@inproceedings{warstadt-etal-2023-findings,
    title = "Findings of the {B}aby{LM} Challenge: Sample-Efficient Pretraining on Developmentally Plausible Corpora",
    author = "Warstadt, Alex  and
      Mueller, Aaron  and
      Choshen, Leshem  and
      Wilcox, Ethan  and
      Zhuang, Chengxu  and
      Ciro, Juan  and
      Mosquera, Rafael  and
      Paranjabe, Bhargavi  and
      Williams, Adina  and
      Linzen, Tal  and
      Cotterell, Ryan",
    editor = "Warstadt, Alex  and
      Mueller, Aaron  and
      Choshen, Leshem  and
      Wilcox, Ethan  and
      Zhuang, Chengxu  and
      Ciro, Juan  and
      Mosquera, Rafael  and
      Paranjabe, Bhargavi  and
      Williams, Adina  and
      Linzen, Tal  and
      Cotterell, Ryan",
    booktitle = "Proceedings of the BabyLM Challenge at the 27th Conference on Computational Natural Language Learning",
    month = dec,
    year = "2023",
    address = "Singapore",
    publisher = "Association for Computational Linguistics",
    url = "https://aclanthology.org/2023.conll-babylm.1/",
    doi = "10.18653/v1/2023.conll-babylm.1",
    pages = "1--34"
}

@Article{burkner2017brms,
  title = {{brms}: An {R} Package for {Bayesian} Multilevel Models
    Using {Stan}},
  author = {Paul-Christian Bürkner},
  journal = {Journal of Statistical Software},
  year = {2017},
  volume = {80},
  number = {1},
  pages = {1--28},
  doi = {10.18637/jss.v080.i01},
  encoding = {UTF-8},
}

@misc{gao2020pile,
      title={The Pile: An 800{GB} Dataset of Diverse Text for Language Modeling},
      author={Leo Gao and Stella Biderman and Sid Black and Laurence Golding and Travis Hoppe and Charles Foster and Jason Phang and Horace He and Anish Thite and Noa Nabeshima and Shawn Presser and Connor Leahy},
      year={2020},
      eprint={2101.00027},
      archivePrefix={arXiv},
      primaryClass={cs.CL},
      url={https://arxiv.org/abs/2101.00027},
}

@article{dolma,
  title={Dolma: An open corpus of three trillion tokens for language model pretraining research},
  author={Soldaini, Luca and Kinney, Rodney and Bhagia, Akshita and Schwenk, Dustin and Atkinson, David and Authur, Russell and Bogin, Ben and Chandu, Khyathi and Dumas, Jennifer and Elazar, Yanai and others},
  journal={arXiv preprint arXiv:2402.00159},
  year={2024}
}

@article{morgan2016,
	title = {Abstract knowledge versus direct experience in processing of binomial expressions},
	author = {Morgan, Emily and Levy, Roger},
	year = {2016},
	date = {2016},
	journal = {Cognition},
	pages = {384--402},
	volume = {157},
	doi = {10.1016/j.cognition.2016.09.011},
	url = {http://dx.doi.org/10.1016/j.cognition.2016.09.011},
	note = {PMID: 27776281
Publisher: The Authors}
}

@article{benor2006,
	title = {The chicken or the egg? A probabilistic analysis of english binomials},
	author = {Benor, Sarah Bunin and Levy, Roger},
	year = {2006},
	date = {2006},
	journal = {Language},
	pages = {233--278},
	volume = {82},
	number = {2},
	doi = {10.1353/lan.2006.0077}
}

@inproceedings{morgan2015,
	title = {Modeling idiosyncratic preferences: How generative knowledge and expression frequency jointly determine language structure.},
	author = {Morgan, Emily and Levy, Roger},
	booktitle = {Proceedings of the Annual Meeting of the Cognitive Science Society},
	year = {2015},
	volume = {37}
}

@misc{houghton2026holisticstorageverbupphrases,
      title={The Holistic Storage of Verb+Up Phrases in Text-based and Audio-based Language Models}, 
      author={Zachary Nicholas Houghton and Yu Zhou and Dan Pluth and Jordan Hosier and Vijay K. Gurbani},
      year={2026},
      eprint={2606.13993},
      archivePrefix={arXiv},
      primaryClass={cs.CL},
      url={https://arxiv.org/abs/2606.13993}, 
}

@misc{merity2016pointer,
    title={Pointer Sentinel Mixture Models},
    author={Stephen Merity and Caiming Xiong and James Bradbury and Richard Socher},
    year={2016},
    eprint={1609.07843},
    archivePrefix={arXiv},
    primaryClass={cs.CL}
}

@inproceedings{houghton2025role,
  title={The role of abstract representations and observed preferences in the ordering of binomials in large language models},
  author={Houghton, Zachary Nicholas and Sagae, Kenji and Morgan, Emily},
  booktitle={Proceedings of the 63rd Annual Meeting of the Association for Computational Linguistics (Volume 2: Short Papers)},
  pages={695--702},
  year={2025}
}

@inproceedings{geva-etal-2023-dissecting,
    title = "Dissecting Recall of Factual Associations in Auto-Regressive Language Models",
    author = "Geva, Mor  and
      Bastings, Jasmijn  and
      Filippova, Katja  and
      Globerson, Amir",
    editor = "Bouamor, Houda  and
      Pino, Juan  and
      Bali, Kalika",
    booktitle = "Proceedings of the 2023 Conference on Empirical Methods in Natural Language Processing",
    month = dec,
    year = "2023",
    address = "Singapore",
    publisher = "Association for Computational Linguistics",
    url = "https://aclanthology.org/2023.emnlp-main.751/",
    doi = "10.18653/v1/2023.emnlp-main.751",
    pages = "12216--12235"
}

@inproceedings{wang2023interpretability,
  author       = {Kevin Ro Wang and
                  Alexandre Variengien and
                  Arthur Conmy and
                  Buck Shlegeris and
                  Jacob Steinhardt},
  title        = {Interpretability in the Wild: a Circuit for Indirect Object Identification
                  in {GPT-2} Small},
  booktitle    = {The Eleventh International Conference on Learning Representations,
                  {ICLR} 2023, Kigali, Rwanda, May 1-5, 2023},
  publisher    = {OpenReview.net},
  year         = {2023},
  url          = {https://openreview.net/forum?id=NpsVSN6o4ul}
}

@article{liu2024infinigram,
  author       = {Jiacheng Liu and
                  Sewon Min and
                  Luke Zettlemoyer and
                  Yejin Choi and
                  Hannaneh Hajishirzi},
  title        = {Infini-gram: Scaling Unbounded n-gram Language Models to a Trillion
                  Tokens},
  journal      = {CoRR},
  volume       = {abs/2401.17377},
  year         = {2024},
  url          = {https://doi.org/10.48550/arXiv.2401.17377},
  doi          = {10.48550/ARXIV.2401.17377},
  eprinttype   = {arXiv},
  eprint       = {2401.17377}
}

@inproceedings{kitaev-klein-2018-constituency,
    title = "Constituency Parsing with a Self-Attentive Encoder",
    author = "Kitaev, Nikita  and
      Klein, Dan",
    editor = "Gurevych, Iryna  and
      Miyao, Yusuke",
    booktitle = "Proceedings of the 56th Annual Meeting of the Association for Computational Linguistics (Volume 1: Long Papers)",
    month = jul,
    year = "2018",
    address = "Melbourne, Australia",
    publisher = "Association for Computational Linguistics",
    url = "https://aclanthology.org/P18-1249/",
    doi = "10.18653/v1/P18-1249",
    pages = "2676--2686"
}

@inproceedings{kitaev-etal-2019-multilingual,
    title = "Multilingual Constituency Parsing with Self-Attention and Pre-Training",
    author = "Kitaev, Nikita  and
      Cao, Steven  and
      Klein, Dan",
    editor = "Korhonen, Anna  and
      Traum, David  and
      M{\`a}rquez, Llu{\'i}s",
    booktitle = "Proceedings of the 57th Annual Meeting of the Association for Computational Linguistics",
    month = jul,
    year = "2019",
    address = "Florence, Italy",
    publisher = "Association for Computational Linguistics",
    url = "https://aclanthology.org/P19-1340/",
    doi = "10.18653/v1/P19-1340",
    pages = "3499--3505"
}

@misc{spacy2,
  title     = {{spaCy}: Industrial-strength Natural Language Processing in Python},
  author    = {Honnibal, Matthew and Montani, Ines and Van Landeghem, Sofie and Boyd, Adriane},
  year      = {2020},
  howpublished = {Zenodo},
  doi       = {10.5281/zenodo.1212303},
  url       = {https://doi.org/10.5281/zenodo.1212303}
}

@article{berkoChildsLearningEnglish1958,
	title = {The Child's Learning of English Morphology},
	author = {Berko, Jean},
	year = {1958},
	month = {08},
	date = {1958-08},
	journal = {{\emph{WORD}}},
	pages = {150--177},
	volume = {14},
	number = {2-3},
	doi = {10.1080/00437956.1958.11659661},
	url = {http://www.tandfonline.com/doi/full/10.1080/00437956.1958.11659661},
	langid = {en}
}

@article{morgan2024productiveknowledgeitemspecific,
	title = {Productive knowledge and item-specific knowledge trade off as a function of frequency in multiword expression processing},
	author = {Morgan, Emily and Levy, Roger},
	year = {2024},
	date = {2024},
	journal = {Language},
	pages = {e195--e224},
	volume = {100},
	number = {4},
	url = {https://muse.jhu.edu/pub/24/article/947046}
}

@inproceedings{houghton2023doespredictabilitydrive,
	title = {Does Predictability Drive the Holistic Storage of Compound Nouns?},
	author = {Houghton, Zachary Nicholas and Morgan, Emily},
	booktitle = {Proceedings of the Annual Meeting of the Cognitive Science Society},
	year = {2023},
	volume = {45},
	url = {https://escholarship.org/uc/item/7kz7w10b}
}

@inproceedings{houghton2024frequencydependentpreferenceextremity,
	title = {Frequency-dependent preference extremity arises from a noisy-channel processing model},
	author = {Houghton, Zachary Nicholas and Morgan, Emily},
	booktitle = {Proceedings of the Annual Meeting of the Cognitive Science Society},
	year = {2024},
	volume = {46},
	url = {https://escholarship.org/uc/item/5bj443rz}
}

@mastersthesis{houghton2025boltsnutslanguage,
	title = {The Bolts and Nuts of Language Processing: An Investigation into the Noisy-channel Processing of Binomials},
	author = {Houghton, Zachary Nicholas},
	school = {University of California, Davis},
	year = {2025},
	url = {https://search.proquest.com/openview/48f06dad467d78a128dc477700ab1b34/1?pq-origsite=gscholar&cbl=18750&diss=y}
}

@phdthesis{houghton2025multiwordrepresentationsminds,
	title = {Multi-Word Representations in Minds and Models: Investigating the Storage of Multi-Word Phrases in Humans and Large Language Models},
	author = {Houghton, Zachary Nicholas},
	school = {University of California, Davis},
	year = {2025},
	url = {https://escholarship.org/uc/item/0rx6d0tf}
}

@misc{houghton2026exemplarsdisguisepure,
      title={Exemplars in Disguise: Pure Exemplar Models Mimic Abstraction-First Learning},
      author={Zachary Nicholas Houghton and Vsevolod Kapatsinski},
      year={2026},
      eprint={2608.00821},
      archivePrefix={arXiv},
      primaryClass={cs.CL},
      url={https://arxiv.org/abs/2608.00821}
}

@article{stembergerAreInflectedForms2004,
	title = {Are inflected forms stored in the lexicon},
	author = {Stemberger, Joseph P. and MacWhinney, Brian},
	year = {2004},
	date = {2004},
	journal = {Morphology: Critical concepts in linguistics},
	pages = {107{\textendash}122},
	volume = {6},
	url = {https://books.google.com/books?hl=en&lr=&id=bGl0aKBld3cC&oi=fnd&pg=PA107&dq=stemberger+2004+inflected&ots=RdvzVaC_NS&sig=0DJV8gUVaoZv_COZqcLXOu5_evU}
}

@article{stembergerFrequencyLexicalStorage1986,
	title = {Frequency and the lexical storage of regularly inflected forms},
	author = {Stemberger, Joseph Paul and MacWhinney, Brian},
	year = {1986},
	month = {01},
	date = {1986-01},
	journal = {Memory \& Cognition},
	pages = {17--26},
	volume = {14},
	number = {1},
	doi = {10.3758/BF03209225},
	url = {http://link.springer.com/10.3758/BF03209225},
	langid = {en}
}

@article{bybee1999usagebasedphonology,
	title = {Usage-based phonology},
	author = {Bybee, Joan},
	year = {1999},
	date = {1999},
	journal = {Functionalism and formalism in linguistics},
	pages = {211{\textendash}242},
	volume = {1},
	url = {https://www.torrossa.com/gs/resourceProxy?an=5001357&publisher=FZ4850#page=218}
}

@incollection{kapatsinskiFrequencyEmergencePrefabs2009,
	title = {Frequency and the emergence of prefabs: Evidence from monitoring},
	author = {Kapatsinski, Vsevolod and Radicke, Joshua},
	booktitle = {Formulaic Language, Volume 2: Acquisition, Loss, Psychological Reality, and Functional Explanations},
	series = {Typological Studies in Language},
	volume = {83},
	publisher = {John Benjamins Publishing Company},
	pages = {499--522},
	year = {2009},
	doi = {10.1075/tsl.83.14kap}
}

@article{bock1986syntacticpersistencelanguage,
	title = {Syntactic persistence in language production},
	author = {Bock, J. Kathryn},
	year = {1986},
	month = {07},
	date = {1986-07-01},
	journal = {Cognitive Psychology},
	pages = {355--387},
	volume = {18},
	number = {3},
	doi = {10.1016/0010-0285(86)90004-6},
	url = {https://www.sciencedirect.com/science/article/pii/0010028586900046}
}

@article{meyer1971facilitationrecognizingpairs,
	title = {Facilitation in recognizing pairs of words: evidence of a dependence between retrieval operations.},
	author = {Meyer, David E. and Schvaneveldt, Roger W.},
	year = {1971},
	date = {1971},
	journal = {Journal of experimental psychology},
	pages = {227},
	volume = {90},
	number = {2},
	url = {https://psycnet.apa.org/record/1972-04123-001}
}

@inproceedings{lasriSubjectVerbAgreement2022,
    title = "Subject Verb Agreement Error Patterns in Meaningless Sentences: Humans vs. {BERT}",
    author = "Lasri, Karim  and
      Seminck, Olga  and
      Lenci, Alessandro  and
      Poibeau, Thierry",
    booktitle = "Proceedings of the 29th International Conference on Computational Linguistics",
    month = oct,
    year = "2022",
    address = "Gyeongju, Republic of Korea",
    publisher = "International Committee on Computational Linguistics",
    url = "https://aclanthology.org/2022.coling-1.4/",
    pages = "37--43"
}

@inproceedings{misraLanguageModelsLearn2024,
    title = "Language Models Learn Rare Phenomena from Less Rare Phenomena: The Case of the Missing {AANN}s",
    author = "Misra, Kanishka  and
      Mahowald, Kyle",
    editor = "Al-Onaizan, Yaser  and
      Bansal, Mohit  and
      Chen, Yun-Nung",
    booktitle = "Proceedings of the 2024 Conference on Empirical Methods in Natural Language Processing",
    month = nov,
    year = "2024",
    address = "Miami, Florida, USA",
    publisher = "Association for Computational Linguistics",
    url = "https://aclanthology.org/2024.emnlp-main.53/",
    doi = "10.18653/v1/2024.emnlp-main.53",
    pages = "913--929"
}

@article{yaoBothDirectIndirect2025,
  author       = {Qing Yao and
                  Kanishka Misra and
                  Leonie Weissweiler and
                  Kyle Mahowald},
  title        = {Both Direct and Indirect Evidence Contribute to Dative Alternation
                  Preferences in Language Models},
  journal      = {CoRR},
  volume       = {abs/2503.20850},
  year         = {2025},
  url          = {https://doi.org/10.48550/arXiv.2503.20850},
  doi          = {10.48550/ARXIV.2503.20850},
  eprinttype   = {arXiv},
  eprint       = {2503.20850}
}

@article{mccoy2023howmuchlanguage,
	title = {How much do language models copy from their training data? evaluating linguistic novelty in text generation using raven},
	author = {McCoy, R. Thomas and Smolensky, Paul and Linzen, Tal and Gao, Jianfeng and Celikyilmaz, Asli},
	year = {2023},
	date = {2023},
	journal = {Transactions of the Association for Computational Linguistics},
	pages = {652{\textendash}670},
	volume = {11},
	url = {https://direct.mit.edu/tacl/article/doi/10.1162/tacl_a_00567/116616}
}

@article{bybeeEffectUsageDegrees1999,
	title = {The effect of usage on degrees of constituency: the reduction of don't in English},
	author = {Bybee, Joan and Scheibman, Joanne},
	year = {1999},
	month = {01},
	date = {1999-01-01},
	journal = {Linguistics},
	volume = {37},
	number = {4},
	doi = {10.1515/ling.37.4.575},
	url = {https://www.degruyter.com/document/doi/10.1515/ling.37.4.575/html}
}

@article{pluth2026mechanistic,
  title={On the Interpretability of {Whisper} Encodings Using Sparse Autoencoders},
  author={Pluth, Dan and Houghton, Zachary Nicholas and Zhou, Yu and Gurbani, Vijay K.},
  journal={arXiv preprint arXiv:2605.12225},
  year={2026}
}

@article{kapatsinski2026lexical,
  title={Lexical Frequency and Diffusion},
  author={Kapatsinski, Vsevolod},
  journal={The Wiley Blackwell Companion to Diachronic and Historical Linguistics},
  pages={1--24},
  year={2026},
  publisher={Wiley Online Library}
}

@incollection{raymondBrown2012frequency,
  title={Are effects of word frequency effects of context of use? An analysis of initial fricative reduction in {Spanish}},
  author={Raymond, William D. and Brown, Esther L.},
  booktitle={Frequency Effects in Language Learning and Processing},
  editor={Gries, Stefan Th. and Divjak, Dagmar},
  publisher={Mouton de Gruyter},
  address={Berlin},
  pages={35--52},
  year={2012},
  doi={10.1515/9783110274059.35}
}

@article{raymondBrownHealy2016cumulative,
  title={Cumulative context effects and variant lexical representations: Word use and {English} final t/d deletion},
  author={Raymond, William D. and Brown, Esther L. and Healy, Alice F.},
  journal={Language Variation and Change},
  volume={28},
  number={2},
  pages={175--202},
  year={2016},
  doi={10.1017/S0954394516000041}
}

@book{jespersenPhilosophyGrammar1924,
	title = {The {Philosophy} of {Grammar}},
	author = {Jespersen, Otto},
	year = {1924},
	date = {1924},
	publisher = {George Allen \& Unwin},
	address = {London},
	langid = {en}
}

@article{houghton2026everyone,
  title={Everyone Was Right: Lexical Representations in Language Models Are Both Abstract and Holistic},
  author={Houghton, Zachary Nicholas and Zhou, Yu and Pluth, Dan and Gurbani, Vijay K and Kapatsinski, Vsevolod},
  journal={arXiv preprint arXiv:2610.17538},
  year={2026}
}

@article{houghtonTaskdependentConsequencesDisfluency2024,
	title = {Task-dependent consequences of disfluency in perception of native and non-native speech},
	author = {Houghton, Zachary Nicholas and Kato, Misaki and Baese-Berk, Melissa and Vaughn, Charlotte},
	year = {2024},
	month = {01},
	date = {2024-01},
	journal = {Applied Psycholinguistics},
	pages = {1--17},
	doi = {10.1017/S0142716423000486},
	url = {https://www.cambridge.org/core/journals/applied-psycholinguistics/article/taskdependent-consequences-of-disfluency-in-perception-of-native-and-nonnative-speech/24E2657CBFAEAE3A2BC7A2493983732F},
	note = {Publisher: Cambridge University Press},
	langid = {en}
}

@inproceedings{gulordava-etal-2018-colorless,
    title = "Colorless Green Recurrent Networks Dream Hierarchically",
    author = "Gulordava, Kristina  and
      Bojanowski, Piotr  and
      Grave, Edouard  and
      Linzen, Tal  and
      Baroni, Marco",
    editor = "Walker, Marilyn  and
      Ji, Heng  and
      Stent, Amanda",
    booktitle = "Proceedings of the 2018 Conference of the {N}orth {A}merican Chapter of the {A}ssociation for {C}omputational {L}inguistics: Human Language Technologies, Volume 1 (Long Papers)",
    month = jun,
    year = "2018",
    address = "New Orleans, Louisiana",
    publisher = "Association for Computational Linguistics",
    url = "https://aclanthology.org/N18-1108/",
    doi = "10.18653/v1/N18-1108",
    pages = "1195--1205"
}

@inproceedings{haley-2020-bert,
    title = "This is a {BERT}. Now there are several of them. Can they generalize to novel words?",
    author = "Haley, Coleman",
    editor = "Alishahi, Afra  and
      Belinkov, Yonatan  and
      Chrupa{\l}a, Grzegorz  and
      Hupkes, Dieuwke  and
      Pinter, Yuval  and
      Sajjad, Hassan",
    booktitle = "Proceedings of the Third {B}lackbox{NLP} Workshop on Analyzing and Interpreting Neural Networks for {NLP}",
    month = nov,
    year = "2020",
    address = "Online",
    publisher = "Association for Computational Linguistics",
    url = "https://aclanthology.org/2020.blackboxnlp-1.31/",
    doi = "10.18653/v1/2020.blackboxnlp-1.31",
    pages = "333--341"
}

@inproceedings{li-wisniewski-2021-neural,
    title = "Are Neural Networks Extracting Linguistic Properties or Memorizing Training Data? An Observation with a Multilingual Probe for Predicting Tense",
    author = "Li, Bingzhi  and
      Wisniewski, Guillaume",
    editor = "Merlo, Paola  and
      Tiedemann, Jorg  and
      Tsarfaty, Reut",
    booktitle = "Proceedings of the 16th Conference of the {E}uropean Chapter of the {A}ssociation for {C}omputational {L}inguistics: Main Volume",
    month = apr,
    year = "2021",
    address = "Online",
    publisher = "Association for Computational Linguistics",
    url = "https://aclanthology.org/2021.eacl-main.269/",
    doi = "10.18653/v1/2021.eacl-main.269",
    pages = "3080--3089"
}

@inproceedings{wei-etal-2021-frequency,
    title = "Frequency Effects on Syntactic Rule Learning in Transformers",
    author = "Wei, Jason  and
      Garrette, Dan  and
      Linzen, Tal  and
      Pavlick, Ellie",
    editor = "Moens, Marie-Francine  and
      Huang, Xuanjing  and
      Specia, Lucia  and
      Yih, Scott Wen-tau",
    booktitle = "Proceedings of the 2021 Conference on Empirical Methods in Natural Language Processing",
    month = nov,
    year = "2021",
    address = "Online and Punta Cana, Dominican Republic",
    publisher = "Association for Computational Linguistics",
    url = "https://aclanthology.org/2021.emnlp-main.72/",
    doi = "10.18653/v1/2021.emnlp-main.72",
    pages = "932--948"
}

@inproceedings{razeghi-etal-2022-impact,
    title = "Impact of Pretraining Term Frequencies on Few-Shot Numerical Reasoning",
    author = "Razeghi, Yasaman  and
      Logan IV, Robert L  and
      Gardner, Matt  and
      Singh, Sameer",
    editor = "Goldberg, Yoav  and
      Kozareva, Zornitsa  and
      Zhang, Yue",
    booktitle = "Findings of the {A}ssociation for {C}omputational {L}inguistics: {EMNLP} 2022",
    month = dec,
    year = "2022",
    address = "Abu Dhabi, United Arab Emirates",
    publisher = "Association for Computational Linguistics",
    url = "https://aclanthology.org/2022.findings-emnlp.59/",
    doi = "10.18653/v1/2022.findings-emnlp.59",
    pages = "840--854"
}

@inproceedings{jian-manning-2026-humans,
    title = "Humans and transformer {LM}s: Abstraction drives language learning",
    author = "Jian, Jasper  and
      Manning, Christopher D",
    editor = "Demberg, Vera  and
      Inui, Kentaro  and
      Marquez, Llu{\'i}s",
    booktitle = "Proceedings of the 19th Conference of the {E}uropean Chapter of the {A}ssociation for {C}omputational {L}inguistics (Volume 1: Long Papers)",
    month = mar,
    year = "2026",
    address = "Rabat, Morocco",
    publisher = "Association for Computational Linguistics",
    url = "https://aclanthology.org/2026.eacl-long.32/",
    doi = "10.18653/v1/2026.eacl-long.32",
    pages = "752--765",
    ISBN = "979-8-89176-380-7"
}

@InProceedings{pmlr-v202-kandpal23a,
  title = 	 {Large Language Models Struggle to Learn Long-Tail Knowledge},
  author =       {Kandpal, Nikhil and Deng, Haikang and Roberts, Adam and Wallace, Eric and Raffel, Colin},
  booktitle = 	 {Proceedings of the 40th International Conference on Machine Learning},
  pages = 	 {15696--15707},
  year = 	 {2023},
  editor = 	 {Krause, Andreas and Brunskill, Emma and Cho, Kyunghyun and Engelhardt, Barbara and Sabato, Sivan and Scarlett, Jonathan},
  volume = 	 {202},
  series = 	 {Proceedings of Machine Learning Research},
  month = 	 {23--29 Jul},
  publisher =    {PMLR},
  url = 	 {https://proceedings.mlr.press/v202/kandpal23a.html}
}

@inproceedings{carlini2021extracting,
  title = {Extracting Training Data from Large Language Models},
  author = {Carlini, Nicholas and Tram{\`e}r, Florian and Wallace, Eric and Jagielski, Matthew and Herbert-Voss, Ariel and Lee, Katherine and Roberts, Adam and Brown, Tom and Song, Dawn and Erlingsson, {\'U}lfar and Oprea, Alina and Raffel, Colin},
  booktitle = {30th USENIX Security Symposium (USENIX Security 21)},
  pages = {2633--2650},
  year = {2021},
  publisher = {USENIX Association},
  url = {https://www.usenix.org/conference/usenixsecurity21/presentation/carlini-extracting}
}

@inproceedings{carlini2023quantifying,
  title = {Quantifying Memorization Across Neural Language Models},
  author = {Carlini, Nicholas and Ippolito, Daphne and Jagielski, Matthew and Lee, Katherine and Tram{\`e}r, Florian and Zhang, Chiyuan},
  booktitle = {The Eleventh International Conference on Learning Representations},
  year = {2023},
  url = {https://arxiv.org/abs/2202.07646}
}

@inproceedings{lebrun2022evaluating,
  title = {Evaluating Distributional Distortion in Neural Language Modeling},
  author = {LeBrun, Benjamin and Sordoni, Alessandro and O'Donnell, Timothy J.},
  booktitle = {International Conference on Learning Representations},
  year = {2022},
  url = {https://arxiv.org/abs/2203.12788}
}

@inproceedings{kapatsinski2026transformersperformadaptive,
  title = {Transformers perform adaptive partial pooling},
  author = {Kapatsinski, Vsevolod},
  booktitle = {Proceedings of the Annual Meeting of the Cognitive Science Society},
  volume = {48},
  pages = {3050--3057},
  year = {2026},
  url = {https://escholarship.org/uc/item/17w2d48x}
}

@article{bricken2023monosemanticity,
   title={Towards Monosemanticity: Decomposing Language Models With Dictionary Learning},
   author={Bricken, Trenton and Templeton, Adly and Batson, Joshua and Chen, Brian and Jermyn, Adam and Conerly, Tom and Turner, Nick and Anil, Cem and Denison, Carson and Askell, Amanda and Lasenby, Robert and Wu, Yifan and Kravec, Shauna and Schiefer, Nicholas and Maxwell, Tim and Joseph, Nicholas and Hatfield-Dodds, Zac and Tamkin, Alex and Nguyen, Karina and McLean, Brayden and Burke, Josiah E and Hume, Tristan and Carter, Shan and Henighan, Tom and Olah, Christopher},
   year={2023},
   journal={Transformer Circuits Thread},
   note={https://transformer-circuits.pub/2023/monosemantic-features/index.html}
}

@article{templeton2024scaling,
   title={Scaling Monosemanticity: Extracting Interpretable Features from Claude 3 Sonnet},
   author={Templeton, Adly and Conerly, Tom and Marcus, Jonathan and Lindsey, Jack and Bricken, Trenton and Chen, Brian and Pearce, Adam and Citro, Craig and Ameisen, Emmanuel and Jones, Andy and Cunningham, Hoagy and Turner, Nicholas L and McDougall, Callum and MacDiarmid, Monte and Freeman, C. Daniel and Sumers, Theodore R. and Rees, Edward and Batson, Joshua and Jermyn, Adam and Carter, Shan and Olah, Chris and Henighan, Tom},
   year={2024},
   journal={Transformer Circuits Thread},
   url={https://transformer-circuits.pub/2024/scaling-monosemanticity/index.html}
}

@article{ameisen2025circuit,
  author={Ameisen, Emmanuel and Lindsey, Jack and Pearce, Adam and Gurnee, Wes and Turner, Nicholas L. and Chen, Brian and Citro, Craig and Abrahams, David and Carter, Shan and Hosmer, Basil and Marcus, Jonathan and Sklar, Michael and Templeton, Adly and Bricken, Trenton and McDougall, Callum and Cunningham, Hoagy and Henighan, Thomas and Jermyn, Adam and Jones, Andy and Persic, Andrew and Qi, Zhenyi and Ben Thompson, T. and Zimmerman, Sam and Rivoire, Kelley and Conerly, Thomas and Olah, Chris and Batson, Joshua},
  title={Circuit Tracing: Revealing Computational Graphs in Language Models},
  journal={Transformer Circuits Thread},
  year={2025},
  url={https://transformer-circuits.pub/2025/attribution-graphs/methods.html}
}

@inproceedings{ding-etal-2026-reading,
    title = "Reading Acquisition Order out of {B}aby{LM} Representations: Child-Scale Training Produces Developmentally Aligned Semantic Spaces",
    author = "Ding, Chenyi  and
      Houghton, Zachary Nicholas  and
      Jasbi, Masoud",
    editor = "Choshen, Leshem  and
      Cotterell, Ryan  and
      Gul, Mustafa Omer  and
      Jumelet, Jaap  and
      Linzen, Tal  and
      Mueller, Aaron  and
      Salhan, Suchir  and
      Shah, Raj Sanjay  and
      Warstadt, Alex  and
      Wilcox, Ethan Gotlieb",
    booktitle = "Proceedings of the Second {B}aby{LM} Workshop",
    month = oct,
    year = "2026",
    address = "Budapest, Hungary",
    publisher = "Association for Computational Linguistics",
    url = "https://aclanthology.org/2026.babylm-main.20/",
    doi = "10.18653/2026.babylm-main.20",
    pages = "250--259",
    ISBN = "979-8-89176-475-0"
}

@inproceedings{houghton2026typetokengeneralization,
    title = "The Effects of Type and Token Frequency on Generalization",
    author = "Houghton, Zachary Nicholas  and
      Harmon, Zara  and
      Kapatsinski, Vsevolod",
    booktitle = "Architectures and Mechanisms for Language Processing ({AMLaP} 2026)",
    month = sep,
    year = "2026",
    address = "Saarbr{\"u}cken, Germany",
    url = "https://www.uni-saarland.de/fileadmin/upload/fakultaet-p/amlap/Abstracts/submission_187.pdf"
}
\clearpage

\onecolumn

\appendix

%
%
%
\raggedbottom
\floatplacement{figure}{H}

\section{Model Details}\label{sec-appendix-models}

Table \ref{tbl-models} lists all 16 models used across experiments,
organized by family, with approximate parameter counts and training
token counts.

\begingroup\fontsize{9}{11}\selectfont

\begin{longtable}[t]{llll}

\toprule
Family & Model & Parameters & Tokens\\
\midrule
\endfirsthead
\multicolumn{4}{@{}l}{\textit{(continued)}}\\
\toprule
Family & Model & Parameters & Tokens\\
\midrule
\endhead

\endfoot
\endlastfoot
 & BabyLM-125M & 125M & 150M\\
\nopagebreak
 & BabyLM-350M & 350M & 150M\\
\nopagebreak
\multirow{-3}{*}{\raggedright\arraybackslash BabyLM} & BabyLM-1.3B & 1.3B & 150M\\
\cmidrule{1-4}\pagebreak[0]
 & GPT-2 & 117M & \textasciitilde{}8B\\
\nopagebreak
 & GPT-2-medium & 345M & \textasciitilde{}8B\\
\nopagebreak
 & GPT-2-large & 762M & \textasciitilde{}8B\\
\nopagebreak
\multirow{-4}{*}{\raggedright\arraybackslash GPT-2} & GPT-2-XL & 1.5B & \textasciitilde{}8B\\
\cmidrule{1-4}\pagebreak[0]
 & Pythia-160M & 160M & \textasciitilde{}300B\\
\nopagebreak
 & Pythia-410M & 410M & \textasciitilde{}300B\\
\nopagebreak
\multirow{-3}{*}{\raggedright\arraybackslash Pythia} & Pythia-1B & 1B & \textasciitilde{}300B\\
\cmidrule{1-4}\pagebreak[0]
 & OLMo-1B & 1B & 3T\\
\nopagebreak
 & OLMo-7B & 7B & 2.5T\\
\nopagebreak
 & OLMo-2-1B & 1B & \textasciitilde{}4T\\
\nopagebreak
\multirow{-4}{*}{\raggedright\arraybackslash OLMo} & OLMo-2-7B & 7B & \textasciitilde{}4T\\
\cmidrule{1-4}\pagebreak[0]
 & Llama-3.2-1B & 1.2B & \textasciitilde{}9T\\
\nopagebreak
\multirow{-2}{*}{\raggedright\arraybackslash Llama} & Llama-3-8B & 8B & \textasciitilde{}15T\\*
\bottomrule

\caption{\label{tbl-models}Models used across experiments. Training
token counts for full-scale models are approximate; GPT-2 counts are
estimated from the reported 40GB WebText corpus. BabyLM models were
trained by \citet{houghton2026holisticstorageverbupphrases} for 20
epochs over 150M tokens (3B effective token exposures).}

\tabularnewline
\end{longtable}

\endgroup{}

\newpage

\section{Binomial Extraction Criteria}\label{sec-appendix-extraction}

Binomials (``W1 and W2'') were first selected using spaCy \citep{spacy2}
part-of-speech tags, retaining only cases where both \(W_1\) and \(W_2\)
are open-class words (nouns, verbs, adjectives, or adverbs). Each
candidate was then parsed with the Berkeley Neural Parser
\citep{kitaev-klein-2018-constituency, kitaev-etal-2019-multilingual} to
confirm that the two words form a minimal coordinate phrase. The
inclusion criterion was that the two words be co-constituents under the
same phrasal node (NP, VP, ADJP, ADVP, PP, or equivalent), with that
node spanning exactly the three tokens {[}\(W_1\), and, \(W_2\){]} and
nothing else. This ensures the extracted items are genuine coordinate
binomials rather than incidental sequences where ``and'' links clauses
or longer phrases. Novel binomials were extracted from Wikitext by the
identical procedure, with the added requirements that both words appear
in BabyLM's vocabulary and that the binomial is absent from the attested
set.

Because our extraction criteria require W1 and W2 to form a phrase-level
constituent spanning exactly W1, ``and,'' and W2, binomials that do not
satisfy this constituency criterion are excluded. We do not additionally
require the two conjuncts to receive the same POS tag, because spaCy's
POS tagger can misclassify participial forms in coordinate contexts, for
example tagging ``mortified'' as VERB rather than ADJ in ``disgusted and
mortified.'' Requiring POS-tag agreement would therefore risk excluding
valid binomials because of POS-tagging errors.

Two further restrictions apply to the items we probe. First, each
binomial must occur at least twice in Wikitext with at least ten
characters of preceding text, since we measure the representations in
one occurrence and the ordering preference in the other, and a binomial
at the start of a sentence has no left context to distinguish it from
any other such item. Second, reduplicatives (``again and again'') are
excluded throughout: their two orderings are the same string, so the
ordering preference is identically zero and carries no information. Of
the 340,042 novel binomials the extraction yields, 216,523 satisfy both
conditions, and it is these that the probes and the frequency regression
use. The same two conditions take the attested set from 48,965 to
27,835. Retention is higher for frequent binomials than for rare ones,
but it is unrelated to which ordering a binomial prefers: among items
attested once in the training corpus, the mean relative frequency of
those retained is \(-0.004\) against \(-0.000\) for those dropped.

Table \ref{tbl-binom-sample} gives a random sample of 15 binomials from
each of the two sets as probed.

\begingroup\fontsize{9}{11}\selectfont

\begin{longtable}[t]{ll}

\toprule
Novel & Attested\\
\midrule
\endfirsthead
\multicolumn{2}{@{}l}{\textit{(continued)}}\\
\toprule
Novel & Attested\\
\midrule
\endhead

\endfoot
\endlastfoot
needlework and sewing & letters and papers\\
analysis and profiling & crashing and falling\\
notable and strong & logic and mathematics\\
award and membership & environmentalist and indigenous\\
affection and attachment & great and stately\\
sidereal and tropical & crocodiles and hippos\\
events and media & weird and wonderful\\
outhouses and stables & gambling and spending\\
query and update & campgrounds and resorts\\
heal and rebuild & aristocratic and wealthy\\
acts and djs & making and testing\\
diversified and radiated & popular and traditional\\
arabic and chaldean & cream and red\\
author and speechwriter & firewood and timber\\
author and settler & government and medicine\\*
\bottomrule

\caption{\label{tbl-binom-sample}A random sample of 15 binomials from
each of the novel and attested sets (seed 964), shown in alphabetical
order.}

\tabularnewline
\end{longtable}

\endgroup{}

\newpage

\section{Implementation Details}\label{sec-appendix-implementation}

\textbf{Probe training.} The probe is optimized with Adam (learning rate
\(10^{-3}\), weight decay \(10^{-4}\)) under mean-squared-error loss,
with early stopping (patience 5) against a 10\% held-out validation
split. Antisymmetric augmentation is applied with probability 0.5: for
each binomial the flipped version, with swapped ordering and negated
label, is added to the training batch. The input dimensionality follows
from the representation type.

\textbf{Attention-zeroing.} The zero weight is imposed before the
softmax, by adding a large negative constant to the corresponding
attention logits, so that the remaining positions renormalize to sum to
one.

\newpage

\section{Linear Probe Replication}\label{sec-appendix-linear}

The MLP probe has many free choices: hidden dimension, depth,
activation, learning rate, weight decay, patience, validation fraction,
augmentation probability, batch size, and initialization. A skeptical
reading is that some of them were tuned toward the reported result. We
therefore repeat the analysis with a probe that has one.

The linear probe is a ridge regression on the same features, fit on the
same cross-validation folds. Its only free variable is the ridge
penalty, selected per fold from \(\{10^0, \ldots, 10^5\}\) on an inner
split of that fold's training data. That inner split is the same size as
the MLP's early-stopping split, so both probes receive an identical
budget of held-out data for hyperparameter selection.

Across 16 model-checkpoint cells and 64 comparisons, the two probes
agree closely (\emph{r} = 0.985 between their R² values). On the
word-held-out split the linear probe recovers 103\% of the MLP's R² on
average (0.125 vs.~0.122).

\begingroup\fontsize{8}{10}\selectfont

\begin{longtable}[t]{llllll}

\toprule
Model & Condition & Split & Linear & MLP & Gap\\
\midrule
\endfirsthead
\multicolumn{6}{@{}l}{\textit{(continued)}}\\
\toprule
Model & Condition & Split & Linear & MLP & Gap\\
\midrule
\endhead

\endfoot
\endlastfoot
 &  & B & 0.093 & 0.096 & +0.003\\
\nopagebreak
 & \multirow{-2}{*}{\raggedright\arraybackslash Attention-zeroed} & W & 0.086 & 0.080 & -0.006\\
\nopagebreak
 &  & B & 0.114 & 0.129 & +0.016\\
\nopagebreak
\multirow{-4}{*}[0.5\dimexpr\aboverulesep+\belowrulesep+\cmidrulewidth]{\raggedright\arraybackslash BabyLM-125M} & \multirow{-2}{*}{\raggedright\arraybackslash Full context} & W & 0.104 & 0.102 & -0.001\\
\cmidrule{1-6}\pagebreak[0]
 &  & B & 0.072 & 0.070 & -0.002\\
\nopagebreak
 & \multirow{-2}{*}{\raggedright\arraybackslash Attention-zeroed} & W & 0.069 & 0.065 & -0.004\\
\nopagebreak
 &  & B & 0.102 & 0.110 & +0.008\\
\nopagebreak
\multirow{-4}{*}[0.5\dimexpr\aboverulesep+\belowrulesep+\cmidrulewidth]{\raggedright\arraybackslash BabyLM-350M} & \multirow{-2}{*}{\raggedright\arraybackslash Full context} & W & 0.099 & 0.093 & -0.006\\
\cmidrule{1-6}\pagebreak[0]
 &  & B & 0.055 & 0.042 & -0.013\\
\nopagebreak
 & \multirow{-2}{*}{\raggedright\arraybackslash Attention-zeroed} & W & 0.050 & 0.038 & -0.011\\
\nopagebreak
 &  & B & 0.081 & 0.068 & -0.013\\
\nopagebreak
\multirow{-4}{*}[0.5\dimexpr\aboverulesep+\belowrulesep+\cmidrulewidth]{\raggedright\arraybackslash BabyLM-1.3B} & \multirow{-2}{*}{\raggedright\arraybackslash Full context} & W & 0.078 & 0.058 & -0.020\\
\cmidrule{1-6}\pagebreak[0]
 &  & B & 0.109 & 0.115 & +0.007\\
\nopagebreak
 & \multirow{-2}{*}{\raggedright\arraybackslash Attention-zeroed} & W & 0.100 & 0.106 & +0.006\\
\nopagebreak
 &  & B & 0.167 & 0.181 & +0.014\\
\nopagebreak
\multirow{-4}{*}[0.5\dimexpr\aboverulesep+\belowrulesep+\cmidrulewidth]{\raggedright\arraybackslash GPT-2} & \multirow{-2}{*}{\raggedright\arraybackslash Full context} & W & 0.150 & 0.155 & +0.005\\
\cmidrule{1-6}\pagebreak[0]
 &  & B & 0.103 & 0.105 & +0.002\\
\nopagebreak
 & \multirow{-2}{*}{\raggedright\arraybackslash Attention-zeroed} & W & 0.093 & 0.094 & +0.001\\
\nopagebreak
 &  & B & 0.177 & 0.184 & +0.007\\
\nopagebreak
\multirow{-4}{*}[0.5\dimexpr\aboverulesep+\belowrulesep+\cmidrulewidth]{\raggedright\arraybackslash GPT-2-M} & \multirow{-2}{*}{\raggedright\arraybackslash Full context} & W & 0.163 & 0.166 & +0.003\\
\cmidrule{1-6}\pagebreak[0]
 &  & B & 0.098 & 0.103 & +0.004\\
\nopagebreak
 & \multirow{-2}{*}{\raggedright\arraybackslash Attention-zeroed} & W & 0.090 & 0.091 & +0.001\\
\nopagebreak
 &  & B & 0.181 & 0.184 & +0.003\\
\nopagebreak
\multirow{-4}{*}[0.5\dimexpr\aboverulesep+\belowrulesep+\cmidrulewidth]{\raggedright\arraybackslash GPT-2-L} & \multirow{-2}{*}{\raggedright\arraybackslash Full context} & W & 0.170 & 0.168 & -0.002\\
\cmidrule{1-6}\pagebreak[0]
 &  & B & 0.100 & 0.100 & -0.000\\
\nopagebreak
 & \multirow{-2}{*}{\raggedright\arraybackslash Attention-zeroed} & W & 0.091 & 0.091 & -0.000\\
\nopagebreak
 &  & B & 0.186 & 0.184 & -0.001\\
\nopagebreak
\multirow{-4}{*}[0.5\dimexpr\aboverulesep+\belowrulesep+\cmidrulewidth]{\raggedright\arraybackslash GPT-2-XL} & \multirow{-2}{*}{\raggedright\arraybackslash Full context} & W & 0.172 & 0.169 & -0.002\\
\cmidrule{1-6}\pagebreak[0]
 &  & B & 0.077 & 0.087 & +0.010\\
\nopagebreak
 & \multirow{-2}{*}{\raggedright\arraybackslash Attention-zeroed} & W & 0.066 & 0.072 & +0.006\\
\nopagebreak
 &  & B & 0.141 & 0.156 & +0.015\\
\nopagebreak
\multirow{-4}{*}[0.5\dimexpr\aboverulesep+\belowrulesep+\cmidrulewidth]{\raggedright\arraybackslash Pythia-160M} & \multirow{-2}{*}{\raggedright\arraybackslash Full context} & W & 0.135 & 0.140 & +0.005\\
\cmidrule{1-6}\pagebreak[0]
 &  & B & 0.090 & 0.097 & +0.006\\
\nopagebreak
 & \multirow{-2}{*}{\raggedright\arraybackslash Attention-zeroed} & W & 0.076 & 0.084 & +0.008\\
\nopagebreak
 &  & B & 0.167 & 0.181 & +0.014\\
\nopagebreak
\multirow{-4}{*}[0.5\dimexpr\aboverulesep+\belowrulesep+\cmidrulewidth]{\raggedright\arraybackslash Pythia-410M} & \multirow{-2}{*}{\raggedright\arraybackslash Full context} & W & 0.157 & 0.161 & +0.004\\
\cmidrule{1-6}\pagebreak[0]
 &  & B & 0.109 & 0.107 & -0.002\\
\nopagebreak
 & \multirow{-2}{*}{\raggedright\arraybackslash Attention-zeroed} & W & 0.095 & 0.096 & +0.000\\
\nopagebreak
 &  & B & 0.200 & 0.200 & +0.000\\
\nopagebreak
\multirow{-4}{*}[0.5\dimexpr\aboverulesep+\belowrulesep+\cmidrulewidth]{\raggedright\arraybackslash Pythia-1B} & \multirow{-2}{*}{\raggedright\arraybackslash Full context} & W & 0.187 & 0.186 & -0.000\\
\cmidrule{1-6}\pagebreak[0]
 &  & B & 0.106 & 0.108 & +0.002\\
\nopagebreak
 & \multirow{-2}{*}{\raggedright\arraybackslash Attention-zeroed} & W & 0.093 & 0.094 & +0.001\\
\nopagebreak
 &  & B & 0.191 & 0.192 & +0.001\\
\nopagebreak
\multirow{-4}{*}[0.5\dimexpr\aboverulesep+\belowrulesep+\cmidrulewidth]{\raggedright\arraybackslash OLMo-1B} & \multirow{-2}{*}{\raggedright\arraybackslash Full context} & W & 0.183 & 0.181 & -0.003\\
\cmidrule{1-6}\pagebreak[0]
 &  & B & 0.127 & 0.115 & -0.012\\
\nopagebreak
 & \multirow{-2}{*}{\raggedright\arraybackslash Attention-zeroed} & W & 0.112 & 0.102 & -0.010\\
\nopagebreak
 &  & B & 0.219 & 0.206 & -0.013\\
\nopagebreak
\multirow{-4}{*}[0.5\dimexpr\aboverulesep+\belowrulesep+\cmidrulewidth]{\raggedright\arraybackslash OLMo-7B} & \multirow{-2}{*}{\raggedright\arraybackslash Full context} & W & 0.209 & 0.191 & -0.018\\
\cmidrule{1-6}\pagebreak[0]
 &  & B & 0.097 & 0.096 & -0.001\\
\nopagebreak
 & \multirow{-2}{*}{\raggedright\arraybackslash Attention-zeroed} & W & 0.085 & 0.085 & +0.000\\
\nopagebreak
 &  & B & 0.191 & 0.185 & -0.005\\
\nopagebreak
\multirow{-4}{*}[0.5\dimexpr\aboverulesep+\belowrulesep+\cmidrulewidth]{\raggedright\arraybackslash OLMo-2-1B} & \multirow{-2}{*}{\raggedright\arraybackslash Full context} & W & 0.178 & 0.174 & -0.005\\
\cmidrule{1-6}\pagebreak[0]
 &  & B & 0.120 & 0.114 & -0.006\\
\nopagebreak
 & \multirow{-2}{*}{\raggedright\arraybackslash Attention-zeroed} & W & 0.107 & 0.100 & -0.007\\
\nopagebreak
 &  & B & 0.225 & 0.210 & -0.016\\
\nopagebreak
\multirow{-4}{*}[0.5\dimexpr\aboverulesep+\belowrulesep+\cmidrulewidth]{\raggedright\arraybackslash OLMo-2-7B} & \multirow{-2}{*}{\raggedright\arraybackslash Full context} & W & 0.214 & 0.197 & -0.016\\
\cmidrule{1-6}\pagebreak[0]
 &  & B & 0.106 & 0.108 & +0.002\\
\nopagebreak
 & \multirow{-2}{*}{\raggedright\arraybackslash Attention-zeroed} & W & 0.092 & 0.092 & +0.000\\
\nopagebreak
 &  & B & 0.196 & 0.193 & -0.002\\
\nopagebreak
\multirow{-4}{*}[0.5\dimexpr\aboverulesep+\belowrulesep+\cmidrulewidth]{\raggedright\arraybackslash Llama-3.2-1B} & \multirow{-2}{*}{\raggedright\arraybackslash Full context} & W & 0.179 & 0.178 & -0.001\\
\cmidrule{1-6}\pagebreak[0]
 &  & B & 0.118 & 0.110 & -0.008\\
\nopagebreak
 & \multirow{-2}{*}{\raggedright\arraybackslash Attention-zeroed} & W & 0.107 & 0.098 & -0.010\\
\nopagebreak
 &  & B & 0.214 & 0.201 & -0.013\\
\nopagebreak
\multirow{-4}{*}[0.5\dimexpr\aboverulesep+\belowrulesep+\cmidrulewidth]{\raggedright\arraybackslash Llama-3-8B} & \multirow{-2}{*}{\raggedright\arraybackslash Full context} & W & 0.206 & 0.190 & -0.016\\*
\bottomrule

\caption{\label{tbl-linear}Linear (ridge) versus MLP probe R² at the
final hidden layer, binomial-level input mode. Both probes use identical
cross-validation folds. B = binomial-held-out; W = word-held-out. Gap =
MLP minus linear.}

\tabularnewline
\end{longtable}

\endgroup{}

\newpage

\section{Cross-Validation Split Sizes}\label{sec-appendix-cv}

Cross-validation is carried out on the novel set only. The attested set
is never cross-validated: it is used solely as the transfer target. Both
splits use ten folds, and the same folds are reused across models,
attention conditions, and probe architectures so that all reported R²
values are directly comparable.

Under the binomial-held-out split, binomials are assigned to folds
directly, so each fold trains on nine tenths of the set and tests on the
remaining tenth. Under the word-held-out split it is the
\emph{vocabulary} that is partitioned into ten folds. A binomial enters
the test set for fold \(k\) only if both of its words are in fold \(k\),
and enters the training set only if neither word is. Binomials with one
word in fold \(k\) and one word outside it are used in neither, and are
discarded for that fold. Since a binomial needs both words drawn from
the same tenth of the vocabulary to be testable, the word-held-out test
set is roughly a hundredth of the set rather than a tenth.
Table~\ref{tbl-cv-sizes} gives the resulting sizes.

\begingroup\fontsize{9}{11}\selectfont

\begin{longtable}[t]{llll}

\toprule
Split & Train / fold & Test / fold & Discarded / fold\\
\midrule
\endfirsthead
\multicolumn{4}{@{}l}{\textit{(continued)}}\\
\toprule
Split & Train / fold & Test / fold & Discarded / fold\\
\midrule
\endhead

\endfoot
\endlastfoot
Binomial-held-out & 194,870--194,871 & 21,652--21,653 & 0\\
Word-held-out & 172,411--176,774 & 1,961--2,548 & 37,747--41,564 (18.0\%)\\*
\bottomrule

\caption{\label{tbl-cv-sizes}Cross-validation fold sizes for the novel
set (216,523 binomials over 36,209 unique words). Ranges are across the
10 folds. Discarded items under word-held-out are binomials with exactly
one word in the held-out vocabulary fold.}

\tabularnewline
\end{longtable}

\endgroup{}

\newpage

\section{Corpus Frequency Distributions}\label{sec-appendix-corpus-freq}

The figure below compares the frequency distributions of the 48,965
corpus binomials in the BabyLM training corpus (150M tokens, 20 epochs)
and the Pile, illustrating the difference in lexical coverage between
the two training regimes. BabyLM's distribution is dominated by
singleton binomials (71.2\% appear exactly once), while Pile frequencies
span several orders of magnitude.

\begin{figure}[H]

\centering{

\pandocbounded{\includegraphics[keepaspectratio]{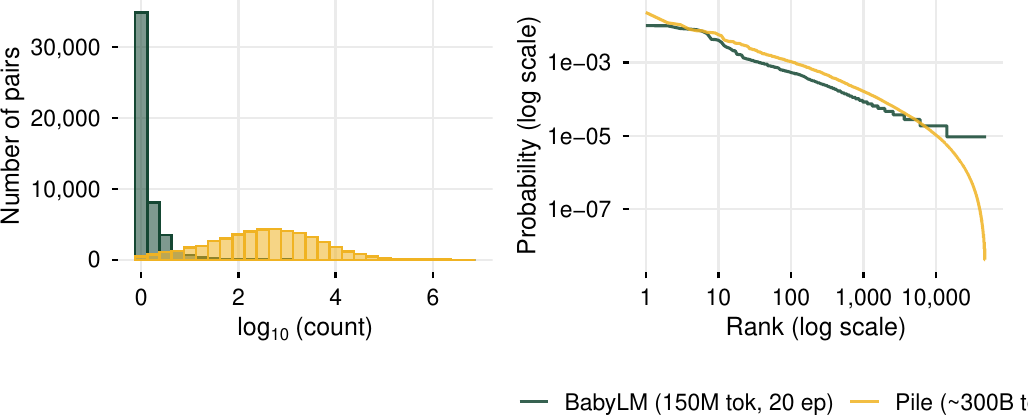}}

}

\caption{\label{fig-corpus-freq}Frequency distributions for the 48,965
corpus binomials in the BabyLM training corpus (150M tokens, 20 epochs)
and the Pile. Left: histogram of log\(_{10}\) raw counts. Right:
rank-frequency plot treating counts as a probability distribution
(probability = count / \(\sum\) counts); both axes log-scaled. BabyLM's
distribution is heavily concentrated at a single occurrence per pair
(71.2\% of pairs appear exactly once), whereas Pile frequencies span
several orders of magnitude with a median of 365 occurrences per pair.}

\end{figure}%

The BabyLM training corpus is a 150M-token collection of child-directed
and informal text (CHILDES, BNC Spoken, children's books, OpenSubtitles,
Wikipedia), on which the BabyLMs were trained for 20 epochs. The Pile is
a \textasciitilde300B-token web-scraped corpus used to train the Pythia
family. For each of the 48,965 corpus binomials, we extracted 3-gram
counts (i.e., the frequency of ``word\(_1\) and word\(_2\)'' and its
reverse) from each corpus via infini-gram \citep{liu2024infinigram}. As
Figure~\ref{fig-corpus-freq} shows, the BabyLM corpus produces a highly
skewed frequency distribution: 71.2\% of binomials appear exactly once,
87.7\% appear at most twice, and 98.2\% appear at most ten times, with a
maximum of 1,095 occurrences. The Pile distribution is far richer: the
median binomial appears 365 times, the 25th percentile is 62
occurrences, and the 99th percentile exceeds 77,000.

In absolute training exposure terms (accounting for BabyLM's 20 epochs),
the most frequent BabyLM binomial that enters our analyses, \emph{back
and forth}, is seen \textasciitilde21,600 times total across all
training steps, while the same binomial is seen over 1.5 million times
in a single pass of the Pile. Even the median Pile binomial (365
occurrences per pass) substantially exceeds BabyLM's total exposure for
a typical singleton binomial (1 × 20 = 20 exposures).

\newpage

\section{Frequency-Dependent Preference
Regression}\label{sec-appendix-relfreq}

Full results for Equation~\ref{eq-relfreq}: abstract preferences
\(\hat{y}\), the binomial's relative frequency in the corpus
(\texttt{rel\_freq}), overall binomial frequency (\texttt{log\_freq}),
the two moderations, and the residual-scale term.

We first justify z-scoring \(y_{\text{true}}\) and \(\hat{y}\) but
\emph{not} \texttt{rel\_freq} and \texttt{log\_freq}.
\(y_{\text{true}}\) and \(\hat{y}\) are properties of the model: both
are log-probability ratios, so a unit is nominally the same everywhere,
but the spread of that quantity reflects how sharp a given model's
output distribution is rather than how much it knows about binomials.
Across the models here the standard deviation of \(y_{\text{true}}\)
ranges from 2.79 to 4.48, and it bears almost no relation to probe R²
(\(r = 0.15\) across the sixteen models, and it runs in the opposite
direction within BabyLM), so a raw coefficient would partly measure
output calibration. We therefore z-score both within each fit, which
puts every coefficient in units of that model's own preference spread.

\texttt{rel\_freq} and \texttt{log\_freq}, by contrast, are properties
of the training corpus: a proportion of occurrences and a count of them
mean the same thing however they are measured, and dividing either by a
corpus-specific standard deviation would replace a shared unit with a
local one. They are therefore left on their own scales:
\texttt{rel\_freq} is a proportion running from \(-0.5\) to \(+0.5\) and
\texttt{log\_freq} is centered but not scaled, so both mean the same
thing in every corpus.

\begingroup\fontsize{7}{9}\selectfont

\begin{longtable}[t]{lllll}

\toprule
Model & Condition & Term & Estimate [95\% CI] & \% samples $> 0$\\
\midrule
\endfirsthead
\multicolumn{5}{@{}l}{\textit{(continued)}}\\
\toprule
Model & Condition & Term & Estimate [95\% CI] & \% samples $> 0$\\
\midrule
\endhead

\endfoot
\endlastfoot
 &  & $\hat{y}$ & 0.374 [0.363, 0.384] & 100.0\\
\nopagebreak
 &  & \texttt{rel\_freq} & 0.386 [0.363, 0.409] & 100.0\\
\nopagebreak
 &  & $\hat{y}$ $\times$ \texttt{log\_freq} & -0.043 [-0.058, -0.028] & 0.0\\
\nopagebreak
 &  & \texttt{rel\_freq} $\times$ \texttt{log\_freq} & 0.460 [0.425, 0.495] & 100.0\\
\nopagebreak
 & \multirow{-5}{*}{\raggedright\arraybackslash Full context} & $\log(\sigma)$: \texttt{log\_freq} & -0.047 [-0.058, -0.035] & 0.0\\
\nopagebreak
 &  & $\hat{y}$ & 0.318 [0.306, 0.329] & 100.0\\
\nopagebreak
 &  & \texttt{rel\_freq} & 0.260 [0.237, 0.284] & 100.0\\
\nopagebreak
 &  & $\hat{y}$ $\times$ \texttt{log\_freq} & -0.046 [-0.060, -0.033] & 0.0\\
\nopagebreak
 &  & \texttt{rel\_freq} $\times$ \texttt{log\_freq} & 0.205 [0.172, 0.240] & 100.0\\
\nopagebreak
\multirow{-10}{*}[0.5\dimexpr\aboverulesep+\belowrulesep+\cmidrulewidth]{\raggedright\arraybackslash BabyLM-125M} & \multirow{-5}{*}{\raggedright\arraybackslash Attention-zeroed} & $\log(\sigma)$: \texttt{log\_freq} & -0.072 [-0.083, -0.061] & 0.0\\
\cmidrule{1-5}\pagebreak[0]
 &  & $\hat{y}$ & 0.339 [0.328, 0.350] & 100.0\\
\nopagebreak
 &  & \texttt{rel\_freq} & 0.490 [0.467, 0.514] & 100.0\\
\nopagebreak
 &  & $\hat{y}$ $\times$ \texttt{log\_freq} & -0.032 [-0.046, -0.016] & 0.0\\
\nopagebreak
 &  & \texttt{rel\_freq} $\times$ \texttt{log\_freq} & 0.548 [0.513, 0.583] & 100.0\\
\nopagebreak
 & \multirow{-5}{*}{\raggedright\arraybackslash Full context} & $\log(\sigma)$: \texttt{log\_freq} & -0.040 [-0.051, -0.028] & 0.0\\
\nopagebreak
 &  & $\hat{y}$ & 0.266 [0.255, 0.277] & 100.0\\
\nopagebreak
 &  & \texttt{rel\_freq} & 0.301 [0.278, 0.325] & 100.0\\
\nopagebreak
 &  & $\hat{y}$ $\times$ \texttt{log\_freq} & -0.032 [-0.045, -0.018] & 0.0\\
\nopagebreak
 &  & \texttt{rel\_freq} $\times$ \texttt{log\_freq} & 0.212 [0.178, 0.247] & 100.0\\
\nopagebreak
\multirow{-10}{*}[0.5\dimexpr\aboverulesep+\belowrulesep+\cmidrulewidth]{\raggedright\arraybackslash BabyLM-350M} & \multirow{-5}{*}{\raggedright\arraybackslash Attention-zeroed} & $\log(\sigma)$: \texttt{log\_freq} & -0.067 [-0.078, -0.056] & 0.0\\
\cmidrule{1-5}\pagebreak[0]
 &  & $\hat{y}$ & 0.287 [0.276, 0.298] & 100.0\\
\nopagebreak
 &  & \texttt{rel\_freq} & 0.442 [0.418, 0.465] & 100.0\\
\nopagebreak
 &  & $\hat{y}$ $\times$ \texttt{log\_freq} & -0.038 [-0.054, -0.022] & 0.0\\
\nopagebreak
 &  & \texttt{rel\_freq} $\times$ \texttt{log\_freq} & 0.419 [0.385, 0.454] & 100.0\\
\nopagebreak
 & \multirow{-5}{*}{\raggedright\arraybackslash Full context} & $\log(\sigma)$: \texttt{log\_freq} & -0.033 [-0.044, -0.021] & 0.0\\
\nopagebreak
 &  & $\hat{y}$ & 0.205 [0.193, 0.217] & 100.0\\
\nopagebreak
 &  & \texttt{rel\_freq} & 0.254 [0.230, 0.279] & 100.0\\
\nopagebreak
 &  & $\hat{y}$ $\times$ \texttt{log\_freq} & -0.039 [-0.055, -0.024] & 0.0\\
\nopagebreak
 &  & \texttt{rel\_freq} $\times$ \texttt{log\_freq} & 0.118 [0.083, 0.153] & 100.0\\
\nopagebreak
\multirow{-10}{*}[0.5\dimexpr\aboverulesep+\belowrulesep+\cmidrulewidth]{\raggedright\arraybackslash BabyLM-1.3B} & \multirow{-5}{*}{\raggedright\arraybackslash Attention-zeroed} & $\log(\sigma)$: \texttt{log\_freq} & -0.049 [-0.060, -0.037] & 0.0\\
\cmidrule{1-5}\pagebreak[0]
 &  & $\hat{y}$ & 0.236 [0.225, 0.247] & 100.0\\
\nopagebreak
 &  & \texttt{rel\_freq} & 1.585 [1.542, 1.626] & 100.0\\
\nopagebreak
 &  & $\hat{y}$ $\times$ \texttt{log\_freq} & 0.006 [0.000, 0.011] & 97.8\\
\nopagebreak
 &  & \texttt{rel\_freq} $\times$ \texttt{log\_freq} & 0.224 [0.204, 0.243] & 100.0\\
\nopagebreak
 & \multirow{-5}{*}{\raggedright\arraybackslash Full context} & $\log(\sigma)$: \texttt{log\_freq} & -0.030 [-0.035, -0.026] & 0.0\\
\nopagebreak
 &  & $\hat{y}$ & 0.258 [0.246, 0.269] & 100.0\\
\nopagebreak
 &  & \texttt{rel\_freq} & 0.880 [0.838, 0.923] & 100.0\\
\nopagebreak
 &  & $\hat{y}$ $\times$ \texttt{log\_freq} & -0.011 [-0.017, -0.005] & 0.0\\
\nopagebreak
 &  & \texttt{rel\_freq} $\times$ \texttt{log\_freq} & 0.046 [0.026, 0.066] & 100.0\\
\nopagebreak
\multirow{-10}{*}[0.5\dimexpr\aboverulesep+\belowrulesep+\cmidrulewidth]{\raggedright\arraybackslash GPT-2} & \multirow{-5}{*}{\raggedright\arraybackslash Attention-zeroed} & $\log(\sigma)$: \texttt{log\_freq} & -0.040 [-0.044, -0.035] & 0.0\\
\cmidrule{1-5}\pagebreak[0]
 &  & $\hat{y}$ & 0.231 [0.219, 0.242] & 100.0\\
\nopagebreak
 &  & \texttt{rel\_freq} & 1.649 [1.606, 1.691] & 100.0\\
\nopagebreak
 &  & $\hat{y}$ $\times$ \texttt{log\_freq} & 0.004 [-0.001, 0.009] & 92.8\\
\nopagebreak
 &  & \texttt{rel\_freq} $\times$ \texttt{log\_freq} & 0.206 [0.186, 0.226] & 100.0\\
\nopagebreak
 & \multirow{-5}{*}{\raggedright\arraybackslash Full context} & $\log(\sigma)$: \texttt{log\_freq} & -0.033 [-0.038, -0.029] & 0.0\\
\nopagebreak
 &  & $\hat{y}$ & 0.238 [0.227, 0.249] & 100.0\\
\nopagebreak
 &  & \texttt{rel\_freq} & 0.949 [0.905, 0.992] & 100.0\\
\nopagebreak
 &  & $\hat{y}$ $\times$ \texttt{log\_freq} & -0.007 [-0.013, -0.002] & 0.7\\
\nopagebreak
 &  & \texttt{rel\_freq} $\times$ \texttt{log\_freq} & 0.053 [0.033, 0.073] & 100.0\\
\nopagebreak
\multirow{-10}{*}[0.5\dimexpr\aboverulesep+\belowrulesep+\cmidrulewidth]{\raggedright\arraybackslash GPT-2-M} & \multirow{-5}{*}{\raggedright\arraybackslash Attention-zeroed} & $\log(\sigma)$: \texttt{log\_freq} & -0.042 [-0.047, -0.038] & 0.0\\
\cmidrule{1-5}\pagebreak[0]
 &  & $\hat{y}$ & 0.221 [0.210, 0.233] & 100.0\\
\nopagebreak
 &  & \texttt{rel\_freq} & 1.718 [1.674, 1.760] & 100.0\\
\nopagebreak
 &  & $\hat{y}$ $\times$ \texttt{log\_freq} & -0.001 [-0.006, 0.005] & 37.6\\
\nopagebreak
 &  & \texttt{rel\_freq} $\times$ \texttt{log\_freq} & 0.197 [0.177, 0.216] & 100.0\\
\nopagebreak
 & \multirow{-5}{*}{\raggedright\arraybackslash Full context} & $\log(\sigma)$: \texttt{log\_freq} & -0.029 [-0.033, -0.024] & 0.0\\
\nopagebreak
 &  & $\hat{y}$ & 0.223 [0.212, 0.235] & 100.0\\
\nopagebreak
 &  & \texttt{rel\_freq} & 1.010 [0.967, 1.053] & 100.0\\
\nopagebreak
 &  & $\hat{y}$ $\times$ \texttt{log\_freq} & -0.004 [-0.009, 0.002] & 11.1\\
\nopagebreak
 &  & \texttt{rel\_freq} $\times$ \texttt{log\_freq} & 0.056 [0.036, 0.075] & 100.0\\
\nopagebreak
\multirow{-10}{*}[0.5\dimexpr\aboverulesep+\belowrulesep+\cmidrulewidth]{\raggedright\arraybackslash GPT-2-L} & \multirow{-5}{*}{\raggedright\arraybackslash Attention-zeroed} & $\log(\sigma)$: \texttt{log\_freq} & -0.044 [-0.048, -0.039] & 0.0\\
\cmidrule{1-5}\pagebreak[0]
 &  & $\hat{y}$ & 0.219 [0.208, 0.230] & 100.0\\
\nopagebreak
 &  & \texttt{rel\_freq} & 1.718 [1.676, 1.760] & 100.0\\
\nopagebreak
 &  & $\hat{y}$ $\times$ \texttt{log\_freq} & 0.000 [-0.005, 0.006] & 51.8\\
\nopagebreak
 &  & \texttt{rel\_freq} $\times$ \texttt{log\_freq} & 0.175 [0.155, 0.195] & 100.0\\
\nopagebreak
 & \multirow{-5}{*}{\raggedright\arraybackslash Full context} & $\log(\sigma)$: \texttt{log\_freq} & -0.033 [-0.037, -0.028] & 0.0\\
\nopagebreak
 &  & $\hat{y}$ & 0.205 [0.194, 0.217] & 100.0\\
\nopagebreak
 &  & \texttt{rel\_freq} & 1.028 [0.983, 1.071] & 100.0\\
\nopagebreak
 &  & $\hat{y}$ $\times$ \texttt{log\_freq} & -0.007 [-0.013, -0.001] & 0.8\\
\nopagebreak
 &  & \texttt{rel\_freq} $\times$ \texttt{log\_freq} & 0.065 [0.045, 0.086] & 100.0\\
\nopagebreak
\multirow{-10}{*}[0.5\dimexpr\aboverulesep+\belowrulesep+\cmidrulewidth]{\raggedright\arraybackslash GPT-2-XL} & \multirow{-5}{*}{\raggedright\arraybackslash Attention-zeroed} & $\log(\sigma)$: \texttt{log\_freq} & -0.042 [-0.046, -0.037] & 0.0\\
\cmidrule{1-5}\pagebreak[0]
 &  & $\hat{y}$ & 0.196 [0.185, 0.207] & 100.0\\
\nopagebreak
 &  & \texttt{rel\_freq} & 1.676 [1.634, 1.718] & 100.0\\
\nopagebreak
 &  & $\hat{y}$ $\times$ \texttt{log\_freq} & -0.010 [-0.016, -0.005] & 0.0\\
\nopagebreak
 &  & \texttt{rel\_freq} $\times$ \texttt{log\_freq} & 0.237 [0.218, 0.256] & 100.0\\
\nopagebreak
 & \multirow{-5}{*}{\raggedright\arraybackslash Full context} & $\log(\sigma)$: \texttt{log\_freq} & -0.032 [-0.036, -0.027] & 0.0\\
\nopagebreak
 &  & $\hat{y}$ & 0.216 [0.205, 0.226] & 100.0\\
\nopagebreak
 &  & \texttt{rel\_freq} & 0.964 [0.920, 1.010] & 100.0\\
\nopagebreak
 &  & $\hat{y}$ $\times$ \texttt{log\_freq} & -0.008 [-0.013, -0.002] & 0.6\\
\nopagebreak
 &  & \texttt{rel\_freq} $\times$ \texttt{log\_freq} & 0.038 [0.017, 0.058] & 100.0\\
\nopagebreak
\multirow{-10}{*}[0.5\dimexpr\aboverulesep+\belowrulesep+\cmidrulewidth]{\raggedright\arraybackslash Pythia-160M} & \multirow{-5}{*}{\raggedright\arraybackslash Attention-zeroed} & $\log(\sigma)$: \texttt{log\_freq} & -0.042 [-0.046, -0.037] & 0.0\\
\cmidrule{1-5}\pagebreak[0]
 &  & $\hat{y}$ & 0.221 [0.211, 0.232] & 100.0\\
\nopagebreak
 &  & \texttt{rel\_freq} & 1.736 [1.693, 1.777] & 100.0\\
\nopagebreak
 &  & $\hat{y}$ $\times$ \texttt{log\_freq} & -0.003 [-0.008, 0.003] & 15.0\\
\nopagebreak
 &  & \texttt{rel\_freq} $\times$ \texttt{log\_freq} & 0.171 [0.152, 0.191] & 100.0\\
\nopagebreak
 & \multirow{-5}{*}{\raggedright\arraybackslash Full context} & $\log(\sigma)$: \texttt{log\_freq} & -0.029 [-0.033, -0.024] & 0.0\\
\nopagebreak
 &  & $\hat{y}$ & 0.250 [0.239, 0.261] & 100.0\\
\nopagebreak
 &  & \texttt{rel\_freq} & 0.940 [0.897, 0.983] & 100.0\\
\nopagebreak
 &  & $\hat{y}$ $\times$ \texttt{log\_freq} & -0.008 [-0.013, -0.002] & 0.4\\
\nopagebreak
 &  & \texttt{rel\_freq} $\times$ \texttt{log\_freq} & 0.052 [0.033, 0.072] & 100.0\\
\nopagebreak
\multirow{-10}{*}[0.5\dimexpr\aboverulesep+\belowrulesep+\cmidrulewidth]{\raggedright\arraybackslash Pythia-410M} & \multirow{-5}{*}{\raggedright\arraybackslash Attention-zeroed} & $\log(\sigma)$: \texttt{log\_freq} & -0.043 [-0.047, -0.038] & 0.0\\
\cmidrule{1-5}\pagebreak[0]
 &  & $\hat{y}$ & 0.225 [0.214, 0.236] & 100.0\\
\nopagebreak
 &  & \texttt{rel\_freq} & 1.730 [1.689, 1.773] & 100.0\\
\nopagebreak
 &  & $\hat{y}$ $\times$ \texttt{log\_freq} & -0.002 [-0.008, 0.003] & 20.8\\
\nopagebreak
 &  & \texttt{rel\_freq} $\times$ \texttt{log\_freq} & 0.155 [0.135, 0.175] & 100.0\\
\nopagebreak
 & \multirow{-5}{*}{\raggedright\arraybackslash Full context} & $\log(\sigma)$: \texttt{log\_freq} & -0.030 [-0.035, -0.026] & 0.0\\
\nopagebreak
 &  & $\hat{y}$ & 0.256 [0.245, 0.266] & 100.0\\
\nopagebreak
 &  & \texttt{rel\_freq} & 0.923 [0.879, 0.967] & 100.0\\
\nopagebreak
 &  & $\hat{y}$ $\times$ \texttt{log\_freq} & -0.013 [-0.019, -0.007] & 0.0\\
\nopagebreak
 &  & \texttt{rel\_freq} $\times$ \texttt{log\_freq} & 0.064 [0.045, 0.084] & 100.0\\
\nopagebreak
\multirow{-10}{*}[0.5\dimexpr\aboverulesep+\belowrulesep+\cmidrulewidth]{\raggedright\arraybackslash Pythia-1B} & \multirow{-5}{*}{\raggedright\arraybackslash Attention-zeroed} & $\log(\sigma)$: \texttt{log\_freq} & -0.042 [-0.046, -0.037] & 0.0\\
\cmidrule{1-5}\pagebreak[0]
 &  & $\hat{y}$ & 0.231 [0.220, 0.242] & 100.0\\
\nopagebreak
 &  & \texttt{rel\_freq} & 1.708 [1.665, 1.749] & 100.0\\
\nopagebreak
 &  & $\hat{y}$ $\times$ \texttt{log\_freq} & 0.001 [-0.004, 0.007] & 68.8\\
\nopagebreak
 &  & \texttt{rel\_freq} $\times$ \texttt{log\_freq} & 0.125 [0.105, 0.145] & 100.0\\
\nopagebreak
 & \multirow{-5}{*}{\raggedright\arraybackslash Full context} & $\log(\sigma)$: \texttt{log\_freq} & -0.034 [-0.039, -0.030] & 0.0\\
\nopagebreak
 &  & $\hat{y}$ & 0.233 [0.222, 0.244] & 100.0\\
\nopagebreak
 &  & \texttt{rel\_freq} & 1.069 [1.025, 1.111] & 100.0\\
\nopagebreak
 &  & $\hat{y}$ $\times$ \texttt{log\_freq} & -0.005 [-0.011, 0.001] & 5.0\\
\nopagebreak
 &  & \texttt{rel\_freq} $\times$ \texttt{log\_freq} & 0.067 [0.047, 0.087] & 100.0\\
\nopagebreak
\multirow{-10}{*}[0.5\dimexpr\aboverulesep+\belowrulesep+\cmidrulewidth]{\raggedright\arraybackslash OLMo-1B} & \multirow{-5}{*}{\raggedright\arraybackslash Attention-zeroed} & $\log(\sigma)$: \texttt{log\_freq} & -0.042 [-0.047, -0.037] & 0.0\\
\cmidrule{1-5}\pagebreak[0]
 &  & $\hat{y}$ & 0.245 [0.234, 0.256] & 100.0\\
\nopagebreak
 &  & \texttt{rel\_freq} & 1.683 [1.641, 1.726] & 100.0\\
\nopagebreak
 &  & $\hat{y}$ $\times$ \texttt{log\_freq} & -0.000 [-0.006, 0.005] & 44.0\\
\nopagebreak
 &  & \texttt{rel\_freq} $\times$ \texttt{log\_freq} & 0.100 [0.080, 0.120] & 100.0\\
\nopagebreak
 & \multirow{-5}{*}{\raggedright\arraybackslash Full context} & $\log(\sigma)$: \texttt{log\_freq} & -0.033 [-0.038, -0.029] & 0.0\\
\nopagebreak
 &  & $\hat{y}$ & 0.242 [0.231, 0.254] & 100.0\\
\nopagebreak
 &  & \texttt{rel\_freq} & 1.082 [1.039, 1.123] & 100.0\\
\nopagebreak
 &  & $\hat{y}$ $\times$ \texttt{log\_freq} & -0.010 [-0.016, -0.004] & 0.0\\
\nopagebreak
 &  & \texttt{rel\_freq} $\times$ \texttt{log\_freq} & 0.069 [0.049, 0.089] & 100.0\\
\nopagebreak
\multirow{-10}{*}[0.5\dimexpr\aboverulesep+\belowrulesep+\cmidrulewidth]{\raggedright\arraybackslash OLMo-7B} & \multirow{-5}{*}{\raggedright\arraybackslash Attention-zeroed} & $\log(\sigma)$: \texttt{log\_freq} & -0.041 [-0.045, -0.036] & 0.0\\
\cmidrule{1-5}\pagebreak[0]
 &  & $\hat{y}$ & 0.224 [0.213, 0.235] & 100.0\\
\nopagebreak
 &  & \texttt{rel\_freq} & 1.686 [1.644, 1.729] & 100.0\\
\nopagebreak
 &  & $\hat{y}$ $\times$ \texttt{log\_freq} & -0.002 [-0.008, 0.003] & 21.9\\
\nopagebreak
 &  & \texttt{rel\_freq} $\times$ \texttt{log\_freq} & 0.110 [0.090, 0.130] & 100.0\\
\nopagebreak
 & \multirow{-5}{*}{\raggedright\arraybackslash Full context} & $\log(\sigma)$: \texttt{log\_freq} & -0.033 [-0.038, -0.029] & 0.0\\
\nopagebreak
 &  & $\hat{y}$ & 0.237 [0.226, 0.248] & 100.0\\
\nopagebreak
 &  & \texttt{rel\_freq} & 0.979 [0.935, 1.022] & 100.0\\
\nopagebreak
 &  & $\hat{y}$ $\times$ \texttt{log\_freq} & -0.009 [-0.015, -0.003] & 0.2\\
\nopagebreak
 &  & \texttt{rel\_freq} $\times$ \texttt{log\_freq} & 0.058 [0.038, 0.077] & 100.0\\
\nopagebreak
\multirow{-10}{*}[0.5\dimexpr\aboverulesep+\belowrulesep+\cmidrulewidth]{\raggedright\arraybackslash OLMo-2-1B} & \multirow{-5}{*}{\raggedright\arraybackslash Attention-zeroed} & $\log(\sigma)$: \texttt{log\_freq} & -0.045 [-0.049, -0.040] & 0.0\\
\cmidrule{1-5}\pagebreak[0]
 &  & $\hat{y}$ & 0.249 [0.237, 0.260] & 100.0\\
\nopagebreak
 &  & \texttt{rel\_freq} & 1.591 [1.546, 1.635] & 100.0\\
\nopagebreak
 &  & $\hat{y}$ $\times$ \texttt{log\_freq} & -0.007 [-0.013, -0.001] & 0.5\\
\nopagebreak
 &  & \texttt{rel\_freq} $\times$ \texttt{log\_freq} & 0.081 [0.060, 0.102] & 100.0\\
\nopagebreak
 & \multirow{-5}{*}{\raggedright\arraybackslash Full context} & $\log(\sigma)$: \texttt{log\_freq} & -0.029 [-0.033, -0.025] & 0.0\\
\nopagebreak
 &  & $\hat{y}$ & 0.243 [0.232, 0.254] & 100.0\\
\nopagebreak
 &  & \texttt{rel\_freq} & 1.013 [0.970, 1.055] & 100.0\\
\nopagebreak
 &  & $\hat{y}$ $\times$ \texttt{log\_freq} & -0.001 [-0.007, 0.005] & 34.0\\
\nopagebreak
 &  & \texttt{rel\_freq} $\times$ \texttt{log\_freq} & 0.062 [0.042, 0.082] & 100.0\\
\nopagebreak
\multirow{-10}{*}[0.5\dimexpr\aboverulesep+\belowrulesep+\cmidrulewidth]{\raggedright\arraybackslash OLMo-2-7B} & \multirow{-5}{*}{\raggedright\arraybackslash Attention-zeroed} & $\log(\sigma)$: \texttt{log\_freq} & -0.038 [-0.042, -0.033] & 0.0\\
\cmidrule{1-5}\pagebreak[0]
 &  & $\hat{y}$ & 0.237 [0.226, 0.248] & 100.0\\
\nopagebreak
 &  & \texttt{rel\_freq} & 1.660 [1.617, 1.703] & 100.0\\
\nopagebreak
 &  & $\hat{y}$ $\times$ \texttt{log\_freq} & -0.001 [-0.006, 0.005] & 41.3\\
\nopagebreak
 &  & \texttt{rel\_freq} $\times$ \texttt{log\_freq} & 0.114 [0.094, 0.134] & 100.0\\
\nopagebreak
 & \multirow{-5}{*}{\raggedright\arraybackslash Full context} & $\log(\sigma)$: \texttt{log\_freq} & -0.030 [-0.034, -0.025] & 0.0\\
\nopagebreak
 &  & $\hat{y}$ & 0.244 [0.234, 0.255] & 100.0\\
\nopagebreak
 &  & \texttt{rel\_freq} & 1.055 [1.014, 1.097] & 100.0\\
\nopagebreak
 &  & $\hat{y}$ $\times$ \texttt{log\_freq} & -0.009 [-0.015, -0.003] & 0.0\\
\nopagebreak
 &  & \texttt{rel\_freq} $\times$ \texttt{log\_freq} & 0.060 [0.041, 0.080] & 100.0\\
\nopagebreak
\multirow{-10}{*}[0.5\dimexpr\aboverulesep+\belowrulesep+\cmidrulewidth]{\raggedright\arraybackslash Llama-3.2-1B} & \multirow{-5}{*}{\raggedright\arraybackslash Attention-zeroed} & $\log(\sigma)$: \texttt{log\_freq} & -0.042 [-0.047, -0.038] & 0.0\\
\cmidrule{1-5}\pagebreak[0]
 &  & $\hat{y}$ & 0.252 [0.241, 0.263] & 100.0\\
\nopagebreak
 &  & \texttt{rel\_freq} & 1.566 [1.522, 1.609] & 100.0\\
\nopagebreak
 &  & $\hat{y}$ $\times$ \texttt{log\_freq} & -0.006 [-0.012, -0.001] & 1.4\\
\nopagebreak
 &  & \texttt{rel\_freq} $\times$ \texttt{log\_freq} & 0.088 [0.068, 0.109] & 100.0\\
\nopagebreak
 & \multirow{-5}{*}{\raggedright\arraybackslash Full context} & $\log(\sigma)$: \texttt{log\_freq} & -0.031 [-0.035, -0.027] & 0.0\\
\nopagebreak
 &  & $\hat{y}$ & 0.226 [0.215, 0.237] & 100.0\\
\nopagebreak
 &  & \texttt{rel\_freq} & 1.093 [1.050, 1.136] & 100.0\\
\nopagebreak
 &  & $\hat{y}$ $\times$ \texttt{log\_freq} & -0.009 [-0.015, -0.003] & 0.1\\
\nopagebreak
 &  & \texttt{rel\_freq} $\times$ \texttt{log\_freq} & 0.071 [0.050, 0.091] & 100.0\\
\nopagebreak
\multirow{-10}{*}[0.5\dimexpr\aboverulesep+\belowrulesep+\cmidrulewidth]{\raggedright\arraybackslash Llama-3-8B} & \multirow{-5}{*}{\raggedright\arraybackslash Attention-zeroed} & $\log(\sigma)$: \texttt{log\_freq} & -0.037 [-0.042, -0.033] & 0.0\\*
\bottomrule

\caption{\label{tbl-relfreq}Frequency-dependent preference regression
(Equation~\ref{eq-relfreq}) for all 16 models at their final checkpoint,
by attention condition. \(y_{\text{true}}\) and \(\hat{y}\) are z-scored
within each fit; \texttt{rel\_freq} is a proportion from \(-0.5\) to
\(+0.5\) and \texttt{log\_freq} is centered but not scaled, so both mean
the same thing in every corpus. The last column gives the percentage of
posterior samples greater than zero. \(\log(\sigma)\):
\texttt{log\_freq} is the slope of the log residual scale on overall
frequency; it is negative in every fit, so residual spread decreases
with frequency. Item-specific knowledge predicts a negative \(\hat{y}\)
\(\times\) \texttt{log\_freq} and a positive \texttt{rel\_freq}
\(\times\) \texttt{log\_freq}. Attention-zeroing attenuates the latter
substantially; it does not attenuate the former, which instead grows
more negative in most models.}

\tabularnewline
\end{longtable}

\endgroup{}

\begin{figure}[H]

\centering{

\pandocbounded{\includegraphics[keepaspectratio]{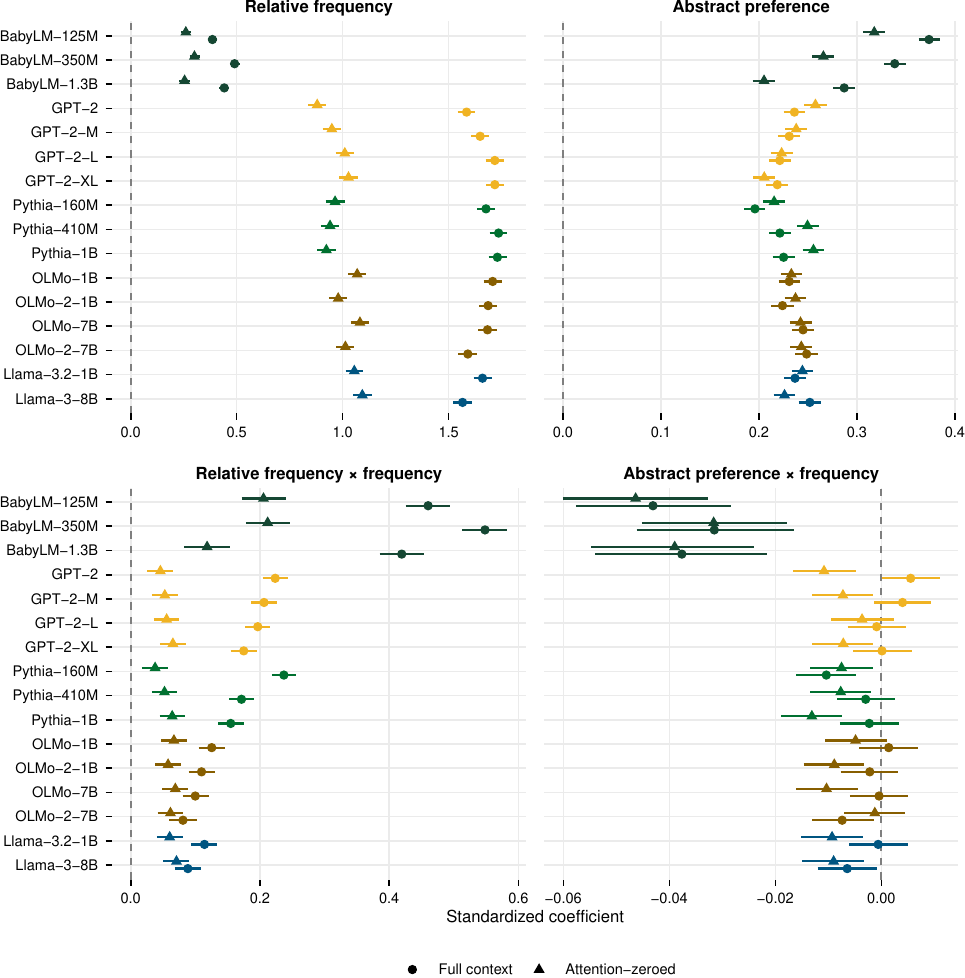}}

}

\caption{\label{fig-relfreq-coefs}The four fixed effects of
Equation~\ref{eq-relfreq} by model and attention condition. Top row: the
main effects of relative frequency and of abstract preferences. Bottom
row: each one's moderation by overall binomial frequency. Circles = full
context; triangles = attention-zeroed. Points = posterior mean; bars =
95\% credible intervals. Every panel carries its own x-scale.}

\end{figure}%

\subsection{Constant Residual Scale}\label{sec-appendix-constsigma}

Equation~\ref{eq-relfreq} models the residual scale as a function of
frequency. To check that this choice does not drive the results, we
refit all 116 fits (every final and training checkpoint, in both
attention conditions) with the same mean structure and a single residual
standard deviation. Table~\ref{tbl-constsigma} compares the two. No
fixed effect differs between them by more than 0.021, and the credible
intervals are nearly the same width. Of the 464 fixed-effect estimates,
5 differ in whether their 95\% credible interval excludes zero; all are
frequency interactions lying within 0.026 of zero under both fits. The
results are qualitatively unchanged.

\begin{table}

\centering{

\centering\begingroup\fontsize{8}{10}\selectfont

\begin{tabular}[t]{llllllr}
\toprule
Term & Checkpoints (fits) & $r$ & Max $|\Delta|$ & CI width, $\sigma \sim$ freq. & CI width, constant $\sigma$ & Changes\\
\midrule
 & Final (32) & 1.000 & 0.001 & 0.022 & 0.022 & 0\\

\multirow{-2}{*}{\raggedright\arraybackslash $\hat{y}$} & Training (84) & 1.000 & 0.000 & 0.023 & 0.023 & 0\\
\cmidrule{1-7}
 & Final (32) & 1.000 & 0.003 & 0.079 & 0.078 & 0\\

\multirow{-2}{*}{\raggedright\arraybackslash \texttt{rel\_freq}} & Training (84) & 1.000 & 0.002 & 0.069 & 0.068 & 0\\
\cmidrule{1-7}
 & Final (32) & 0.995 & 0.004 & 0.015 & 0.015 & 2\\

\multirow{-2}{*}{\raggedright\arraybackslash $\hat{y}$ $\times$ \texttt{log\_freq}} & Training (84) & 0.998 & 0.003 & 0.022 & 0.022 & 1\\
\cmidrule{1-7}
 & Final (32) & 0.999 & 0.018 & 0.045 & 0.046 & 0\\

\multirow{-2}{*}{\raggedright\arraybackslash \texttt{rel\_freq} $\times$ \texttt{log\_freq}} & Training (84) & 1.000 & 0.021 & 0.059 & 0.059 & 2\\
\bottomrule
\end{tabular}
\endgroup{}

}

\caption{\label{tbl-constsigma}Comparison of Equation~\ref{eq-relfreq}
with \(\log(\sigma) \sim\) \texttt{log\_freq} (as reported) and with a
constant \(\sigma\), over all final and training checkpoints in both
attention conditions. \(r\): correlation of posterior means across fits.
Max \(|\Delta|\): largest absolute difference in posterior mean. CI
width: mean width of the 95\% credible interval. Changes: number of fits
in which the two models disagree on whether the 95\% credible interval
excludes zero.}

\end{table}%

\clearpage

\section{Experiment 1: Supplementary Results}\label{sec-appendix-exp1}

This appendix provides supplementary materials for Experiment 1, which
examined final-layer probe performance for the three BabyLM models.
Subsections report full R² tables with their label-shuffle controls, and
a word-level replication.

\subsection{Probe and Control R²}\label{sec-appendix-full-r2-babylm}

Probe R² at the final hidden layer for the BabyLM models, at the
binomial level by attention condition, alongside the control probe fit
to randomly permuted labels on the same folds. ΔR² is the difference
between the two.

\begingroup\fontsize{8}{10}\selectfont

\begin{longtable}[t]{llllll}

\toprule
Model & Condition & Split & R² & Control R² & ΔR²\\
\midrule
\endfirsthead
\multicolumn{6}{@{}l}{\textit{(continued)}}\\
\toprule
Model & Condition & Split & R² & Control R² & ΔR²\\
\midrule
\endhead

\endfoot
\endlastfoot
 &  & B & 0.129 (0.004) & 0.0001 (0.0001) & 0.129\\
\nopagebreak
 & \multirow{-2}{*}{\raggedright\arraybackslash Full context} & W & 0.102 (0.027) & 0.0003 (0.0006) & 0.102\\
\nopagebreak
 &  & B & 0.096 (0.005) & 0.0000 (0.0000) & 0.096\\
\nopagebreak
\multirow{-4}{*}[0.5\dimexpr\aboverulesep+\belowrulesep+\cmidrulewidth]{\raggedright\arraybackslash BabyLM-125M} & \multirow{-2}{*}{\raggedright\arraybackslash Attention-zeroed} & W & 0.080 (0.024) & 0.0003 (0.0003) & 0.080\\
\cmidrule{1-6}\pagebreak[0]
 &  & B & 0.110 (0.005) & 0.0000 (0.0001) & 0.110\\
\nopagebreak
 & \multirow{-2}{*}{\raggedright\arraybackslash Full context} & W & 0.093 (0.015) & 0.0003 (0.0004) & 0.093\\
\nopagebreak
 &  & B & 0.070 (0.005) & 0.0001 (0.0003) & 0.070\\
\nopagebreak
\multirow{-4}{*}[0.5\dimexpr\aboverulesep+\belowrulesep+\cmidrulewidth]{\raggedright\arraybackslash BabyLM-350M} & \multirow{-2}{*}{\raggedright\arraybackslash Attention-zeroed} & W & 0.065 (0.015) & 0.0006 (0.0007) & 0.064\\
\cmidrule{1-6}\pagebreak[0]
 &  & B & 0.068 (0.004) & 0.0000 (0.0000) & 0.068\\
\nopagebreak
 & \multirow{-2}{*}{\raggedright\arraybackslash Full context} & W & 0.058 (0.011) & 0.0002 (0.0003) & 0.058\\
\nopagebreak
 &  & B & 0.042 (0.005) & 0.0000 (0.0000) & 0.042\\
\nopagebreak
\multirow{-4}{*}[0.5\dimexpr\aboverulesep+\belowrulesep+\cmidrulewidth]{\raggedright\arraybackslash BabyLM-1.3B} & \multirow{-2}{*}{\raggedright\arraybackslash Attention-zeroed} & W & 0.038 (0.016) & 0.0005 (0.0005) & 0.038\\*
\bottomrule

\caption{\label{tbl-r2-babylm}Probe R² at the final hidden layer for
BabyLM models, at the binomial level by attention condition, with the
label-shuffle control and ΔR² (R² minus control). B = binomial-held-out
split; W = word-held-out split. SD across 10 folds in parentheses.
Control values carry an extra decimal place because they sit near zero.}

\tabularnewline
\end{longtable}

\endgroup{}

\subsection{Cross-Model Agreement on Novel
Binomials}\label{sec-appendix-agreement}

A binomial absent from the training corpus cannot have been memorized
(definitionally), but the model still assigns a preference, and that
value is some deterministic function of the two words' representations.
Such a function could reflect systematic knowledge, or it could be an
arbitrary consequence of a particular set of weights. Probe
generalization cannot distinguish these, because both are systematic
functions of the input and both transfer to held-out words. Agreement
between independently trained models can: an arbitrary function of one
model's weights has no reason to match another model's preferences.

We therefore correlate \(y_{\text{true}}\) across models on identical
binomials, separately for the attested and novel sets and for both
attention conditions. As a baseline we shuffle one model's values, which
removes any pairing between models while preserving both distributions.

The three BabyLM models are the decisive comparison. They share a
training corpus and the order in which it was presented but differ in
capacity, and they are the only models for which the novel binomials are
genuinely absent from training (Section~\ref{sec-methods}). On novel
binomials they agree at \(r = 0.50\) under full context and \(r = 0.49\)
under attention-zeroing, against a shuffled baseline of
\(r \approx 0.00\). In other words, preferences for binomials the models
never encountered are reproducible across models of different sizes
trained on the same data. They are therefore not arbitrary.

Two further patterns appear in Table~\ref{tbl-agreement}. Agreement
within a family is roughly constant across all four cells, between
\(r = 0.77\) and \(0.81\), and agreement between families is nearly as
stable, between \(0.62\) and \(0.67\). Both hold up on novel binomials
and under attention-zeroing: what the models share is confined neither
to binomials they were trained on nor to models that share a training
corpus.

\begingroup\fontsize{8}{10}\selectfont

\begin{longtable}[t]{lllll}

\toprule
Set & Condition & Scope & $r$ & Shuffled\\
\midrule
\endfirsthead
\multicolumn{5}{@{}l}{\textit{(continued)}}\\
\toprule
Set & Condition & Scope & $r$ & Shuffled\\
\midrule
\endhead

\endfoot
\endlastfoot
 &  & All & 0.640 & -0.009\\
\nopagebreak
 &  & Within family & 0.767 & -0.009\\
\nopagebreak
 &  & Between family & 0.616 & -0.009\\
\nopagebreak
 & \multirow{-4}{*}{\raggedright\arraybackslash Attention-zeroed} & Within BabyLM & 0.520 & -0.009\\
\nopagebreak
 &  & All & 0.691 & 0.004\\
\nopagebreak
 &  & Within family & 0.809 & 0.004\\
\nopagebreak
 &  & Between family & 0.669 & 0.004\\
\nopagebreak
\multirow{-8}{*}[0.5\dimexpr\aboverulesep+\belowrulesep+\cmidrulewidth]{\raggedright\arraybackslash Attested} & \multirow{-4}{*}{\raggedright\arraybackslash Full context} & Within BabyLM & 0.578 & 0.004\\
\cmidrule{1-5}\pagebreak[0]
 &  & All & 0.647 & -0.002\\
\nopagebreak
 &  & Within family & 0.778 & -0.002\\
\nopagebreak
 &  & Between family & 0.623 & -0.002\\
\nopagebreak
 & \multirow{-4}{*}{\raggedright\arraybackslash Attention-zeroed} & Within BabyLM & 0.486 & -0.002\\
\nopagebreak
 &  & All & 0.658 & -0.000\\
\nopagebreak
 &  & Within family & 0.787 & -0.000\\
\nopagebreak
 &  & Between family & 0.634 & -0.000\\
\nopagebreak
\multirow{-8}{*}[0.5\dimexpr\aboverulesep+\belowrulesep+\cmidrulewidth]{\raggedright\arraybackslash Novel} & \multirow{-4}{*}{\raggedright\arraybackslash Full context} & Within BabyLM & 0.496 & -0.000\\*
\bottomrule

\caption{\label{tbl-agreement}Cross-model agreement (Pearson \(r\) on
\(y_{\text{true}}\)) for identical binomials, by item set and attention
condition. Shuffled = one model's values permuted. Within-family
averages over model pairs from the same family; BabyLM is broken out
because its novel binomials are genuinely absent from those models'
training corpus.}

\tabularnewline
\end{longtable}

\endgroup{}

\subsection{Word-Level Replication}\label{sec-appendix-words-only-exp1}

We trained the MLP probe using word-level representations for the three
BabyLM models to verify that the preference signal is not an artifact of
mean pooling across the full binomial phrase. Under this condition the
probe receives a concatenation of two word vectors, each read from the
ordering in which its own word comes first. Because causal masking
prevents a word in first position from attending to the word that
follows it, neither vector carries any information about the other word,
so the probe cannot use any interaction between the two. Both are still
conditioned on the same preceding sentence context, which the two
orderings share.

Binomial-held-out R² ranges from 0.07 to 0.13, matching the
corresponding binomial-level values (0.07--0.13). The generalization
pattern is preserved: word-held-out R² is consistently lower than
binomial-held-out R² for all three models (word-held-out 0.06--0.09;
binomial-minus-word gap 0.018--0.041), confirming that the lexical
generalization cost seen at the binomial level is a property of the
lexical representation itself rather than an artifact of the mean-pooled
representation. The frequency-dependent preference regression was fit at
the binomial level only, so it has no word-level counterpart. Full
results are in Table~\ref{tbl-r2-babylm-words-only}.

\begingroup\fontsize{8}{10}\selectfont

\begin{longtable}[t]{llllll}

\toprule
Model & Mode & Split & R² & Ctrl & ΔR²\\
\midrule
\endfirsthead
\multicolumn{6}{@{}l}{\textit{(continued)}}\\
\toprule
Model & Mode & Split & R² & Ctrl & ΔR²\\
\midrule
\endhead

\endfoot
\endlastfoot
 &  & B & 0.134 (0.005) & 0.000 (0.000) & 0.134\\
\nopagebreak
\multirow{-2}{*}{\raggedright\arraybackslash BabyLM-125M} &  & W & 0.093 (0.025) & 0.000 (0.000) & 0.093\\
 &  & B & 0.111 (0.004) & 0.000 (0.000) & 0.111\\
\nopagebreak
\multirow{-2}{*}{\raggedright\arraybackslash BabyLM-350M} &  & W & 0.086 (0.014) & 0.000 (0.000) & 0.086\\
 &  & B & 0.073 (0.004) & 0.000 (0.000) & 0.073\\
\nopagebreak
\multirow{-2}{*}{\raggedright\arraybackslash BabyLM-1.3B} & \multirow{-6}{*}{\raggedright\arraybackslash Word-level} & W & 0.055 (0.012) & 0.000 (0.000) & 0.055\\*
\bottomrule

\caption{\label{tbl-r2-babylm-words-only}Word-level probe R² and ΔR²
(main \(-\) control R²) for BabyLM models (final layer). B =
binomial-held-out split; W = word-held-out split. SD across 10 folds in
parentheses.}

\tabularnewline
\end{longtable}

\endgroup{}

\newpage

\section{Experiment 2: Supplementary Results}\label{sec-appendix-exp2}

This appendix provides supplementary materials for Experiment 2, which
examined final-layer representations across all 16 models from five
families. Subsections report full R² tables with their label-shuffle
controls, and a word-level replication. Coefficients for the
frequency-dependent preference regression are in
Appendix~\ref{sec-appendix-relfreq}.

\subsection{Probe and Control R²}\label{sec-appendix-full-r2}

Probe R² for all 16 models at the final hidden layer, binomial-level
input mode, by attention condition and cross-validation split, alongside
the label-shuffle control fit on the same folds and the resulting ΔR². B
= binomial-held-out; W = word-held-out. SD across 10 folds in
parentheses.

\begingroup\fontsize{7}{9}\selectfont

\begin{longtable}[t]{llllll}

\toprule
Model & Condition & Split & R² & Control R² & ΔR²\\
\midrule
\endfirsthead
\multicolumn{6}{@{}l}{\textit{(continued)}}\\
\toprule
Model & Condition & Split & R² & Control R² & ΔR²\\
\midrule
\endhead

\endfoot
\endlastfoot
 &  & B & 0.129 (0.004) & 0.0001 (0.0001) & 0.129\\
\nopagebreak
 & \multirow{-2}{*}{\raggedright\arraybackslash Full context} & W & 0.102 (0.027) & 0.0003 (0.0006) & 0.102\\
\nopagebreak
 &  & B & 0.096 (0.005) & 0.0000 (0.0000) & 0.096\\
\nopagebreak
\multirow{-4}{*}[0.5\dimexpr\aboverulesep+\belowrulesep+\cmidrulewidth]{\raggedright\arraybackslash BabyLM-125M} & \multirow{-2}{*}{\raggedright\arraybackslash Attention-zeroed} & W & 0.080 (0.024) & 0.0003 (0.0003) & 0.080\\
\cmidrule{1-6}\pagebreak[0]
 &  & B & 0.110 (0.005) & 0.0000 (0.0001) & 0.110\\
\nopagebreak
 & \multirow{-2}{*}{\raggedright\arraybackslash Full context} & W & 0.093 (0.015) & 0.0003 (0.0004) & 0.093\\
\nopagebreak
 &  & B & 0.070 (0.005) & 0.0001 (0.0003) & 0.070\\
\nopagebreak
\multirow{-4}{*}[0.5\dimexpr\aboverulesep+\belowrulesep+\cmidrulewidth]{\raggedright\arraybackslash BabyLM-350M} & \multirow{-2}{*}{\raggedright\arraybackslash Attention-zeroed} & W & 0.065 (0.015) & 0.0006 (0.0007) & 0.064\\
\cmidrule{1-6}\pagebreak[0]
 &  & B & 0.068 (0.004) & 0.0000 (0.0000) & 0.068\\
\nopagebreak
 & \multirow{-2}{*}{\raggedright\arraybackslash Full context} & W & 0.058 (0.011) & 0.0002 (0.0003) & 0.058\\
\nopagebreak
 &  & B & 0.042 (0.005) & 0.0000 (0.0000) & 0.042\\
\nopagebreak
\multirow{-4}{*}[0.5\dimexpr\aboverulesep+\belowrulesep+\cmidrulewidth]{\raggedright\arraybackslash BabyLM-1.3B} & \multirow{-2}{*}{\raggedright\arraybackslash Attention-zeroed} & W & 0.038 (0.016) & 0.0005 (0.0005) & 0.038\\
\cmidrule{1-6}\pagebreak[0]
 &  & B & 0.181 (0.011) & 0.0001 (0.0001) & 0.181\\
\nopagebreak
 & \multirow{-2}{*}{\raggedright\arraybackslash Full context} & W & 0.155 (0.046) & 0.0005 (0.0006) & 0.155\\
\nopagebreak
 &  & B & 0.115 (0.006) & 0.0000 (0.0000) & 0.115\\
\nopagebreak
\multirow{-4}{*}[0.5\dimexpr\aboverulesep+\belowrulesep+\cmidrulewidth]{\raggedright\arraybackslash GPT-2} & \multirow{-2}{*}{\raggedright\arraybackslash Attention-zeroed} & W & 0.106 (0.030) & 0.0004 (0.0008) & 0.105\\
\cmidrule{1-6}\pagebreak[0]
 &  & B & 0.184 (0.010) & 0.0001 (0.0002) & 0.184\\
\nopagebreak
 & \multirow{-2}{*}{\raggedright\arraybackslash Full context} & W & 0.166 (0.044) & 0.0008 (0.0010) & 0.165\\
\nopagebreak
 &  & B & 0.105 (0.006) & 0.0001 (0.0001) & 0.105\\
\nopagebreak
\multirow{-4}{*}[0.5\dimexpr\aboverulesep+\belowrulesep+\cmidrulewidth]{\raggedright\arraybackslash GPT-2-M} & \multirow{-2}{*}{\raggedright\arraybackslash Attention-zeroed} & W & 0.094 (0.024) & 0.0004 (0.0006) & 0.093\\
\cmidrule{1-6}\pagebreak[0]
 &  & B & 0.184 (0.010) & 0.0000 (0.0000) & 0.184\\
\nopagebreak
 & \multirow{-2}{*}{\raggedright\arraybackslash Full context} & W & 0.168 (0.052) & 0.0005 (0.0007) & 0.167\\
\nopagebreak
 &  & B & 0.103 (0.009) & 0.0001 (0.0001) & 0.102\\
\nopagebreak
\multirow{-4}{*}[0.5\dimexpr\aboverulesep+\belowrulesep+\cmidrulewidth]{\raggedright\arraybackslash GPT-2-L} & \multirow{-2}{*}{\raggedright\arraybackslash Attention-zeroed} & W & 0.091 (0.020) & 0.0005 (0.0007) & 0.091\\
\cmidrule{1-6}\pagebreak[0]
 &  & B & 0.184 (0.010) & 0.0000 (0.0001) & 0.184\\
\nopagebreak
 & \multirow{-2}{*}{\raggedright\arraybackslash Full context} & W & 0.169 (0.044) & 0.0006 (0.0007) & 0.169\\
\nopagebreak
 &  & B & 0.100 (0.008) & 0.0000 (0.0000) & 0.100\\
\nopagebreak
\multirow{-4}{*}[0.5\dimexpr\aboverulesep+\belowrulesep+\cmidrulewidth]{\raggedright\arraybackslash GPT-2-XL} & \multirow{-2}{*}{\raggedright\arraybackslash Attention-zeroed} & W & 0.091 (0.027) & 0.0004 (0.0007) & 0.090\\
\cmidrule{1-6}\pagebreak[0]
 &  & B & 0.156 (0.010) & 0.0001 (0.0001) & 0.156\\
\nopagebreak
 & \multirow{-2}{*}{\raggedright\arraybackslash Full context} & W & 0.140 (0.034) & 0.0003 (0.0004) & 0.140\\
\nopagebreak
 &  & B & 0.087 (0.009) & 0.0000 (0.0000) & 0.087\\
\nopagebreak
\multirow{-4}{*}[0.5\dimexpr\aboverulesep+\belowrulesep+\cmidrulewidth]{\raggedright\arraybackslash Pythia-160M} & \multirow{-2}{*}{\raggedright\arraybackslash Attention-zeroed} & W & 0.072 (0.022) & 0.0004 (0.0006) & 0.071\\
\cmidrule{1-6}\pagebreak[0]
 &  & B & 0.181 (0.008) & 0.0000 (0.0000) & 0.181\\
\nopagebreak
 & \multirow{-2}{*}{\raggedright\arraybackslash Full context} & W & 0.161 (0.044) & 0.0005 (0.0007) & 0.161\\
\nopagebreak
 &  & B & 0.097 (0.007) & 0.0000 (0.0000) & 0.097\\
\nopagebreak
\multirow{-4}{*}[0.5\dimexpr\aboverulesep+\belowrulesep+\cmidrulewidth]{\raggedright\arraybackslash Pythia-410M} & \multirow{-2}{*}{\raggedright\arraybackslash Attention-zeroed} & W & 0.084 (0.017) & 0.0008 (0.0012) & 0.083\\
\cmidrule{1-6}\pagebreak[0]
 &  & B & 0.200 (0.008) & 0.0000 (0.0000) & 0.200\\
\nopagebreak
 & \multirow{-2}{*}{\raggedright\arraybackslash Full context} & W & 0.186 (0.042) & 0.0005 (0.0005) & 0.186\\
\nopagebreak
 &  & B & 0.107 (0.005) & 0.0001 (0.0002) & 0.107\\
\nopagebreak
\multirow{-4}{*}[0.5\dimexpr\aboverulesep+\belowrulesep+\cmidrulewidth]{\raggedright\arraybackslash Pythia-1B} & \multirow{-2}{*}{\raggedright\arraybackslash Attention-zeroed} & W & 0.096 (0.020) & 0.0003 (0.0003) & 0.095\\
\cmidrule{1-6}\pagebreak[0]
 &  & B & 0.192 (0.008) & 0.0000 (0.0001) & 0.192\\
\nopagebreak
 & \multirow{-2}{*}{\raggedright\arraybackslash Full context} & W & 0.181 (0.034) & 0.0002 (0.0003) & 0.180\\
\nopagebreak
 &  & B & 0.108 (0.007) & 0.0000 (0.0000) & 0.108\\
\nopagebreak
\multirow{-4}{*}[0.5\dimexpr\aboverulesep+\belowrulesep+\cmidrulewidth]{\raggedright\arraybackslash OLMo-1B} & \multirow{-2}{*}{\raggedright\arraybackslash Attention-zeroed} & W & 0.094 (0.028) & 0.0001 (0.0001) & 0.094\\
\cmidrule{1-6}\pagebreak[0]
 &  & B & 0.206 (0.009) & 0.0001 (0.0001) & 0.206\\
\nopagebreak
 & \multirow{-2}{*}{\raggedright\arraybackslash Full context} & W & 0.191 (0.034) & 0.0003 (0.0002) & 0.190\\
\nopagebreak
 &  & B & 0.115 (0.007) & 0.0000 (0.0000) & 0.115\\
\nopagebreak
\multirow{-4}{*}[0.5\dimexpr\aboverulesep+\belowrulesep+\cmidrulewidth]{\raggedright\arraybackslash OLMo-7B} & \multirow{-2}{*}{\raggedright\arraybackslash Attention-zeroed} & W & 0.102 (0.032) & 0.0003 (0.0005) & 0.101\\
\cmidrule{1-6}\pagebreak[0]
 &  & B & 0.185 (0.010) & 0.0000 (0.0000) & 0.185\\
\nopagebreak
 & \multirow{-2}{*}{\raggedright\arraybackslash Full context} & W & 0.174 (0.038) & 0.0006 (0.0006) & 0.173\\
\nopagebreak
 &  & B & 0.096 (0.006) & 0.0001 (0.0001) & 0.096\\
\nopagebreak
\multirow{-4}{*}[0.5\dimexpr\aboverulesep+\belowrulesep+\cmidrulewidth]{\raggedright\arraybackslash OLMo-2-1B} & \multirow{-2}{*}{\raggedright\arraybackslash Attention-zeroed} & W & 0.085 (0.022) & 0.0005 (0.0009) & 0.085\\
\cmidrule{1-6}\pagebreak[0]
 &  & B & 0.210 (0.008) & 0.0000 (0.0000) & 0.210\\
\nopagebreak
 & \multirow{-2}{*}{\raggedright\arraybackslash Full context} & W & 0.197 (0.046) & 0.0009 (0.0011) & 0.197\\
\nopagebreak
 &  & B & 0.114 (0.007) & 0.0000 (0.0000) & 0.114\\
\nopagebreak
\multirow{-4}{*}[0.5\dimexpr\aboverulesep+\belowrulesep+\cmidrulewidth]{\raggedright\arraybackslash OLMo-2-7B} & \multirow{-2}{*}{\raggedright\arraybackslash Attention-zeroed} & W & 0.100 (0.025) & 0.0004 (0.0006) & 0.099\\
\cmidrule{1-6}\pagebreak[0]
 &  & B & 0.193 (0.010) & 0.0000 (0.0000) & 0.193\\
\nopagebreak
 & \multirow{-2}{*}{\raggedright\arraybackslash Full context} & W & 0.178 (0.042) & 0.0004 (0.0008) & 0.178\\
\nopagebreak
 &  & B & 0.108 (0.008) & 0.0001 (0.0001) & 0.108\\
\nopagebreak
\multirow{-4}{*}[0.5\dimexpr\aboverulesep+\belowrulesep+\cmidrulewidth]{\raggedright\arraybackslash Llama-3.2-1B} & \multirow{-2}{*}{\raggedright\arraybackslash Attention-zeroed} & W & 0.092 (0.029) & 0.0004 (0.0005) & 0.092\\
\cmidrule{1-6}\pagebreak[0]
 &  & B & 0.201 (0.006) & 0.0001 (0.0001) & 0.201\\
\nopagebreak
 & \multirow{-2}{*}{\raggedright\arraybackslash Full context} & W & 0.190 (0.034) & 0.0001 (0.0001) & 0.190\\
\nopagebreak
 &  & B & 0.110 (0.006) & 0.0001 (0.0001) & 0.110\\
\nopagebreak
\multirow{-4}{*}[0.5\dimexpr\aboverulesep+\belowrulesep+\cmidrulewidth]{\raggedright\arraybackslash Llama-3-8B} & \multirow{-2}{*}{\raggedright\arraybackslash Attention-zeroed} & W & 0.098 (0.033) & 0.0006 (0.0005) & 0.097\\*
\bottomrule

\caption{\label{tbl-r2}Probe R² at the final hidden layer for all 16
models, at the binomial level by attention condition, with the
label-shuffle control and ΔR² (R² minus control). B = binomial-held-out
split; W = word-held-out split. SD across 10 folds in parentheses.
Control values carry an extra decimal place because they sit near zero.}

\tabularnewline
\end{longtable}

\endgroup{}

\subsection{Word-Level Replication}\label{sec-appendix-words-only-exp2}

Across all 16 models, word-level probing reproduces the main findings
from Experiment 2. Binomial-held-out R² is one to three percentage
points lower than the corresponding binomial-level values in the
thirteen large-scale models, and marginally higher in the three BabyLMs,
but rank order across families and the generalization pattern
(binomial-held-out \textgreater{} word-held-out) are preserved in every
case. For GPT-2, binomial-held-out R² under word-level probing ranges
from 0.16 to 0.17 (vs.~0.18 at the binomial level); for Pythia,
0.15--0.18 (vs.~0.16--0.20); for OLMo, 0.17--0.18 (vs.~0.19--0.21); for
Llama, 0.17--0.18 (vs.~0.19--0.20). The generalization gaps
(binomial-held-out minus word-held-out) range from 0.019 to 0.030 across
large-scale models, closely matching the corresponding binomial-level
gaps (0.011--0.026). Full results are in Table~\ref{tbl-r2-words-only}.

\begingroup\fontsize{8}{10}\selectfont

\begin{longtable}[t]{lllllll}

\toprule
Family & Model & Mode & Split & R² & Ctrl & ΔR²\\
\midrule
\endfirsthead
\multicolumn{7}{@{}l}{\textit{(continued)}}\\
\toprule
Family & Model & Mode & Split & R² & Ctrl & ΔR²\\
\midrule
\endhead

\endfoot
\endlastfoot
 &  &  & B & 0.134 (0.005) & 0.000 (0.000) & 0.134\\
\nopagebreak
 & \multirow{-2}{*}{\raggedright\arraybackslash BabyLM-125M} &  & W & 0.093 (0.025) & 0.000 (0.000) & 0.093\\
\nopagebreak
 &  &  & B & 0.111 (0.004) & 0.000 (0.000) & 0.111\\
\nopagebreak
 & \multirow{-2}{*}{\raggedright\arraybackslash BabyLM-350M} &  & W & 0.086 (0.014) & 0.000 (0.000) & 0.086\\
\nopagebreak
 &  &  & B & 0.073 (0.004) & 0.000 (0.000) & 0.073\\
\nopagebreak
\multirow{-6}{*}[1\dimexpr\aboverulesep+\belowrulesep+\cmidrulewidth]{\raggedright\arraybackslash BabyLM} & \multirow{-2}{*}{\raggedright\arraybackslash BabyLM-1.3B} &  & W & 0.055 (0.012) & 0.000 (0.000) & 0.055\\
 &  &  & B & 0.172 (0.006) & 0.000 (0.000) & 0.172\\
\nopagebreak
 & \multirow{-2}{*}{\raggedright\arraybackslash GPT-2} &  & W & 0.142 (0.041) & 0.001 (0.001) & 0.141\\
\nopagebreak
 &  &  & B & 0.169 (0.007) & 0.000 (0.000) & 0.169\\
\nopagebreak
 & \multirow{-2}{*}{\raggedright\arraybackslash GPT-2-M} &  & W & 0.146 (0.038) & 0.001 (0.001) & 0.145\\
\nopagebreak
 &  &  & B & 0.166 (0.006) & 0.000 (0.000) & 0.166\\
\nopagebreak
 & \multirow{-2}{*}{\raggedright\arraybackslash GPT-2-L} &  & W & 0.145 (0.038) & 0.000 (0.001) & 0.145\\
\nopagebreak
 &  &  & B & 0.164 (0.008) & 0.000 (0.000) & 0.164\\
\nopagebreak
\multirow{-8}{*}[1.5\dimexpr\aboverulesep+\belowrulesep+\cmidrulewidth]{\raggedright\arraybackslash GPT-2} & \multirow{-2}{*}{\raggedright\arraybackslash GPT-2-XL} &  & W & 0.138 (0.041) & 0.001 (0.001) & 0.137\\
 &  &  & B & 0.173 (0.007) & 0.000 (0.000) & 0.173\\
\nopagebreak
 & \multirow{-2}{*}{\raggedright\arraybackslash Llama-3.2-1B} &  & W & 0.147 (0.047) & 0.001 (0.001) & 0.146\\
\nopagebreak
 &  &  & B & 0.175 (0.007) & 0.000 (0.000) & 0.175\\
\nopagebreak
\multirow{-4}{*}[0.5\dimexpr\aboverulesep+\belowrulesep+\cmidrulewidth]{\raggedright\arraybackslash Llama} & \multirow{-2}{*}{\raggedright\arraybackslash Llama-3-8B} &  & W & 0.153 (0.036) & 0.000 (0.000) & 0.153\\
 &  &  & B & 0.173 (0.008) & 0.000 (0.000) & 0.173\\
\nopagebreak
 & \multirow{-2}{*}{\raggedright\arraybackslash OLMo-1B} &  & W & 0.152 (0.043) & 0.000 (0.000) & 0.151\\
\nopagebreak
 &  &  & B & 0.179 (0.008) & 0.000 (0.000) & 0.179\\
\nopagebreak
 & \multirow{-2}{*}{\raggedright\arraybackslash OLMo-7B} &  & W & 0.159 (0.033) & 0.000 (0.001) & 0.159\\
\nopagebreak
 &  &  & B & 0.168 (0.006) & 0.000 (0.000) & 0.168\\
\nopagebreak
 & \multirow{-2}{*}{\raggedright\arraybackslash OLMo-2-1B} &  & W & 0.141 (0.039) & 0.000 (0.001) & 0.141\\
\nopagebreak
 &  &  & B & 0.181 (0.007) & 0.000 (0.000) & 0.181\\
\nopagebreak
\multirow{-8}{*}[1.5\dimexpr\aboverulesep+\belowrulesep+\cmidrulewidth]{\raggedright\arraybackslash OLMo} & \multirow{-2}{*}{\raggedright\arraybackslash OLMo-2-7B} &  & W & 0.163 (0.040) & 0.000 (0.001) & 0.162\\
 &  &  & B & 0.147 (0.007) & 0.000 (0.000) & 0.147\\
\nopagebreak
 & \multirow{-2}{*}{\raggedright\arraybackslash Pythia-160M} &  & W & 0.127 (0.037) & 0.000 (0.000) & 0.127\\
\nopagebreak
 &  &  & B & 0.166 (0.006) & 0.000 (0.000) & 0.166\\
\nopagebreak
 & \multirow{-2}{*}{\raggedright\arraybackslash Pythia-410M} &  & W & 0.138 (0.042) & 0.000 (0.000) & 0.138\\
\nopagebreak
 &  &  & B & 0.180 (0.006) & 0.000 (0.000) & 0.180\\
\nopagebreak
\multirow{-6}{*}[1\dimexpr\aboverulesep+\belowrulesep+\cmidrulewidth]{\raggedright\arraybackslash Pythia} & \multirow{-2}{*}{\raggedright\arraybackslash Pythia-1B} & \multirow{-32}{*}{\raggedright\arraybackslash Word-level} & W & 0.153 (0.042) & 0.000 (0.000) & 0.153\\*
\bottomrule

\caption{\label{tbl-r2-words-only}Word-level probe R² and ΔR² (main
\(-\) control R²) for all 16 models (final layer). B = binomial-held-out
split; W = word-held-out split. SD across 10 folds in parentheses.}

\tabularnewline
\end{longtable}

\endgroup{}

\newpage

\section{Experiment 3: Supplementary Results}\label{sec-appendix-exp3}

This appendix provides supplementary materials for Experiment 3, which
tracked probe R² and the frequency-dependent preference regression
across training checkpoints for BabyLM and Pythia. Subsections report
full numerical checkpoint tables and a word-level replication of the
probe results.

\subsection{Checkpoint Probe Tables}\label{sec-appendix-ckpt-tables}

Full numerical results for the Experiment 3 checkpoint analysis. Tables
report probe R² (binomial-held-out and word-held-out) and the
coefficients of Equation~\ref{eq-relfreq} for BabyLM and Pythia across
training checkpoints, for the binomial-level (mean-pooled)
representation under full-context and attention-zeroed conditions.

\begingroup\fontsize{8}{10}\selectfont

\begin{longtable}[t]{lrlllll}

\toprule
Model & Step & Tokens & Split & R² & Ctrl & ΔR²\\
\midrule
\endfirsthead
\multicolumn{7}{@{}l}{\textit{(continued)}}\\
\toprule
Model & Step & Tokens & Split & R² & Ctrl & ΔR²\\
\midrule
\endhead

\endfoot
\endlastfoot
 &  & 0 M & B & 0.001 (0.000) & 0.000 (0.000) & 0.001\\
\nopagebreak
 & \multirow{-2}{*}{\raggedleft\arraybackslash 0} & 0 M & W & 0.001 (0.001) & 0.000 (0.000) & 0.001\\
\nopagebreak
 &  & 20 M & B & 0.001 (0.000) & 0.000 (0.000) & 0.001\\
\nopagebreak
 & \multirow{-2}{*}{\raggedleft\arraybackslash 24} & 20 M & W & 0.001 (0.001) & 0.000 (0.000) & 0.001\\
\nopagebreak
 &  & 39 M & B & 0.002 (0.001) & 0.000 (0.000) & 0.002\\
\nopagebreak
 & \multirow{-2}{*}{\raggedleft\arraybackslash 48} & 39 M & W & 0.002 (0.002) & 0.000 (0.001) & 0.002\\
\nopagebreak
 &  & 118 M & B & 0.041 (0.005) & 0.000 (0.000) & 0.041\\
\nopagebreak
 & \multirow{-2}{*}{\raggedleft\arraybackslash 144} & 118 M & W & 0.028 (0.004) & 0.001 (0.001) & 0.028\\
\end{longtable}

\endgroup{}

\begingroup\fontsize{8}{10}\selectfont

\begin{longtable}[t]{lrlllll}

\toprule
Model & Step & Tokens & Split & R² & Ctrl & ΔR²\\
\midrule
\endfirsthead
\multicolumn{7}{@{}l}{\textit{(continued)}}\\
\toprule
Model & Step & Tokens & Split & R² & Ctrl & ΔR²\\
\midrule
\endhead

\endfoot
\endlastfoot
 &  & 0 M & B & 0.000 (0.000) & 0.000 (0.000) & 0.000\\
\nopagebreak
 & \multirow{-2}{*}{\raggedleft\arraybackslash 0} & 0 M & W & 0.000 (0.000) & 0.000 (0.000) & -0.000\\
\nopagebreak
 &  & 20 M & B & 0.000 (0.000) & 0.000 (0.000) & 0.000\\
\nopagebreak
 & \multirow{-2}{*}{\raggedleft\arraybackslash 24} & 20 M & W & 0.000 (0.001) & 0.000 (0.000) & 0.000\\
\nopagebreak
 &  & 39 M & B & 0.000 (0.000) & 0.000 (0.000) & 0.000\\
\nopagebreak
 & \multirow{-2}{*}{\raggedleft\arraybackslash 48} & 39 M & W & 0.001 (0.001) & 0.001 (0.001) & 0.000\\
\nopagebreak
 &  & 118 M & B & 0.008 (0.002) & 0.000 (0.000) & 0.008\\
\nopagebreak
 & \multirow{-2}{*}{\raggedleft\arraybackslash 144} & 118 M & W & 0.006 (0.003) & 0.000 (0.000) & 0.006\\
\end{longtable}

\endgroup{}

\begingroup\fontsize{8}{10}\selectfont

\begin{longtable}[t]{lrlllll}

\toprule
Model & Step & Tokens & Split & R² & Ctrl & ΔR²\\
\midrule
\endfirsthead
\multicolumn{7}{@{}l}{\textit{(continued)}}\\
\toprule
Model & Step & Tokens & Split & R² & Ctrl & ΔR²\\
\midrule
\endhead

\endfoot
\endlastfoot
 &  & 0 M & B & 0.013 (0.002) & 0.000 (0.000) & 0.013\\
\nopagebreak
 & \multirow{-2}{*}{\raggedleft\arraybackslash 0} & 0 M & W & 0.006 (0.004) & 0.000 (0.001) & 0.005\\
\nopagebreak
 &  & 34 M & B & 0.006 (0.002) & 0.000 (0.000) & 0.006\\
\nopagebreak
 & \multirow{-2}{*}{\raggedleft\arraybackslash 16} & 34 M & W & 0.003 (0.003) & 0.000 (0.000) & 0.002\\
\nopagebreak
 &  & 67 M & B & 0.004 (0.001) & 0.000 (0.000) & 0.004\\
\nopagebreak
 & \multirow{-2}{*}{\raggedleft\arraybackslash 32} & 67 M & W & 0.002 (0.003) & 0.001 (0.001) & 0.001\\
\nopagebreak
 &  & 134 M & B & 0.037 (0.004) & 0.000 (0.000) & 0.037\\
\nopagebreak
 & \multirow{-2}{*}{\raggedleft\arraybackslash 64} & 134 M & W & 0.019 (0.006) & 0.000 (0.000) & 0.018\\
\end{longtable}

\endgroup{}

\begingroup\fontsize{8}{10}\selectfont

\begin{longtable}[t]{lrlllll}

\toprule
Model & Step & Tokens & Split & R² & Ctrl & ΔR²\\
\midrule
\endfirsthead
\multicolumn{7}{@{}l}{\textit{(continued)}}\\
\toprule
Model & Step & Tokens & Split & R² & Ctrl & ΔR²\\
\midrule
\endhead

\endfoot
\endlastfoot
 &  & 0 M & B & 0.001 (0.000) & 0.000 (0.000) & 0.001\\
\nopagebreak
 & \multirow{-2}{*}{\raggedleft\arraybackslash 0} & 0 M & W & 0.001 (0.001) & 0.000 (0.001) & 0.000\\
\nopagebreak
 &  & 34 M & B & 0.000 (0.000) & 0.000 (0.000) & 0.000\\
\nopagebreak
 & \multirow{-2}{*}{\raggedleft\arraybackslash 16} & 34 M & W & 0.001 (0.002) & 0.000 (0.000) & 0.001\\
\nopagebreak
 &  & 67 M & B & 0.000 (0.000) & 0.000 (0.000) & 0.000\\
\nopagebreak
 & \multirow{-2}{*}{\raggedleft\arraybackslash 32} & 67 M & W & 0.001 (0.002) & 0.001 (0.001) & 0.001\\
\nopagebreak
 &  & 134 M & B & 0.009 (0.002) & 0.000 (0.000) & 0.009\\
\nopagebreak
 & \multirow{-2}{*}{\raggedleft\arraybackslash 64} & 134 M & W & 0.005 (0.004) & 0.001 (0.001) & 0.004\\
\end{longtable}

\endgroup{}

\begingroup\fontsize{6}{8}\selectfont

\begin{longtable}[t]{lrllll}

\toprule
Model & Step & Condition & Term & Estimate [95\% CI] & \% samples $> 0$\\
\midrule
\endfirsthead
\multicolumn{6}{@{}l}{\textit{(continued)}}\\
\toprule
Model & Step & Condition & Term & Estimate [95\% CI] & \% samples $> 0$\\
\midrule
\endhead

\endfoot
\endlastfoot
 &  &  & $\hat{y}$ & 0.019 [0.007, 0.030] & 99.9\\
\nopagebreak
 &  &  & \texttt{rel\_freq} & 0.009 [-0.017, 0.035] & 75.2\\
\nopagebreak
 &  &  & $\hat{y}$ $\times$ \texttt{log\_freq} & -0.006 [-0.024, 0.013] & 27.5\\
\nopagebreak
 & \multirow{-4}{*}{\raggedleft\arraybackslash 0} &  & \texttt{rel\_freq} $\times$ \texttt{log\_freq} & 0.062 [0.020, 0.104] & 99.8\\
\nopagebreak
 &  &  & $\hat{y}$ & 0.024 [0.012, 0.036] & 100.0\\
\nopagebreak
 &  &  & \texttt{rel\_freq} & 0.012 [-0.014, 0.037] & 81.4\\
\nopagebreak
 &  &  & $\hat{y}$ $\times$ \texttt{log\_freq} & -0.003 [-0.021, 0.016] & 38.1\\
\nopagebreak
 & \multirow{-4}{*}{\raggedleft\arraybackslash 24} &  & \texttt{rel\_freq} $\times$ \texttt{log\_freq} & 0.060 [0.018, 0.104] & 99.8\\
\end{longtable}

\endgroup{}

\subsection{Word-Level Replication}\label{sec-appendix-words-only-exp3}

Word-level probe results across BabyLM and Pythia checkpoints replicate
the key patterns from the binomial-level analysis: the generalization
gap (binomial-held-out minus word-held-out) widens over the course of
training in both families. For BabyLM, the gap is within rounding of
zero at the first checkpoint, where neither split is distinguishable
from zero, and reaches 0.026--0.038 by the final one, the same
qualitative trajectory observed at the binomial level. Pythia starts
from a nonzero floor instead: at step 0 word-level R² is 0.054--0.061
binomial-held-out against 0.018--0.024 word-held-out, a gap of
0.030--0.043 in untrained networks. This is the lexical preference
effect of Section~\ref{sec-exp3}, and it is larger at the word level
than at the binomial level (0.006--0.009), as expected of a probe given
nothing but the two word vectors. The gap then widens to 0.042--0.054 by
the final checkpoint. Full R² results are in
Table~\ref{tbl-r2-checkpoints-babylm-default-words} and
Table~\ref{tbl-r2-checkpoints-pythia-default-words}. The
frequency-dependent preference regression was fit at the binomial level
only, so it has no word-level counterpart here; its checkpoint
coefficients are in Table~\ref{tbl-relfreq-checkpoints}.

\begingroup\fontsize{8}{10}\selectfont

\begin{longtable}[t]{lrlllll}

\toprule
Model & Step & Tokens & Split & R² & Ctrl & ΔR²\\
\midrule
\endfirsthead
\multicolumn{7}{@{}l}{\textit{(continued)}}\\
\toprule
Model & Step & Tokens & Split & R² & Ctrl & ΔR²\\
\midrule
\endhead

\endfoot
\endlastfoot
 &  & 0 M & B & 0.001 (0.000) & 0.000 (0.000) & 0.001\\
\nopagebreak
 & \multirow{-2}{*}{\raggedleft\arraybackslash 0} & 0 M & W & 0.001 (0.001) & 0.000 (0.000) & 0.001\\
\nopagebreak
 &  & 20 M & B & 0.001 (0.000) & 0.000 (0.000) & 0.000\\
\nopagebreak
 & \multirow{-2}{*}{\raggedleft\arraybackslash 24} & 20 M & W & 0.001 (0.002) & 0.000 (0.000) & 0.001\\
\nopagebreak
 &  & 39 M & B & 0.002 (0.001) & 0.000 (0.000) & 0.002\\
\nopagebreak
 & \multirow{-2}{*}{\raggedleft\arraybackslash 48} & 39 M & W & 0.003 (0.003) & 0.000 (0.000) & 0.003\\
\nopagebreak
 &  & 118 M & B & 0.088 (0.008) & 0.000 (0.000) & 0.088\\
\nopagebreak
 & \multirow{-2}{*}{\raggedleft\arraybackslash 144} & 118 M & W & 0.077 (0.017) & 0.001 (0.001) & 0.076\\
\nopagebreak
 &  & 315 M & B & 0.206 (0.009) & 0.000 (0.000) & 0.206\\
\nopagebreak
 & \multirow{-2}{*}{\raggedleft\arraybackslash 384} & 315 M & W & 0.184 (0.019) & 0.001 (0.001) & 0.183\\
\nopagebreak
 &  & 747 M & B & 0.140 (0.005) & 0.000 (0.000) & 0.140\\
\nopagebreak
 & \multirow{-2}{*}{\raggedleft\arraybackslash 912} & 747 M & W & 0.101 (0.028) & 0.000 (0.000) & 0.100\\
\nopagebreak
 &  & 1868 M & B & 0.143 (0.005) & 0.000 (0.000) & 0.143\\
\nopagebreak
\multirow{-14}{*}[3\dimexpr\aboverulesep+\belowrulesep+\cmidrulewidth]{\raggedright\arraybackslash BabyLM-125M} & \multirow{-2}{*}{\raggedleft\arraybackslash 2280} & 1868 M & W & 0.105 (0.027) & 0.001 (0.001) & 0.104\\
\cmidrule{1-7}\pagebreak[0]
 &  & 0 M & B & 0.001 (0.000) & 0.000 (0.000) & 0.000\\
\nopagebreak
 & \multirow{-2}{*}{\raggedleft\arraybackslash 0} & 0 M & W & 0.000 (0.000) & 0.001 (0.001) & -0.000\\
\nopagebreak
 &  & 20 M & B & 0.001 (0.000) & 0.000 (0.000) & 0.001\\
\nopagebreak
 & \multirow{-2}{*}{\raggedleft\arraybackslash 48} & 20 M & W & 0.001 (0.001) & 0.000 (0.001) & 0.001\\
\nopagebreak
 &  & 39 M & B & 0.001 (0.000) & 0.000 (0.000) & 0.001\\
\nopagebreak
 & \multirow{-2}{*}{\raggedleft\arraybackslash 96} & 39 M & W & 0.002 (0.001) & 0.000 (0.001) & 0.002\\
\nopagebreak
 &  & 118 M & B & 0.154 (0.009) & 0.000 (0.000) & 0.154\\
\nopagebreak
 & \multirow{-2}{*}{\raggedleft\arraybackslash 288} & 118 M & W & 0.143 (0.018) & 0.000 (0.001) & 0.143\\
\nopagebreak
 &  & 315 M & B & 0.181 (0.007) & 0.000 (0.000) & 0.181\\
\nopagebreak
 & \multirow{-2}{*}{\raggedleft\arraybackslash 768} & 315 M & W & 0.149 (0.025) & 0.001 (0.001) & 0.148\\
\nopagebreak
 &  & 747 M & B & 0.131 (0.006) & 0.000 (0.000) & 0.131\\
\nopagebreak
 & \multirow{-2}{*}{\raggedleft\arraybackslash 1824} & 747 M & W & 0.091 (0.020) & 0.001 (0.001) & 0.090\\
\nopagebreak
 &  & 1868 M & B & 0.131 (0.006) & 0.000 (0.000) & 0.131\\
\nopagebreak
\multirow{-14}{*}[3\dimexpr\aboverulesep+\belowrulesep+\cmidrulewidth]{\raggedright\arraybackslash BabyLM-350M} & \multirow{-2}{*}{\raggedleft\arraybackslash 4560} & 1868 M & W & 0.105 (0.015) & 0.001 (0.001) & 0.104\\
\cmidrule{1-7}\pagebreak[0]
 &  & 0 M & B & 0.000 (0.000) & 0.000 (0.000) & 0.000\\
\nopagebreak
 & \multirow{-2}{*}{\raggedleft\arraybackslash 0} & 0 M & W & 0.001 (0.001) & 0.000 (0.000) & 0.000\\
\nopagebreak
 &  & 20 M & B & 0.000 (0.000) & 0.000 (0.000) & 0.000\\
\nopagebreak
 & \multirow{-2}{*}{\raggedleft\arraybackslash 97} & 20 M & W & 0.000 (0.000) & 0.001 (0.000) & -0.000\\
\nopagebreak
 &  & 40 M & B & 0.002 (0.001) & 0.000 (0.000) & 0.001\\
\nopagebreak
 & \multirow{-2}{*}{\raggedleft\arraybackslash 194} & 40 M & W & 0.002 (0.002) & 0.000 (0.001) & 0.001\\
\nopagebreak
 &  & 119 M & B & 0.138 (0.007) & 0.000 (0.000) & 0.138\\
\nopagebreak
 & \multirow{-2}{*}{\raggedleft\arraybackslash 582} & 119 M & W & 0.117 (0.024) & 0.000 (0.001) & 0.117\\
\nopagebreak
 &  & 298 M & B & 0.155 (0.006) & 0.000 (0.000) & 0.155\\
\nopagebreak
 & \multirow{-2}{*}{\raggedleft\arraybackslash 1455} & 298 M & W & 0.123 (0.021) & 0.001 (0.001) & 0.122\\
\nopagebreak
 &  & 755 M & B & 0.138 (0.006) & 0.000 (0.000) & 0.138\\
\nopagebreak
 & \multirow{-2}{*}{\raggedleft\arraybackslash 3686} & 755 M & W & 0.097 (0.022) & 0.001 (0.001) & 0.096\\
\nopagebreak
 &  & 1848 M & B & 0.106 (0.005) & 0.000 (0.000) & 0.106\\
\nopagebreak
\multirow{-14}{*}[3\dimexpr\aboverulesep+\belowrulesep+\cmidrulewidth]{\raggedright\arraybackslash BabyLM-1.3B} & \multirow{-2}{*}{\raggedleft\arraybackslash 9021} & 1848 M & W & 0.080 (0.012) & 0.000 (0.000) & 0.080\\*
\bottomrule

\caption{\label{tbl-r2-checkpoints-babylm-default-words}BabyLM
checkpoint probe R²: full context, word-level. B = binomial-held-out; W
= word-held-out. SD in parentheses.}

\tabularnewline
\end{longtable}

\endgroup{}

\begingroup\fontsize{8}{10}\selectfont

\begin{longtable}[t]{lrlllll}

\toprule
Model & Step & Tokens & Split & R² & Ctrl & ΔR²\\
\midrule
\endfirsthead
\multicolumn{7}{@{}l}{\textit{(continued)}}\\
\toprule
Model & Step & Tokens & Split & R² & Ctrl & ΔR²\\
\midrule
\endhead

\endfoot
\endlastfoot
 &  & 0 M & B & 0.055 (0.004) & 0.000 (0.000) & 0.055\\
\nopagebreak
 & \multirow{-2}{*}{\raggedleft\arraybackslash 0} & 0 M & W & 0.024 (0.009) & 0.000 (0.001) & 0.023\\
\nopagebreak
 &  & 34 M & B & 0.027 (0.003) & 0.000 (0.000) & 0.027\\
\nopagebreak
 & \multirow{-2}{*}{\raggedleft\arraybackslash 16} & 34 M & W & 0.009 (0.004) & 0.001 (0.001) & 0.008\\
\nopagebreak
 &  & 67 M & B & 0.013 (0.003) & 0.000 (0.000) & 0.013\\
\nopagebreak
 & \multirow{-2}{*}{\raggedleft\arraybackslash 32} & 67 M & W & 0.004 (0.002) & 0.001 (0.001) & 0.003\\
\nopagebreak
 &  & 134 M & B & 0.088 (0.008) & 0.000 (0.000) & 0.088\\
\nopagebreak
 & \multirow{-2}{*}{\raggedleft\arraybackslash 64} & 134 M & W & 0.056 (0.018) & 0.000 (0.001) & 0.056\\
\nopagebreak
 &  & 537 M & B & 0.172 (0.010) & 0.000 (0.000) & 0.172\\
\nopagebreak
 & \multirow{-2}{*}{\raggedleft\arraybackslash 256} & 537 M & W & 0.123 (0.032) & 0.000 (0.000) & 0.123\\
\nopagebreak
 &  & 1074 M & B & 0.188 (0.006) & 0.000 (0.000) & 0.188\\
\nopagebreak
 & \multirow{-2}{*}{\raggedleft\arraybackslash 512} & 1074 M & W & 0.133 (0.021) & 0.000 (0.000) & 0.132\\
\nopagebreak
 &  & 2097 M & B & 0.159 (0.004) & 0.000 (0.000) & 0.159\\
\nopagebreak
\multirow{-14}{*}[3\dimexpr\aboverulesep+\belowrulesep+\cmidrulewidth]{\raggedright\arraybackslash Pythia-160M} & \multirow{-2}{*}{\raggedleft\arraybackslash 1000} & 2097 M & W & 0.117 (0.024) & 0.000 (0.001) & 0.117\\
\cmidrule{1-7}\pagebreak[0]
 &  & 0 M & B & 0.054 (0.005) & 0.000 (0.000) & 0.053\\
\nopagebreak
 & \multirow{-2}{*}{\raggedleft\arraybackslash 0} & 0 M & W & 0.024 (0.009) & 0.000 (0.000) & 0.024\\
\nopagebreak
 &  & 34 M & B & 0.014 (0.002) & 0.000 (0.000) & 0.014\\
\nopagebreak
 & \multirow{-2}{*}{\raggedleft\arraybackslash 16} & 34 M & W & 0.004 (0.003) & 0.001 (0.001) & 0.003\\
\nopagebreak
 &  & 67 M & B & 0.034 (0.004) & 0.000 (0.000) & 0.034\\
\nopagebreak
 & \multirow{-2}{*}{\raggedleft\arraybackslash 32} & 67 M & W & 0.018 (0.011) & 0.000 (0.001) & 0.018\\
\nopagebreak
 &  & 134 M & B & 0.127 (0.007) & 0.000 (0.000) & 0.127\\
\nopagebreak
 & \multirow{-2}{*}{\raggedleft\arraybackslash 64} & 134 M & W & 0.101 (0.016) & 0.000 (0.000) & 0.101\\
\nopagebreak
 &  & 537 M & B & 0.134 (0.009) & 0.000 (0.000) & 0.134\\
\nopagebreak
 & \multirow{-2}{*}{\raggedleft\arraybackslash 256} & 537 M & W & 0.102 (0.022) & 0.001 (0.001) & 0.101\\
\nopagebreak
 &  & 1074 M & B & 0.199 (0.007) & 0.000 (0.000) & 0.199\\
\nopagebreak
 & \multirow{-2}{*}{\raggedleft\arraybackslash 512} & 1074 M & W & 0.151 (0.033) & 0.000 (0.001) & 0.151\\
\nopagebreak
 &  & 2097 M & B & 0.179 (0.007) & 0.000 (0.000) & 0.179\\
\nopagebreak
\multirow{-14}{*}[3\dimexpr\aboverulesep+\belowrulesep+\cmidrulewidth]{\raggedright\arraybackslash Pythia-410M} & \multirow{-2}{*}{\raggedleft\arraybackslash 1000} & 2097 M & W & 0.137 (0.031) & 0.000 (0.000) & 0.137\\
\cmidrule{1-7}\pagebreak[0]
 &  & 0 M & B & 0.061 (0.005) & 0.000 (0.000) & 0.061\\
\nopagebreak
 & \multirow{-2}{*}{\raggedleft\arraybackslash 0} & 0 M & W & 0.018 (0.005) & 0.000 (0.000) & 0.018\\
\nopagebreak
 &  & 34 M & B & 0.016 (0.003) & 0.000 (0.000) & 0.016\\
\nopagebreak
 & \multirow{-2}{*}{\raggedleft\arraybackslash 16} & 34 M & W & 0.005 (0.003) & 0.000 (0.001) & 0.004\\
\nopagebreak
 &  & 67 M & B & 0.013 (0.002) & 0.000 (0.000) & 0.013\\
\nopagebreak
 & \multirow{-2}{*}{\raggedleft\arraybackslash 32} & 67 M & W & 0.004 (0.002) & 0.000 (0.000) & 0.003\\
\nopagebreak
 &  & 134 M & B & 0.075 (0.005) & 0.000 (0.000) & 0.075\\
\nopagebreak
 & \multirow{-2}{*}{\raggedleft\arraybackslash 64} & 134 M & W & 0.042 (0.015) & 0.001 (0.001) & 0.042\\
\nopagebreak
 &  & 537 M & B & 0.205 (0.010) & 0.000 (0.000) & 0.205\\
\nopagebreak
 & \multirow{-2}{*}{\raggedleft\arraybackslash 256} & 537 M & W & 0.137 (0.037) & 0.001 (0.001) & 0.137\\
\nopagebreak
 &  & 1074 M & B & 0.211 (0.005) & 0.000 (0.000) & 0.211\\
\nopagebreak
 & \multirow{-2}{*}{\raggedleft\arraybackslash 512} & 1074 M & W & 0.147 (0.030) & 0.000 (0.000) & 0.147\\
\nopagebreak
 &  & 2097 M & B & 0.197 (0.005) & 0.000 (0.000) & 0.197\\
\nopagebreak
\multirow{-14}{*}[3\dimexpr\aboverulesep+\belowrulesep+\cmidrulewidth]{\raggedright\arraybackslash Pythia-1B} & \multirow{-2}{*}{\raggedleft\arraybackslash 1000} & 2097 M & W & 0.143 (0.024) & 0.001 (0.000) & 0.142\\*
\bottomrule

\caption{\label{tbl-r2-checkpoints-pythia-default-words}Pythia
checkpoint probe R²: full context, word-level. B = binomial-held-out; W
= word-held-out. SD in parentheses.}

\tabularnewline
\end{longtable}

\endgroup{}

\newpage

\section{Tokenization Artifact at
Initialization}\label{sec-appendix-tokenization}

At step 0 the untrained models show credible frequency effects that
cannot reflect any ordering preference, because the networks have seen
no data. In Pythia it is the relative-frequency main effect; in BabyLM
it is the interaction between relative frequency and overall frequency,
which is the paper's item-specific term. This appendix section shows
that both are artifacts of subword tokenization, and that removing the
responsible items leaves the trained models unchanged.

Where a binomial's preceding context ends in a quotation mark,
parenthesis, or hyphen rather than whitespace, whichever word occurs
first loses its leading space and is tokenized differently than it is in
other contexts. The two orderings then contain a different number of
tokens, and at initialization each extra token costs roughly
\(\log|V|\), so the affected items carry a large difference in
\(y_{\text{true}}\) with no ordering content at all. The flag is
tokenizer-specific, so there is one per family: 571 of the 27,835
attested binomials under the NeoX tokenizer that Pythia uses (2.1\%),
and 647 under the BabyLM tokenizer, which all three BabyLM models share
(2.3\%). For the NeoX flag, 53\% of items whose context ends in a
quotation mark are affected against 0.1\% of those ending in whitespace.

These few items dominate \(y_{\text{true}}\) at initialization. Dropping
them takes its standard deviation from 2.12 to 1.01 in Pythia-160M and
from 1.90 to 0.46 in BabyLM-125M, so the 2\% of items excluded account
for 78\% and 94\% of the variance respectively. Any coefficient
estimated at step 0 is therefore determined almost entirely by them.

We refit Equation~\ref{eq-relfreq} for all six checkpoint models at step
0 and at their final checkpoint with the relevant items excluded,
holding everything else fixed and recomputing the scaling on the
retained rows. Table~\ref{tbl-tokenization} gives both
relative-frequency terms before and after. At step 0 the positive main
effect is credible in all six Pythia cells as reported and in none of
them afterwards, though Pythia-410M shows a small negative effect in
both conditions, and the interaction is credible in all six BabyLM cells
as reported and in none of them afterwards. At the final checkpoint both
terms are unchanged: the main effect and the interaction each move by at
most 0.008, in every case well inside the credible interval.

\setlength{\tabcolsep}{2pt}

\begingroup\fontsize{6}{8}\selectfont

\begin{longtable}[t]{lllllll}

\toprule
Checkpoint & Model & Condition & \texttt{rel\_freq} as reported & \texttt{rel\_freq} excluded & \texttt{rel\_freq} $\times$ \texttt{log\_freq} as rep. & \texttt{rel\_freq} $\times$ \texttt{log\_freq} excl.\\
\midrule
\endfirsthead
\multicolumn{7}{@{}l}{\textit{(continued)}}\\
\toprule
Checkpoint & Model & Condition & \texttt{rel\_freq} as reported & \texttt{rel\_freq} excluded & \texttt{rel\_freq} $\times$ \texttt{log\_freq} as rep. & \texttt{rel\_freq} $\times$ \texttt{log\_freq} excl.\\
\midrule
\endhead

\endfoot
\endlastfoot
 &  & Attention-zeroed & +0.004 [-0.021, +0.029] (62.7) & -0.038 [-0.064, -0.013] (0.1) & +0.062 [+0.020, +0.104] (99.8) & -0.011 [-0.048, +0.027] (28.4)\\
\nopagebreak
 & \multirow{-2}{*}{\raggedright\arraybackslash BabyLM-125M} & Full context & +0.009 [-0.017, +0.035] (75.2) & -0.022 [-0.048, +0.003] (4.6) & +0.062 [+0.020, +0.104] (99.8) & -0.012 [-0.050, +0.025] (26.6)\\
\nopagebreak
 &  & Attention-zeroed & +0.013 [-0.012, +0.038] (85.0) & -0.005 [-0.030, +0.020] (35.9) & +0.052 [+0.010, +0.095] (99.3) & -0.013 [-0.051, +0.026] (25.5)\\
\nopagebreak
 & \multirow{-2}{*}{\raggedright\arraybackslash BabyLM-350M} & Full context & +0.018 [-0.008, +0.043] (91.2) & +0.003 [-0.022, +0.029] (59.6) & +0.053 [+0.011, +0.096] (99.3) & -0.010 [-0.049, +0.029] (30.8)\\
\nopagebreak
 &  & Attention-zeroed & +0.017 [-0.009, +0.042] (89.6) & +0.015 [-0.011, +0.042] (87.8) & +0.062 [+0.018, +0.105] (99.8) & +0.003 [-0.035, +0.042] (56.5)\\
\nopagebreak
 & \multirow{-2}{*}{\raggedright\arraybackslash BabyLM-1.3B} & Full context & +0.016 [-0.010, +0.042] (88.7) & +0.010 [-0.016, +0.035] (77.8) & +0.066 [+0.022, +0.110] (99.9) & +0.008 [-0.030, +0.044] (66.1)\\
\nopagebreak
 &  & Attention-zeroed & +0.123 [+0.078, +0.168] (100.0) & -0.032 [-0.078, +0.012] (8.7) & +0.001 [-0.020, +0.023] (55.6) & -0.009 [-0.030, +0.013] (20.1)\\
\nopagebreak
 & \multirow{-2}{*}{\raggedright\arraybackslash Pythia-160M} & Full context & +0.124 [+0.077, +0.171] (100.0) & -0.027 [-0.072, +0.017] (11.9) & +0.001 [-0.020, +0.022] (53.6) & -0.010 [-0.031, +0.010] (16.3)\\
\nopagebreak
 &  & Attention-zeroed & +0.119 [+0.073, +0.165] (100.0) & -0.047 [-0.093, -0.002] (2.1) & +0.003 [-0.018, +0.024] (60.8) & -0.005 [-0.026, +0.016] (31.4)\\
\nopagebreak
 & \multirow{-2}{*}{\raggedright\arraybackslash Pythia-410M} & Full context & +0.114 [+0.068, +0.159] (100.0) & -0.052 [-0.097, -0.008] (1.1) & +0.004 [-0.017, +0.025] (65.6) & -0.003 [-0.024, +0.018] (38.3)\\
\nopagebreak
 &  & Attention-zeroed & +0.153 [+0.107, +0.198] (100.0) & +0.022 [-0.024, +0.067] (82.5) & -0.008 [-0.029, +0.012] (21.9) & -0.036 [-0.057, -0.015] (0.0)\\
\nopagebreak
\multirow{-12}{*}[2.5\dimexpr\aboverulesep+\belowrulesep+\cmidrulewidth]{\raggedright\arraybackslash Step 0} & \multirow{-2}{*}{\raggedright\arraybackslash Pythia-1B} & Full context & +0.146 [+0.101, +0.191] (100.0) & +0.009 [-0.037, +0.054] (65.0) & -0.007 [-0.028, +0.014] (25.4) & -0.033 [-0.053, -0.013] (0.1)\\
\cmidrule{1-7}\pagebreak[0]
 &  & Attention-zeroed & +0.260 [+0.237, +0.284] (100.0) & +0.259 [+0.235, +0.283] (100.0) & +0.205 [+0.172, +0.240] (100.0) & +0.213 [+0.180, +0.246] (100.0)\\
\nopagebreak
 & \multirow{-2}{*}{\raggedright\arraybackslash BabyLM-125M} & Full context & +0.386 [+0.363, +0.409] (100.0) & +0.388 [+0.365, +0.411] (100.0) & +0.460 [+0.425, +0.495] (100.0) & +0.468 [+0.433, +0.503] (100.0)\\
\nopagebreak
 &  & Attention-zeroed & +0.301 [+0.278, +0.325] (100.0) & +0.298 [+0.273, +0.321] (100.0) & +0.212 [+0.178, +0.247] (100.0) & +0.211 [+0.178, +0.246] (100.0)\\
\nopagebreak
 & \multirow{-2}{*}{\raggedright\arraybackslash BabyLM-350M} & Full context & +0.490 [+0.467, +0.514] (100.0) & +0.491 [+0.468, +0.514] (100.0) & +0.548 [+0.513, +0.583] (100.0) & +0.549 [+0.514, +0.584] (100.0)\\
\nopagebreak
 &  & Attention-zeroed & +0.254 [+0.230, +0.279] (100.0) & +0.252 [+0.227, +0.277] (100.0) & +0.118 [+0.083, +0.153] (100.0) & +0.118 [+0.082, +0.155] (100.0)\\
\nopagebreak
 & \multirow{-2}{*}{\raggedright\arraybackslash BabyLM-1.3B} & Full context & +0.442 [+0.418, +0.465] (100.0) & +0.445 [+0.422, +0.469] (100.0) & +0.419 [+0.385, +0.454] (100.0) & +0.424 [+0.389, +0.460] (100.0)\\
\nopagebreak
 &  & Attention-zeroed & +0.964 [+0.920, +1.010] (100.0) & +0.957 [+0.914, +1.000] (100.0) & +0.038 [+0.017, +0.058] (100.0) & +0.037 [+0.017, +0.057] (100.0)\\
\nopagebreak
 & \multirow{-2}{*}{\raggedright\arraybackslash Pythia-160M} & Full context & +1.676 [+1.634, +1.718] (100.0) & +1.683 [+1.641, +1.725] (100.0) & +0.237 [+0.218, +0.256] (100.0) & +0.238 [+0.219, +0.257] (100.0)\\
\nopagebreak
 &  & Attention-zeroed & +0.940 [+0.897, +0.983] (100.0) & +0.936 [+0.894, +0.980] (100.0) & +0.052 [+0.033, +0.072] (100.0) & +0.052 [+0.033, +0.072] (100.0)\\
\nopagebreak
 & \multirow{-2}{*}{\raggedright\arraybackslash Pythia-410M} & Full context & +1.736 [+1.693, +1.777] (100.0) & +1.734 [+1.691, +1.776] (100.0) & +0.171 [+0.152, +0.191] (100.0) & +0.170 [+0.151, +0.189] (100.0)\\
\nopagebreak
 &  & Attention-zeroed & +0.923 [+0.879, +0.967] (100.0) & +0.919 [+0.876, +0.962] (100.0) & +0.064 [+0.045, +0.084] (100.0) & +0.065 [+0.045, +0.084] (100.0)\\
\nopagebreak
\multirow{-12}{*}[2.5\dimexpr\aboverulesep+\belowrulesep+\cmidrulewidth]{\raggedright\arraybackslash Final} & \multirow{-2}{*}{\raggedright\arraybackslash Pythia-1B} & Full context & +1.730 [+1.689, +1.773] (100.0) & +1.725 [+1.681, +1.768] (100.0) & +0.155 [+0.135, +0.175] (100.0) & +0.152 [+0.132, +0.172] (100.0)\\*
\bottomrule

\caption{\label{tbl-tokenization}Both relative-frequency terms of
Equation~\ref{eq-relfreq} for all six checkpoint models, as reported and
with the asymmetrically tokenized binomials excluded (571 under the NeoX
tokenizer, 647 under the BabyLM one). Posterior mean with 95\% credible
interval and the percentage of posterior samples greater than zero.
Every positive step-0 effect disappears; every final-checkpoint effect
is unchanged.}

\tabularnewline
\end{longtable}

\endgroup{}

\setlength{\tabcolsep}{6pt}

\newpage

\section{Initialization Baseline and Parallel Attention
Computation}\label{sec-appendix-init}

The abstract-preference coefficient is credible at step 0 in all six
checkpoint models, which cannot reflect any learned ordering preference.
There are two driving factors for this: the probe's own training
vocabulary and an architectural detail specific to Pythia; this section
takes each in turn, then shows that with both removed, along with the
tokenization artifact of Appendix \ref{sec-appendix-tokenization}, there
is no credible effect left.

\subsection{Vocabulary overlap}\label{vocabulary-overlap}

The probe is trained on the novel set and evaluated on the attested set,
and most attested binomials are built from words that also appear in the
novel set. At initialization every word has an arbitrary but fixed
representation, so a probe can fit a lexical preference and carry it to
any attested binomial built from the same vocabulary. This requires no
phrasal knowledge of any kind, and it is available to a probe reading an
untrained network.

In order to address this, we refit Equation~\ref{eq-relfreq} at step 0
for subsets of the data based on whether each binomial's words appeared
in the probe's training data or not. In BabyLM-125M and BabyLM-350M the
coefficient is credible only for binomials whose words were both seen in
training, and in BabyLM-1.3B it is credible for none of the three
groups. In Pythia-160M it is credible only for binomials with at least
one word seen in training. In Pythia-410M it remains credible even for
those binomials whose words were not seen in training, and in Pythia-1B
it falls only to +0.161 {[}-0.001, +0.322{]} (97.5), an interval that
includes zero but only marginally. Vocabulary overlap therefore accounts
for the effect in the smaller models but not in the two larger Pythia
models, so something else must also be driving the effect.

\subsection{Parallel attention
computation}\label{parallel-attention-computation}

One more difference drives the small effect of abstract preferences at
step 0: GPT-NeoX, which Pythia uses, computes attention and the
feed-forward block in parallel from the same layer input and adds both
to the stream passed between layers, whereas every other architecture
here applies them in sequence, so that the feed-forward block reads the
stream after attention has been added to it:

\begin{equation}\phantomsection\label{eq-parallel}{
\begin{aligned}
\text{parallel:} \quad & \text{out} = x + \mathrm{Attn}(\mathrm{LN}_1(x)) + \mathrm{MLP}(\mathrm{LN}_2(x)) \\
\text{sequential:} \quad & x' = x + \mathrm{Attn}(\mathrm{LN}_1(x)); \quad \text{out} = x' + \mathrm{MLP}(\mathrm{LN}_2(x'))
\end{aligned}
}\end{equation}

Among the sixteen models, \texttt{use\_parallel\_residual} is set only
for the three Pythia models; the OPT, GPT-2, OLMo, and Llama
configurations have no such option and are sequential. This source is
therefore specific to Pythia.

To isolate it we took the published Pythia step-0 weights, set
\texttt{use\_parallel\_residual} to false, and changed nothing else. We
then applied this mechanistic intervention to the dataset and re-ran
Equation~\ref{eq-relfreq}. The results are presented in
Table~\ref{tbl-init-steps} and demonstrate that with sequential
attention, the effect is largely reduced, and with the restricted set
containing no overlapping words, the effect is eliminated.

\begingroup\fontsize{7}{9}\selectfont

\begin{longtable}[t]{llll}

\toprule
\multicolumn{1}{c}{ } & \multicolumn{1}{c}{n = 27,708} & \multicolumn{1}{c}{n = 27,708} & \multicolumn{1}{c}{n = 152} \\
\cmidrule(l{3pt}r{3pt}){2-2} \cmidrule(l{3pt}r{3pt}){3-3} \cmidrule(l{3pt}r{3pt}){4-4}
Model & Published (parallel) & Sequential attention computation & Sequential, restricted set\\
\midrule
\endfirsthead
\multicolumn{4}{@{}l}{\textit{(continued)}}\\
\toprule
\multicolumn{1}{c}{ } & \multicolumn{1}{c}{n = 27,708} & \multicolumn{1}{c}{n = 27,708} & \multicolumn{1}{c}{n = 152} \\
\cmidrule(l{3pt}r{3pt}){2-2} \cmidrule(l{3pt}r{3pt}){3-3} \cmidrule(l{3pt}r{3pt}){4-4}
Model & Published (parallel) & Sequential attention computation & Sequential, restricted set\\
\midrule
\endhead

\endfoot
\endlastfoot
Pythia-160M & +0.068 [+0.056, +0.080] (100.0) & +0.011 [-0.000, +0.023] (97.0) & +0.004 [-0.163, +0.171] (51.7)\\
Pythia-410M & +0.088 [+0.076, +0.100] (100.0) & +0.018 [+0.006, +0.029] (99.8) & -0.019 [-0.188, +0.152] (41.0)\\
Pythia-1B & +0.106 [+0.095, +0.118] (100.0) & +0.009 [-0.003, +0.021] (92.2) & -0.006 [-0.174, +0.162] (47.7)\\*
\bottomrule

\caption{\label{tbl-init-steps}Abstract-preference coefficient of
Equation~\ref{eq-relfreq} at step 0 for the three Pythia models for each
mechanistic intervention. Posterior mean, 95\% credible interval, and
percentage of posterior samples greater than zero. The published column
is the model as released, with its parallel attention computation, on
the full attested set. The sequential column is the same step-0 weights
with \texttt{use\_parallel\_residual} set to false and nothing else
changed. The restricted column adds two item restrictions to that:
binomials built from words the probe's training vocabulary did not
contain, and the tokenization-asymmetric items of Appendix
\ref{sec-appendix-tokenization}. The three columns are therefore fit on
different numbers of items, since removing the vocabulary source means
restricting which binomials are examined.}

\tabularnewline
\end{longtable}

\endgroup{}

However, the restricted set includes only 152 items, so its interval is
wide. Thus, to sanity-check that result, we also examined the probe's
accuracy on the novel set's word-held-out split, which does not need to
exclude items since it is already designed not to contain overlapping
words. This followup is reported in Table~\ref{tbl-init-novel}, where
the results are compared to the label-shuffle control probe, which is
the chance baseline for a given split and model. Using sequential
attention, the results are not meaningfully different from the baseline
control: the gap between probe and control is smaller than the probe's
own fold-to-fold standard deviation in all three models.

\begingroup\fontsize{8}{10}\selectfont

\begin{longtable}[t]{llll}

\toprule
Model & Attention computation & Probe $R^2$ (SD) & Control $R^2$ (SD)\\
\midrule
\endfirsthead
\multicolumn{4}{@{}l}{\textit{(continued)}}\\
\toprule
Model & Attention computation & Probe $R^2$ (SD) & Control $R^2$ (SD)\\
\midrule
\endhead

\endfoot
\endlastfoot
 & parallel & 0.0057 (0.0043) & 0.0004 (0.0005)\\
\nopagebreak
\multirow{-2}{*}{\raggedright\arraybackslash Pythia-160M} & sequential & 0.0006 (0.0005) & 0.0008 (0.0011)\\
\cmidrule{1-4}\pagebreak[0]
 & parallel & 0.0051 (0.0032) & 0.0006 (0.0006)\\
\nopagebreak
\multirow{-2}{*}{\raggedright\arraybackslash Pythia-410M} & sequential & 0.0010 (0.0012) & 0.0004 (0.0005)\\
\cmidrule{1-4}\pagebreak[0]
 & parallel & 0.0031 (0.0021) & 0.0006 (0.0007)\\
\nopagebreak
\multirow{-2}{*}{\raggedright\arraybackslash Pythia-1B} & sequential & 0.0006 (0.0009) & 0.0005 (0.0006)\\*
\bottomrule

\caption{\label{tbl-init-novel}Step-0 probe performance on the novel
set's word-held-out cross-validation split, where whole words are
assigned to folds so that no test binomial contains a word the probe
trained on. Mean \(R^2\) across the ten folds with the across-fold
standard deviation, for the published parallel attention computation and
for the same step-0 weights with \texttt{use\_parallel\_residual} set to
false, each against its own label-shuffle control probe.}

\tabularnewline
\end{longtable}

\endgroup{}

It is unclear why this attention computation method causes this
difference. One possibility is that it gives the feed-forward sublayer a
cleaner input: with parallel attention the attention output is added
alongside the feed-forward output rather than used as an input to it, so
at initialization that block is not reading an attention signal which
carries no information yet. We do not test this. What the intervention
establishes is that the attention computation method is responsible.

\subsection{The step-0 signal does not
propagate}\label{the-step-0-signal-does-not-propagate}

Finally, we show that this small step-0 effect does not influence the
results at other checkpoints. First, the probe's step-0 predictions are
uncorrelated with its trained predictions (\(r = -0.006\), \(+0.002\)
and \(+0.012\) for the three Pythia models) and carry no information
about the trained models' preferences (\(|r| \leq 0.014\)). Adding the
step-0 predicted \(\hat{y}\) to Equation~\ref{eq-relfreq} as a
covariate, so that \(\hat{y}\) becomes the abstract-preference effect
over and above whatever is recoverable at initialization, does not
change the coefficient value: it moves by at most \(0.002\) in all six
checkpoint models (Table~\ref{tbl-init-cov}).

\begingroup\fontsize{8}{10}\selectfont

\begin{longtable}[t]{lrlll}

\toprule
Model & n & $\hat{y}$ published & $\hat{y}$ with covariate & step-0 $\hat{y}$\\
\midrule
\endfirsthead
\multicolumn{5}{@{}l}{\textit{(continued)}}\\
\toprule
Model & n & $\hat{y}$ published & $\hat{y}$ with covariate & step-0 $\hat{y}$\\
\midrule
\endhead

\endfoot
\endlastfoot
BabyLM-125M & 27835 & +0.374 [+0.363, +0.384] & +0.372 [+0.361, +0.383] (100.0) & -0.012 [-0.023, -0.002] (1.0)\\
BabyLM-350M & 27835 & +0.339 [+0.328, +0.350] & +0.337 [+0.327, +0.348] (100.0) & -0.009 [-0.019, +0.002] (5.4)\\
BabyLM-1.3B & 27835 & +0.287 [+0.276, +0.298] & +0.286 [+0.275, +0.297] (100.0) & -0.013 [-0.024, -0.002] (1.1)\\
Pythia-160M & 27708 & +0.196 [+0.185, +0.207] & +0.196 [+0.185, +0.207] (100.0) & -0.006 [-0.016, +0.003] (9.4)\\
Pythia-410M & 27708 & +0.221 [+0.211, +0.232] & +0.221 [+0.210, +0.232] (100.0) & -0.002 [-0.011, +0.008] (37.1)\\
Pythia-1B & 27708 & +0.225 [+0.214, +0.236] & +0.225 [+0.214, +0.236] (100.0) & +0.008 [-0.002, +0.017] (94.2)\\*
\bottomrule

\caption{\label{tbl-init-cov}Equation~\ref{eq-relfreq} refit on the
trained models with the step-0 predicted \(\hat{y}\) added as a
covariate, so that \(\hat{y}\) is the abstract-preference effect over
and above what is recoverable at initialization. Posterior mean, 95\%
credible interval, and percentage of posterior samples greater than
zero. The published coefficient is given for comparison.}

\tabularnewline
\end{longtable}

\endgroup{}

\end{document}